\documentclass{article}

\usepackage{iclr2027_conference,times}
\usepackage{algorithm}
\usepackage{algpseudocode}
\usepackage{amsmath}
\usepackage{amssymb}
\usepackage{amsthm}
\usepackage{booktabs}
\usepackage{enumitem}
\usepackage{graphicx}
\usepackage{hyperref}
\hypersetup{hidelinks}
\usepackage{longtable}
\usepackage{subcaption}
\usepackage{url}
\usepackage{xcolor}
\hypersetup{hidelinks}

\newcommand{\R}{\mathbb{R}}

\newif\ifrevisionmark
\revisionmarkfalse
\newcommand{\rev}[1]{\ifrevisionmark{\color{blue}#1}\else#1\fi}
\newenvironment{revblock}{\ifrevisionmark\color{blue}\fi}{}

\newtheorem{theorem}{Theorem}
\newtheorem{proposition}[theorem]{Proposition}
\newtheorem{lemma}[theorem]{Lemma}
\newtheorem{corollary}[theorem]{Corollary}

\theoremstyle{definition}

\newtheorem{assumption}[theorem]{Assumption}

\theoremstyle{remark}
\newtheorem{remark}[theorem]{Remark}

\title{Semi-Implicit Belief Approximation with Learned Transport and Reweighting for POMDPs}
\author{
    Yunuo Zhang$^{1}$, Nathaniel S. Keplinger$^{1}$, Hongchao Zhang$^{1}$, Baiting Luo$^{2}$ \\
    \textbf{Ayan Mukhopadhyay$^{3}$, Abhishek Dubey$^{1}$} \\
    $^{1}$Vanderbilt University \quad $^{2}$Toyota Motor Corporation \quad $^{3}$William \& Mary
}
\iclrfinalcopy

\begin{document}
\maketitle
\lhead{Published as a conference paper at ICLR 2027}

\begin{abstract}
    Belief estimation in POMDPs requires approximating the posterior over latent states given a history of actions and observations. In many domains, however, the observations carry no information about the state for many consecutive timesteps, and the belief's errors accumulate. Keeping these errors small requires consistency in carrying the belief forward until the next informative observation and expressiveness in correcting it in a single update when that observation arrives. Existing belief representations assume that informative observations arrive regularly: they either rely on ground-truth states during training, or lose the hypothesis that the next informative observation supports. We propose Generative Belief Variational Inference (GBVI), built on the insight that any change in a belief decomposes into transport, which moves probability mass, and reweighting, which adjusts it in place. Semi-implicit variational inference splits the belief into components that form a density without a closed form, a memory-conditioned Hamiltonian flow transports them across timesteps, and a gated recurrent memory reweights them, with both operations learned from observations alone. On Symmetric Light-Dark, occluded Atari, and Area Search, GBVI outperforms recurrent, variational, particle-based, and state-supervised baselines, and on Area Search its belief error against the exact posterior stays low as the period without informative observations grows while the baselines' error rises.
\end{abstract}

\section{Introduction} \label{sec:introduction}
    Partially Observable Markov Decision Processes (POMDPs)~\citep{pomdps_definition_astrom} model sequential decision-making under uncertainty about the underlying state. The central object is the belief, the probability distribution over latent states at each timestep conditioned on the history of past actions and observations up to that point~\citep{pomdps_framework_kaelbling}. The Bayes update~\citep{pomdps_framework_kaelbling} propagates it through the transition dynamics and corrects it with each observation. In many domains, however, observations keep arriving but contain no features relevant to the latent state for many consecutive timesteps~\citep{dpfrl_ma}. Examples include a tracked object that stays behind an occluder~\citep{multimodal_makansi} and a search target that remains outside the sensor's range~\citep{shrinking_pomcp_zhang}. Over such periods, an approximate belief relies on prediction, with little correction from the observations, and its errors compound from one timestep to the next~\citep{ocsort_cao, dpfrl_ma, intermittent_observations_sinopoli}.

    Keeping these errors small is hard because it places two requirements on the belief representation. The first is belief consistency. Until the next informative observation arrives, what is known about the state comes from earlier observations, so the representation has to carry it forward from one timestep to the next, whereas the current observations carry no relevant features and must not overwrite it~\citep{rglru_de, dpfrl_ma, memory_retention_shchendrigin}. The second is expressiveness: when an informative observation finally arrives, the belief must be corrected at once, which is possible only if the state that this observation supports is still among its hypotheses~\citep{counter_hypothetical_pf_olson, pfrnn_ma}. 

    Existing belief representations assume that informative observations arrive regularly or are missing only briefly, and have no mechanism for keeping the belief accurate when this assumption fails. The first group learns the belief update from ground-truth states during training~\citep{believer_wang,wbu_avalos}, but such states are rarely available outside simulation~\citep{asymmetric_actor_critic_pinto,informed_asymmetric_ebi}. The second group learns from observations alone but cannot correct the belief in a single update when an informative observation arrives, because the hypothesis it supports is no longer in the belief. \rev{Recurrent encoders~\citep{drqn_hausknecht,r2d2_kapturowski}, variational methods with an explicit density~\citep{deep_kalman_filters_krishnan,dreamer_hafner}, and particle methods~\citep{particle_filter_gordon,dvrl_igl} belong to this group, and Section~\ref{sec:related_work} discusses how each of them loses the hypothesis.}

    Both requirements concern how the belief changes over time: consistency before an informative observation arrives, expressiveness when it does. The Wasserstein--Fisher--Rao (WFR) geometry~\citep{wfr_chizat} describes such change: any change in a distribution decomposes into transport, which moves mass, and reweighting, which adds or removes mass in place. We therefore develop a belief representation that can be moved and reweighted. Applying this decomposition to meet the two requirements is, however, nontrivial. Neither operation is computable directly on a continuous distribution, so previous works on this geometry represent the distribution by a finite set of weighted components and derive the rules for moving and reweighting them from a target given in advance~\citep{wfr_mixtures_yan, gaussian_vi_lambert}. However, in many POMDP domains the transition and observation models are unknown, so the rules have to be learned from observations. \rev{The learned transport needs randomness to keep the components apart, and with it the belief has no closed-form density.} We therefore adopt semi-implicit variational inference (SIVI)~\citep{sivi_yin}, which represents the belief by components that can be moved and reweighted on their own and trains it without a closed-form density.

    Built on these insights, we propose Generative Belief Variational Inference (GBVI), whose belief at each step is the marginal of a generative process over $K$ components. Across timesteps, a memory-conditioned Hamiltonian flow~\citep{hvae_caterini} transports these components, including those with low weight, without letting two collapse, and an RG-LRU memory~\citep{rglru_de} reweights them, holding the weights through the gap and shifting them when an informative observation arrives. Both operations are learned from observations alone, and together they carry one set of components along the trajectory instead of redrawing it at every step. We compare GBVI against recurrent, variational, particle-based, and state-supervised baselines on Symmetric Light-Dark, on Atari under a fixed and a flickering curtain, and on Area Search, where a moving vehicle leaves the sensor's view and stays hidden for many steps. GBVI achieves the highest return across these domains. On Area Search, where the exact posterior is available, we measure belief error directly and split it into a transport part and a reweighting part: the baselines' error grows with the length of the gap, whereas GBVI's stays low on both parts.

    Our main contributions are as follows:
    \begin{itemize}[itemsep=2pt, parsep=2pt, topsep=3pt]
        \item We identify maintaining a belief through a long period without informative observations as a problem existing belief representations are not robust to, and show that the belief update over such a period decomposes into transport and reweighting, a lens for designing and diagnosing belief representations beyond GBVI.

        \item We propose GBVI, a belief representation that realizes this decomposition: semi-implicit variational inference splits the belief into a set of components that form a density, a memory-conditioned Hamiltonian flow transports them, and an RG-LRU memory reweights them, with both operations learned from observations alone and no access to the true state.

        \item GBVI is a modular belief representation that integrates with existing reinforcement learning frameworks. Integrated with PPO~\citep{ppo_schulman}, it outperforms recurrent, variational, particle-based, and state-supervised baselines on Symmetric Light-Dark, occluded Atari, and Area Search, where the exact posterior lets us measure belief error directly and confirm that GBVI keeps both the transport and the reweighting error low as the gap grows.
    \end{itemize}

\section{Related Work} \label{sec:related_work}
    \textit{Observations that keep arriving but carry no information about the latent state over a long period have been noted in many domains.} In multi-object tracking, a target hidden behind an occluder for many frames is treated as a new object when it reappears~\citep{ocsort_cao, multi_object_tracking_tokmakov}. In UAV search and rescue, a target that leaves the sensor's range keeps moving while the search continues around where it was last seen~\citep{shrinking_pomcp_zhang}. In object-centric world models, an object that leaves the view is dropped and not expected back~\citep{structured_world_belief_singh}. In memory tasks for reinforcement learning such as T-Maze~\citep{credit_assignment_transformers_ni, popgym_morad}, the agent sees a cue, then walks a corridor whose observations say nothing about it, and the longer the corridor, the more often it takes the wrong branch at the end. In networked control, a Kalman filter's estimation error diverges when observations arrive too rarely~\citep{intermittent_observations_sinopoli}. In these settings, how far the belief can be carried through the gap, and whether it can be corrected when an observation returns, depends on how it is represented.

    \textit{One line of work \rev{computes the belief update from known models or learns it} from ground-truth states during training.} \rev{The Gaussian-sum filter~\citep{gsf_alspach} carries a weighted set of Gaussian components through the Bayes update, where its prediction step needs the transition function and the process-noise covariance, and its correction step needs the observation function and the noise covariance. It therefore needs both models, which the POMDPs we target do not provide.} Believer~\citep{believer_wang} learns a state encoder from state-labelled offline data, then models a belief over that encoding separately from the policy. The Wasserstein Believer~\citep{wbu_avalos} learns a latent transition model against the true states and derives the belief update from it. Asymmetric actor-critic methods~\citep{asymmetric_actor_critic_pinto, informed_asymmetric_ebi} give the critic the state or another privileged signal, so the actor, which sees only observations, trains on a value estimate computed from the state. In tracking, PermaTrack~\citep{multi_object_tracking_tokmakov} learns to follow occluded objects from synthetic videos that label them while hidden. \rev{The methods that learn the update} need the state at training time, which simulators provide and deployment domains rarely do, and supervising the update needs labelled trajectories that cover the state space~\citep{offline_rl_levine}; GBVI is trained in a separate stage too, but from actions and observations alone.

    \textit{A second line learns from observations alone but loses the hypothesis that the next informative observation will support.} Recurrent encoders compress the history into a single vector, which holds one hypothesis at a time~\citep{drqn_hausknecht, r2d2_kapturowski, in_context_ssm_lu, credit_assignment_transformers_ni}, and a Gaussian in a state-space layer holds a single mode~\citep{ssm_uncertainty_luis}. Variational methods fit an explicit belief with a per-step ELBO~\citep{deep_kalman_filters_krishnan, variational_recurrent_models_han, dreamer_v3_hafner, forbes_chen}, which needs the belief's density and so fixes its family before training; learned Kalman filters~\citep{kvae_fraccaro, recurrent_kalman_networks_becker} carry a Gaussian through long gaps under the same constraint. Particle methods~\citep{pfrnn_ma, dpfrl_ma, dvrl_igl, structured_world_belief_singh} hold several hypotheses but drop those with low weight at resampling~\citep{particle_degeneracy_arulampalam, airoas_zhang}, and set-membership beliefs~\citep{sbrl_wei} keep every consistent hypothesis at equal weight and so cannot favour the one an observation supports. In each case the belief's form is fixed before training, whereas a correction learned from observations alone produces a belief with no closed-form density. Semi-implicit variational inference~\citep{sivi_yin} removes this restriction: the variational distribution is the marginal of an explicit conditional under a mixing distribution that only needs to be sampleable, so its density need not have a closed form~\citep{implicit_vi_huszar, implicit_generative_models_mohamed}. We build GBVI on this construction.

    \textit{A third line holds several hypotheses at each step but does not carry them from one step to the next.} Per-step variational posteriors with flexible families, such as the Hamiltonian~\citep{hvae_caterini} and semi-implicit~\citep{sivi_yin} variational autoencoders, generate a new set of components from a summary of the history at every step, as do Believer~\citep{believer_wang}, which samples its belief afresh, and deep belief Markov models~\citep{dbmm_arcieri}, which output a new belief from an explicit family, so a hypothesis that loses weight during the gap is not carried to the observation that would support it. ESCORT~\citep{escort_zhang} keeps its particles across steps but ties them only with a soft consistency regulariser that does not keep two from collapsing onto one another. Table~\ref{tab:results} groups the baselines by this distinction; carrying components across steps without collapse is what the transport in Section~\ref{sec:approach} is built for.

    \textit{The Wasserstein--Fisher--Rao geometry describes how a distribution changes in two ways: mass moves from one place to another, or mass is created and removed where it is}~\citep{wfr_chizat, hellinger_kantorovich_liero}. We call the two transport and reweighting: on weighted components, transport moves them and reweighting changes their weights (Appendix~\ref{sec:background}). They match the two requirements: during the gap the belief changes by transport alone, and when an observation returns the correction is a reweighting. Neither suffices alone~\citep{wfr_mixtures_yan}: transport is slow to move mass to a distant place, and reweighting cannot create mass where there is none, the two failures of the previous paragraphs. Neither is computable on a continuous distribution, so prior work on this geometry uses such components, particles updated toward a maximum-likelihood target~\citep{wfr_mixtures_yan} or Gaussians moved toward a fixed posterior~\citep{gaussian_vi_lambert}, with the rules derived from that target. \rev{GBVI instead learns both rules from observations (Section~\ref{sec:approach}).}

\section{Approach} \label{sec:approach}
    \begin{figure*}[t]
        \centering
        \includegraphics[width=0.9\textwidth]{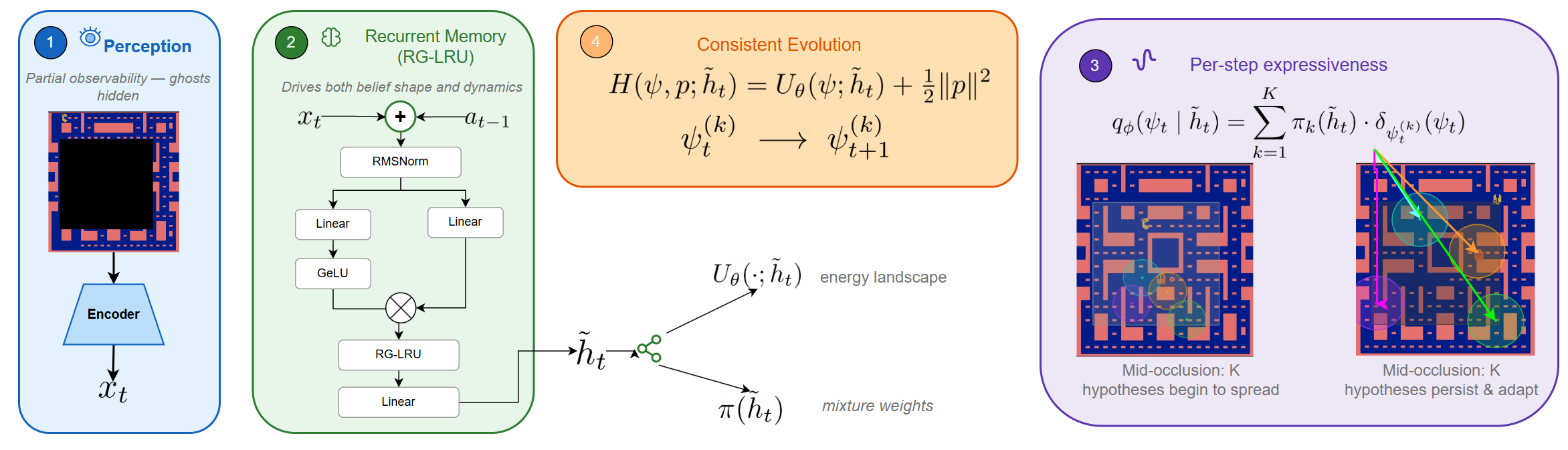}
        \caption{Overall framework of GBVI. Any change in the belief decomposes into transport and reweighting, and semi-implicit variational inference splits the belief into $K$ components that can be moved and reweighted on their own. An encoder and an RG-LRU block~\citep{rglru_de} summarize the history into a state $\tilde{h}_t$, which is read out twice: as a potential $U_\theta$ for the Hamiltonian flow that transports each component without letting two collapse, and as the weights $\pi(\tilde{h}_t)$ that reweight them. Their weighted marginal is the per-step belief $b_t$ that PPO consumes.}
        \label{fig:architecture}
        \vspace{-8pt}
    \end{figure*}

    We present \textit{G}enerative \textit{B}elief \textit{V}ariational \textit{I}nference (GBVI), a variational framework for approximating beliefs in POMDPs (Figure~\ref{fig:architecture}; notation in Appendix~\ref{sec:notation_abbreviations}, per-timestep update in Algorithm~\ref{alg:gbvi}, assumptions in Appendix~\ref{sec:assumptions}). It rests on two insights: any change in the belief decomposes into transport and reweighting, and semi-implicit variational inference gives components that can be moved and reweighted on their own while forming a belief with no closed-form density. GBVI extends SIVI from a single posterior to a sequence of beliefs by letting one set of components persist across timesteps. A memory-conditioned Hamiltonian flow~\citep{hmc_neal} transports the components through periods without informative observations, which keeps the belief consistent, and a gated recurrent memory~\citep{rglru_de} reweights them in a single update when an observation arrives, which keeps it expressive. Both maps are learned from observations alone.

\subsection{Belief as a Set of Components} \label{sec:belief_hierarchy}
    \textbf{Components.} In a POMDP the belief $b_t(s) = p(s_t = s \mid h_t)$ is the posterior over the hidden state given the history $h_t$, which the Bayes update predicts through the transition and corrects with each observation. GBVI approximates it over a latent state $z_t \in \mathcal{Z} \subseteq \mathbb{R}^d$, with an encoder mapping each observation $o_t$ to a feature $x_t$. Following Section~\ref{sec:related_work}, the belief is represented by $K$ weighted Gaussian components,
    \begin{equation}
        \psi_t = (\mu_t, \log \sigma_t) \in \mathbb{R}^{2d}, \qquad q(z_t \mid \psi_t) = \mathcal{N}\!\left(z_t \mid \mu_t, \mathrm{diag}(\sigma_t)^2\right).
        \label{eq:gbvi_per_component}
    \end{equation}
    \rev{Each component is described by a centre and a spread in the latent space, and the transport updates both, so a component can widen as well as move. A component is therefore a region that can cover several neighbouring hypotheses about the latent state, and a belief with $K$ components can hold mass on more than $K$ of them (Appendix~\ref{sec:area_search_intersections}).} The belief is $\sum_{k=1}^{K} \pi_k\, q(z_t \mid \psi_t^{(k)})$ with $\pi \in \Delta^{K-1}$: transport moves the components and reweighting changes $\pi$.
    
    This decomposition is the structure of the Bayes update itself.
    \begin{proposition}
    \label{prop:bayes_decomposition}
        One step of the Bayes update is a transport that carries each component through the transition to its prediction $\bar q_k$ with the weights unchanged, then a reweighting that scales mass in place by the likelihood $O(o_{t+1}\mid\cdot,a_t)$: it maps $\pi_k \mapsto \pi_k\,\ell_k / \sum_j \pi_j \ell_j$ by the evidence $\ell_k$ of $o_{t+1}$ under $\bar q_k$, and reshapes component $k$ in place to $\tilde q_k \propto O(o_{t+1}\mid\cdot,a_t)\,\bar q_k$. If $o_{t+1}$ carries no information about the state, $O(o_{t+1}\mid\cdot,a_t)$ is constant, all $\ell_k$ are equal, and the reweighting is the identity.
    \end{proposition}
    \begin{corollary}
    \label{cor:lost_hypothesis}
        A representation that drops components over $L$ steps without informative observations has, at the next one, a WFR error of at least $c$ times the dropped mass, and this bound is nondecreasing in $L$.
    \end{corollary}
    Proofs are in Appendix~\ref{sec:theoretical_analysis}. The proposition holds for any transition and observation model, so it fixes what has to be learned when they are unknown: a map that moves components and a map that changes their weights, holding them while observations are uninformative. A POMDP gives no target to derive either map from (Section~\ref{sec:related_work}), so both have to be learned. \rev{The learned transport needs random momenta to keep the components apart (Section~\ref{sec:transport}), and with them the belief has} no closed-form density on which the standard ELBO could be evaluated. Semi-implicit variational inference~\citep{sivi_yin} needs a closed-form density only of the conditional $q(z_t \mid \psi_t)$ in Eq.~\eqref{eq:gbvi_per_component} and lets the distribution over $\psi_t$ be implicit. Its bound survives components carried and reweighted by learned maps (Theorem~\ref{thm:bound}).

    \begin{revblock}
        \textbf{Relation to the Gaussian-sum filter.} Under known models, the update of Proposition~\ref{prop:bayes_decomposition} is the same Bayes update of a weighted mixture as the Gaussian-sum filter~\citep{gsf_alspach}, which is its instance for Gaussian components with both models linearized. The normalized product $\pi_k\,\ell_k / \sum_j \pi_j \ell_j$ is the closed form of the reweighting when the observation model is known. GBVI does not put a learned likelihood into this product, because learned likelihoods are not exactly equal during a period without informative observations, so the product shrinks the weight of a hypothesis step by step, and a single finite $\ell_k$ at the next informative observation cannot bring it back (Corollary~\ref{cor:lost_hypothesis}). GBVI instead reads the weights from the memory by softmax (Section~\ref{sec:reweighting}), which moves the mass in one update even when the weight has become very small (Appendix~\ref{sec:softmax_vs_product}).
    \end{revblock}
    
    \textbf{Mixing distribution.} Standard SIVI redraws $\psi$ from noise at every step~\citep{sivi_yin}; GBVI instead moves each component from its previous position, as the proposition requires, along a flow $\Phi$ on a potential $U_\theta(\,\cdot\,;\, \tilde{h}_t)$ read from a memory summary $\tilde{h}_t$ of the history (Section~\ref{sec:reweighting}), with a fresh momentum,
    \begin{equation}
        \psi_t^{(k)} = \Phi\!\left(\psi_{t-1}^{(k)},\, p_t^{(k)};\, U_\theta(\,\cdot\,;\, \tilde{h}_t)\right), \qquad p_t^{(k)} \sim \mathcal{N}(0, I).
        \label{eq:gbvi_mixing_process}
    \end{equation}
    The mixing distribution of component $k$, $q_\phi(\psi \mid \psi_{t-1}^{(k)}, \tilde{h}_t)$, is the law of Eq.~\eqref{eq:gbvi_mixing_process} over the momentum: it is implicit, and the history reaches the belief by moving the components.
    
    \textbf{Marginal belief.} Marginalizing the components gives the per-step belief
    \begin{equation}
        h_\phi(z_t \mid \psi_{t-1}, \tilde{h}_t) = \sum_{k=1}^{K} \pi_k(\tilde{h}_t) \int q(z_t \mid \psi) \, q_\phi(\psi \mid \psi_{t-1}^{(k)}, \tilde{h}_t) \, d\psi,
        \label{eq:gbvi_marginal}
    \end{equation}
    which has no closed-form density; its shape is set by where the components are and how they are weighted, not by a family chosen in advance, and with $K = 1$ it collapses to a single Gaussian. Sections~\ref{sec:transport}, \ref{sec:reweighting} and \ref{sec:training} give the flow, the weights, and the training.

\subsection{Transport: Memory-Conditioned Hamiltonian Flow} \label{sec:transport}
    The flow $\Phi$ of Eq.~\eqref{eq:gbvi_mixing_process} realizes the transport of Proposition~\ref{prop:bayes_decomposition}: it carries each component from its previous position to the next, leaving the weights alone, through a period of any length. The observation-only methods of Section~\ref{sec:related_work} fail here by dropping a component or letting two collapse, which Corollary~\ref{cor:lost_hypothesis} says cannot be undone, so transport has to follow the history without letting two components collapse.

    The memory state $\tilde{h}_t$ (Section~\ref{sec:reweighting}) parameterizes a learnable potential $U_\theta(\psi; \tilde{h}_t)$ over the component space, with $\theta$ shared across timesteps, whose low-energy regions are the configurations the history supports. While observations are uninformative, the memory holds $\tilde{h}_t$ and the components keep moving on the same energy surface. What was known before the gap carries them, and nothing overwrites it, which is the consistency requirement. Pulling the components down this potential would draw them together, so GBVI gives each a momentum $p \in \mathbb{R}^{2d}$ and moves it under the Hamiltonian
    \begin{equation}
        H(\psi, p; \tilde{h}_t) = U_\theta(\psi; \tilde{h}_t) + \frac{1}{2} \|p\|^2.
        \label{eq:gbvi_hamiltonian}
    \end{equation}
    A fresh $p_t^{(k)} \sim \mathcal{N}(0, I)$ per component and timestep gives a random push that the gradient of the potential bends, so a component can reach configurations the history newly supports rather than only descend. The components move from $\psi_t^{(k)}$ to $\psi_{t+1}^{(k)}$ by $L$ Leapfrog steps of size $\epsilon$ (Eq.~\eqref{eq:leapfrog_background}, Algorithm~\ref{alg:gbvi}). The Leapfrog map is symplectic and preserves volume exactly at any step size~\citep{hmc_neal, hamiltonian_leimkuhler}\rev{, and the independent momenta keep the components apart. After each transport step, the expected squared distance between two components has a lower bound, and this bound does not decrease with the length of the gap (Lemma~\ref{lem:separation}). In contrast, without the momenta the only guarantee is a contraction bound that decays geometrically with the length of the gap (Lemma~\ref{lem:bounded_contraction}), and the components merge and lose the hypotheses (Table~\ref{tab:overlap_main}).} Since each component moves a bounded distance per step, GBVI assumes that the latent state evolves continuously between timesteps; the proof, the scope, and the background on Hamiltonian dynamics are in Appendices~\ref{sec:theoretical_analysis} and~\ref{sec:background}.

\subsection{Reweighting: Gated Recurrent Memory} \label{sec:reweighting}
    The reweighting of Proposition~\ref{prop:bayes_decomposition} has two parts, and the memory realizes the one that moves mass between components: in the exact update it scales each weight by the evidence of the observation under that component, and does nothing when the observation is uninformative. The evidence cannot be computed without the observation model, so GBVI learns a map that holds the weights through uninformative observations and shifts them when an informative one arrives. The flow cannot be this map, since a volume-preserving map moves no mass between components. GBVI uses the RG-LRU~\citep{rglru_de}, a gated linear recurrence (Appendix~\ref{sec:background}) suited to partial observability~\citep{lru_pomdps_lu}. At each timestep the memory takes the encoder feature $x_t$ and the previous action $a_{t-1}$, concatenated as $\hat{x}_t = [x_t; a_{t-1}]$, and updates its state by
    \begin{equation}
        \tilde{h}_t = \alpha_t \odot \tilde{h}_{t-1} + \sqrt{1 - \alpha_t^2} \odot (i_t \odot \hat{x}_t),
        \label{eq:rglru_recurrence}
    \end{equation}
    with a learned initial state $\tilde{h}_0$, an input gate $i_t$, and a decay $\alpha_t$ set by a recurrence gate $r_t$, all computed from $\hat{x}_t$ (Eq.~\eqref{eq:rglru_gates}). The decay interpolates between keeping the previous state and overwriting it with the gated input; when the input carries no information about the state, the gates keep $\alpha_t$ close to one and the state is held, which is the identity reweighting of the proposition.

    The state $\tilde{h}_t$ is read out twice. A softmax-normalized linear projection gives the weights $\pi(\tilde{h}_t) \in \Delta^{K-1}$, one per component, and a second linear projection gives the conditioning signal of the potential $U_\theta(\,\cdot\,;\, \tilde{h}_t)$ in Section~\ref{sec:transport}. Both readouts come from the same state\rev{, so the two operations are designed separately but are not independent, and the results do not rely on a fixed match between the indices of the components and the hypotheses (Appendix~\ref{sec:weights_positions})}. The weights are read from $\tilde{h}_t$ afresh at each step, not multiplied onto the previous $\pi$ as in a Fisher--Rao gradient flow~\citep{wfr_mixtures_yan}. When an informative observation arrives, the softmax can therefore move mass onto the components it supports in a single update, however low their weight had become. The other components lose weight but stay in the belief and keep being transported.

\subsection{Training Objective and Policy Optimization} \label{sec:training}
    The belief of Eq.~\eqref{eq:gbvi_marginal} has no closed-form density, so the standard ELBO cannot be evaluated on it, but given the momenta $p_t^{(1)}, \ldots, p_t^{(K)}$ of Eq.~\eqref{eq:gbvi_mixing_process} it is the explicit mixture $m_t(z_t) = \sum_{k=1}^{K} \pi_k(\tilde{h}_t)\, q(z_t \mid \psi_t^{(k)})$, and the implicitness comes from the momenta alone. We therefore draw $k \sim \pi(\tilde{h}_t)$, $z_t \sim q(z_t \mid \psi_t^{(k)})$, and form
    \begin{equation}
        \mathcal{L}^{(t)} \;=\; \mathbb{E}\!\left[\log \frac{p(o_t, z_t)}{\sum_{k=1}^{K} \pi_k(\tilde{h}_t)\, q(z_t \mid \psi_t^{(k)})}\right],
        \qquad \mathcal{L} \;=\; \sum_{t=1}^{T} \mathcal{L}^{(t)},
        \label{eq:sivi_surrogate}
    \end{equation}
    with the expectation over the momenta and $z_t$. \rev{The joint is the static per-step joint of standard SIVI~\citep{sivi_yin}, $p(o_t, z_t) = p(z_t)\,p(x_t \mid z_t)$ with $p(z_t) = \mathcal{N}(0, I)$ and $p(x_t \mid z_t) = \mathcal{N}(x_t;\, D(z_t),\, I)$, and it has no transition prior.}
    \begin{theorem}
    \label{thm:bound}
        For any distribution of the momenta $p_t^{(1)}, \ldots, p_t^{(K)}$ in Eq.~\eqref{eq:gbvi_mixing_process}, and hence for components carried by the flow \rev{from $\psi_{t-1}$} and weighted by $\pi(\tilde{h}_t)$, $\mathcal{L}^{(t)} \le$ \rev{$\log p(o_t)$}.
    \end{theorem}
    The proof is in Appendix~\ref{sec:theoretical_analysis}; it uses the convexity of the KL divergence and does not need the components to be independent across timesteps. \rev{The temporal coupling is therefore in the belief and not in the joint: the belief at step $t$ depends on all earlier observations through $\psi_{t-1}$ and $\tilde{h}_t$, although the joint contains only the current one. We do not use a transition prior because, during a gap, a learned transition model~\citep{dvrl_igl, planet_hafner} has to predict many steps without correction, and its errors accumulate with the number of steps.} The objective evaluates densities only through $q(z_t \mid \psi_t)$ and needs only $p(o_t, z_t)$, so the belief is learned from actions and observations with no access to the state, the only difference in training between GBVI and the state-supervised baselines of Section~\ref{sec:baselines}.

    The belief network is trained with this objective and then frozen, so the policy trains on a fixed belief\rev{, and the results do not depend on the joint training of the encoder (Appendix~\ref{sec:fixed_target})}. We integrate GBVI with PPO~\citep{ppo_schulman}: the $K$ components $\{(\mu_t^{(k)}, \sigma_t^{(k)})\}_{k=1}^{K}$ and their weights $\pi(\tilde{h}_t)$ are flattened into a belief summary $b_t \in \mathbb{R}^{K(2d+1)}$ and concatenated with $x_t$ as input to the actor and critic (Appendix~\ref{sec:implementation_details}). \rev{The ranking of GBVI and the recurrent baselines is the same when PPO is replaced by SAC or DQN (Appendix~\ref{sec:policy_learners}).}

\section{Experiments} \label{sec:experiments}

\begin{table*}[t]
    \centering
    \caption{\rev{Return} on Light-Dark \rev{($1$ if the agent reaches the correct goal and $0$ otherwise, so the mean is the success rate)} and on Atari under the fixed (FI) and flickering (FL) curtain, \rev{mean$\pm$standard error across $10$ independent training runs with $10$ evaluation episodes each ($100$ on Light-Dark)}, grouped by failure mode (Section~\ref{sec:baselines}); $\dagger$ state-supervised; bold is the best per row.}
    \label{tab:results}
    \scriptsize
    \setlength{\tabcolsep}{3pt}
    \resizebox{\textwidth}{!}{%
    \begin{tabular}{l c cc ccc cc}
    \toprule
    & & \multicolumn{2}{c}{\textit{Single hypothesis}} & \multicolumn{3}{c}{\textit{Not carried through the gap}} & \multicolumn{2}{c}{\textit{State-supervised}} \\
    \cmidrule(lr){3-4}\cmidrule(lr){5-7}\cmidrule(lr){8-9}
    \textbf{Environment} & \textbf{GBVI} & \textbf{RG-LRU} & \textbf{LRU} & \textbf{HVAE} & \textbf{SIVAE} & \textbf{ESCORT} & \textbf{WBU}$^\dagger$ & \textbf{Believer}$^\dagger$ \\
    \midrule
    LightDark      & $\mathbf{0.872}_{\pm 0.011}$ & $0.807_{\pm 0.013}$ & $0.778_{\pm 0.018}$ & $0.819_{\pm 0.013}$ & $0.797_{\pm 0.016}$ & $0.826_{\pm 0.023}$ & $0.821_{\pm 0.021}$ & $0.832_{\pm 0.014}$ \\
    \midrule
    Pong (FI)      & $\mathbf{17.52}_{\pm 0.14}$ & $16.50_{\pm 2.36}$ & $11.94_{\pm 2.68}$ & $10.75_{\pm 3.62}$ & $12.09_{\pm 2.65}$ & $14.66_{\pm 2.69}$ & $15.02_{\pm 1.14}$ & $11.74_{\pm 2.94}$ \\
    Pong (FL)      & $\mathbf{17.08}_{\pm 0.12}$ & $15.26_{\pm 2.44}$ & $12.27_{\pm 3.22}$ & $12.00_{\pm 3.05}$ & $11.92_{\pm 2.92}$ & $15.89_{\pm 1.13}$ & $15.94_{\pm 2.11}$ & $14.93_{\pm 1.97}$ \\
    MsPacman (FI)  & $\mathbf{1566.4}_{\pm 49.9}$ & $1331.2_{\pm 43.7}$ & $969.5_{\pm 220.5}$ & $939.2_{\pm 63.4}$ & $1321.4_{\pm 49.0}$ & $1367.2_{\pm 37.4}$ & $1297.7_{\pm 79.6}$ & $1041.5_{\pm 57.6}$ \\
    MsPacman (FL)  & $1511.7_{\pm 39.2}$ & $\mathbf{1583.7}_{\pm 50.3}$ & $1016.0_{\pm 76.1}$ & $882.3_{\pm 37.0}$ & $1371.6_{\pm 62.0}$ & $1410.4_{\pm 44.2}$ & $1437.6_{\pm 39.7}$ & $1426.6_{\pm 47.9}$ \\
    Bowling (FI)   & $\mathbf{33.37}_{\pm 0.47}$ & $30.02_{\pm 0.10}$ & $29.48_{\pm 0.24}$ & $28.98_{\pm 0.36}$ & $27.61_{\pm 0.24}$ & $28.79_{\pm 0.36}$ & $29.28_{\pm 0.52}$ & $29.33_{\pm 0.25}$ \\
    Bowling (FL)   & $\mathbf{34.33}_{\pm 0.75}$ & $32.14_{\pm 0.36}$ & $32.84_{\pm 0.49}$ & $30.34_{\pm 0.53}$ & $31.10_{\pm 0.37}$ & $29.93_{\pm 0.57}$ & $32.66_{\pm 0.35}$ & $31.79_{\pm 0.33}$ \\
    BeamRider (FI) & $\mathbf{1257.4}_{\pm 43.7}$ & $1053.3_{\pm 37.9}$ & $985.8_{\pm 38.4}$ & $720.5_{\pm 48.8}$ & $850.2_{\pm 49.9}$ & $902.7_{\pm 64.7}$ & $997.4_{\pm 47.8}$ & $896.5_{\pm 53.3}$ \\
    BeamRider (FL) & $916.4_{\pm 27.5}$ & $887.9_{\pm 42.9}$ & $726.1_{\pm 16.2}$ & $741.6_{\pm 11.8}$ & $677.6_{\pm 21.1}$ & $\mathbf{944.2}_{\pm 97.4}$ & $936.9_{\pm 23.2}$ & $904.2_{\pm 86.9}$ \\
    Asteroids (FI) & $\mathbf{1487.0}_{\pm 31.6}$ & $1383.2_{\pm 40.6}$ & $1210.8_{\pm 50.2}$ & $1176.7_{\pm 31.5}$ & $1075.4_{\pm 23.8}$ & $1147.3_{\pm 37.9}$ & $1319.8_{\pm 41.7}$ & $1228.4_{\pm 46.1}$ \\
    Asteroids (FL) & $1495.2_{\pm 41.7}$ & $1419.5_{\pm 48.6}$ & $1288.0_{\pm 44.8}$ & $1221.4_{\pm 36.7}$ & $1334.1_{\pm 65.7}$ & $\mathbf{1504.0}_{\pm 57.2}$ & $1428.3_{\pm 49.3}$ & $1459.6_{\pm 36.2}$ \\
    \bottomrule
    \end{tabular}}
\end{table*}

    We evaluate GBVI against seven baselines on Symmetric Light-Dark~\citep{lightdark_platt}, five Atari games~\citep{atari_bellemare} under fixed and flickering curtains, and Area Search, where the exact posterior gives the belief error, and ablate its design choices on Bowling.

    \subsection{Baselines} \label{sec:baselines}
        We implement seven baselines that cover the three failure modes of Section~\ref{sec:related_work}. Believer~\citep{believer_wang} and WBU~\citep{wbu_avalos} learn the belief update from ground-truth states, marked with a dagger in Table~\ref{tab:results}. RG-LRU~\citep{rglru_de} and LRU~\citep{lru_orvieto} compress the history into a single recurrent state, which holds one hypothesis at a time\rev{: on Area Search, the belief of RG-LRU has mass on about one of the roads the vehicle could be on, for any number of intersections it passes (Appendix~\ref{sec:area_search_roads})}. HVAE~\citep{hvae_caterini} and SIVAE~\citep{sivi_yin} re-instantiate their components at every step, as does Believer, and ESCORT~\citep{escort_zhang} carries its particles across steps but ties them only with a soft consistency regulariser that does not keep them from collapsing. All baselines share the observation encoder and the PPO stage with GBVI and differ only in the belief passed to the actor and critic.

    \subsection{Return on Light-Dark and Occluded Atari} \label{sec:return_experiments}
        Symmetric Light-Dark \rev{extends the continuous-control Light-Dark task of~\citet{lightdark_platt} with a second goal that is symmetric to the first}, and the observations tell \rev{the two goals} apart only inside a lit region away from both. \rev{The two operations of the decomposition therefore take place at separate times. Before the agent enters the lit region, the update is pure transport, and the belief has to carry both goal hypotheses. The first observation inside the lit region is a pure reweighting step, in which the mass has to move onto the correct goal in one update (Appendix~\ref{sec:experimental_setup}).}

        The five Atari games~\citep{atari_bellemare}, Pong, MsPacman, Bowling, BeamRider, and Asteroids, are made partially observable by a rectangular curtain over a task-relevant region of the frame. Under the \textbf{fixed curtain} (FI) the region stays blanked for the whole episode, so whatever moves behind it is observed again only when it leaves, and until then its belief is carried by prediction alone. Under the \textbf{flickering curtain} (FL) the region is blanked or revealed in random intervals of a few timesteps (Appendix~\ref{sec:experimental_setup}), so each reveal has to correct the belief in a single update before the curtain closes again. The two modes thus differ in the length of the gap, and we compare each method's return across them to see how it holds up as the gap grows.

        All methods share the encoder, the PPO implementation~\citep{stable_baselines3_raffin}, and all hyperparameters, train for $10^7$ environment steps, and are evaluated over $100$ episodes on shared seeds \rev{($1000$ on Light-Dark)} (Appendices~\ref{sec:experiment_details} and~\ref{sec:flops}). Table~\ref{tab:results} reports the mean and standard error \rev{of the return, where the mean return on Light-Dark is the success rate,} and supports four conclusions.

        \textit{GBVI attains the highest return} \rev{\textit{on Light-Dark and on seven of the ten Atari configurations,} and is} within error of the best baseline on the other three, all under the flickering curtain, where the gap is short, and none under the fixed curtain. \textit{GBVI is trained on actions and observations alone and still outperforms the baselines trained with ground-truth states:} Believer and WBU are below GBVI on Light-Dark and on every fixed-curtain configuration, and tie with it only on BeamRider under the flickering curtain. State supervision does not substitute for carrying the hypotheses through the gap: Believer, which samples its belief afresh at each step, stays in the range of HVAE and SIVAE despite it.

        \textit{The advantage of GBVI grows with the length of the gap:} almost every baseline trails GBVI by more under the fixed curtain than under the flickering one, and the methods that re-instantiate their components at every step trail by the most; the one clear exception is RG-LRU on Pong, where the ball's motion is close to deterministic, so one hypothesis suffices and a recurrent vector loses little. \textit{When the informative observation arrives, GBVI corrects the belief in a single update:} on Light-Dark the first observation in the lit region has to move the belief onto the correct goal at once, and GBVI reaches $0.872$, ahead of every baseline, while the single-vector encoders RG-LRU and LRU \rev{are among the three lowest}, since a vector that holds one hypothesis has nothing to resolve \rev{(Appendix~\ref{sec:area_search_roads})}.

        \rev{\textit{The advantage comes from the belief and not from a particular learner.} With the beliefs of GBVI, RG-LRU and LRU frozen, we train the policy with PPO and with a second learner (Table~\ref{tab:policy_learners_main}). The ranking is the same in all six rows, with GBVI the highest, and replacing PPO by SAC or DQN does not reduce the advantage of GBVI over RG-LRU (Appendix~\ref{sec:policy_learners}).}

    \subsection{Belief Error on Area Search} \label{sec:area_search}
    \begin{figure*}[t]
        \centering
        \begin{minipage}[c]{0.46\textwidth}
            \centering
            \includegraphics[width=0.32\textwidth]{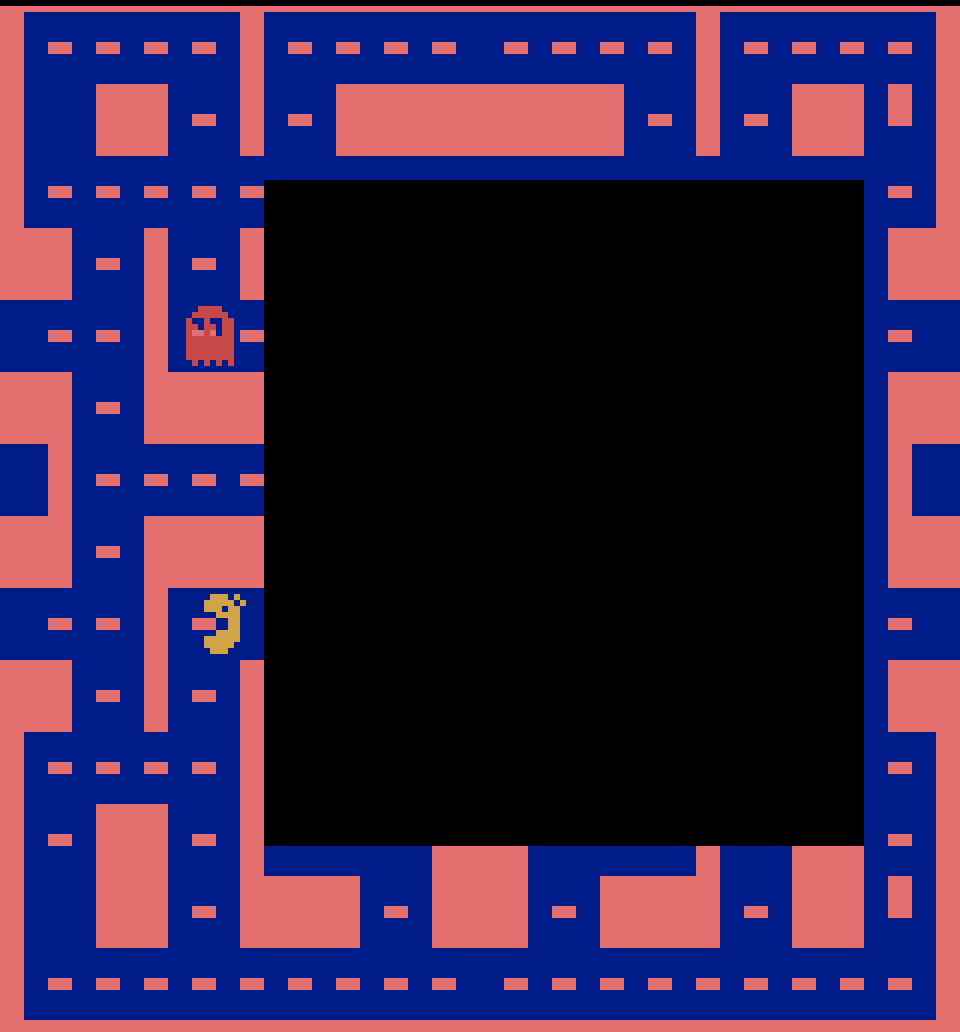}\hfill
            \includegraphics[width=0.32\textwidth]{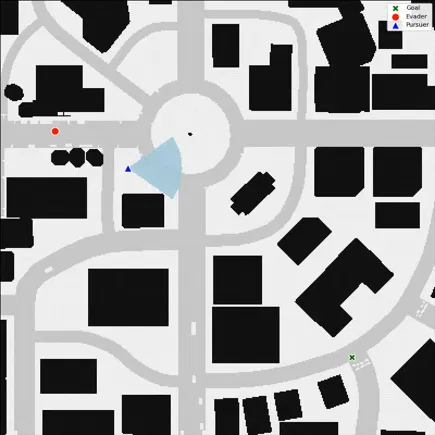}\hfill
            \includegraphics[width=0.32\textwidth]{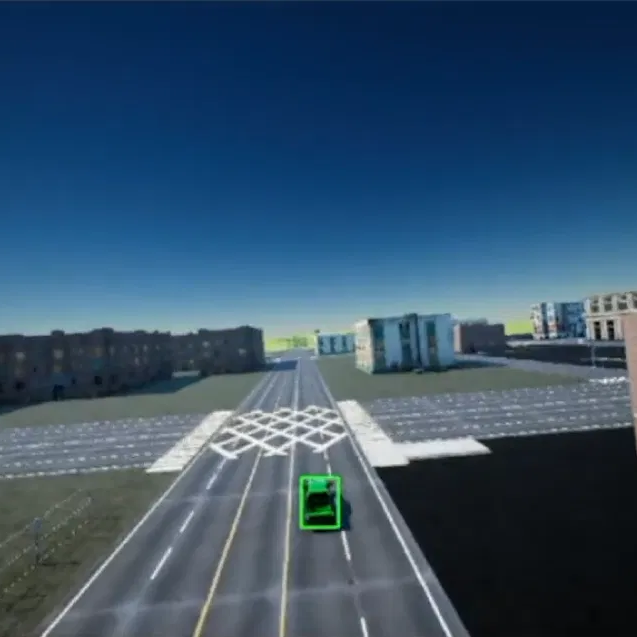}
            \caption{Evaluation domains. Left: MsPacman under the fixed curtain, which blanks the region where the ghosts move. Middle: Area Search, the AirSim city on a 2D grid with buildings as obstacles, the UAV's sensor region, and a vehicle out of view. Right: the UAV's view in AirSim.}
            \label{fig:environments}
        \end{minipage}
        \hfill
        \begin{minipage}[c]{0.5\textwidth}
            \centering
            \captionof{table}{Belief error on Area Search: WFR$^2$ to the exact posterior, its transport and reweighting parts, and the mass on the vehicle's cell when it returns to view. $^\dagger$State-supervised.}
            \label{tab:area_search}
            \scriptsize
            \setlength{\tabcolsep}{4pt}
            \begin{tabular}{l cccc}
                \toprule
                \textbf{Method} & \textbf{WFR$^2$} & \textbf{Transport} & \textbf{Reweighting} & \textbf{Mass at return} \\
                \midrule
                GBVI                & $\mathbf{0.11}_{\pm 0.02}$ & $\mathbf{0.06}_{\pm 0.01}$ & $\mathbf{0.05}_{\pm 0.01}$ & $\mathbf{0.23}_{\pm 0.02}$ \\
                RG-LRU              & $0.46_{\pm 0.14}$ & $0.10_{\pm 0.03}$ & $0.36_{\pm 0.13}$ & $0.09_{\pm 0.03}$ \\
                WBU$^\dagger$       & $0.30_{\pm 0.05}$ & $0.08_{\pm 0.01}$ & $0.22_{\pm 0.04}$ & $0.13_{\pm 0.03}$ \\
                ESCORT              & $0.42_{\pm 0.14}$ & $0.22_{\pm 0.07}$ & $0.20_{\pm 0.09}$ & $0.08_{\pm 0.04}$ \\
                HVAE                & $0.75_{\pm 0.18}$ & $0.30_{\pm 0.08}$ & $0.45_{\pm 0.12}$ & $0.05_{\pm 0.02}$ \\
                Believer$^\dagger$  & $0.61_{\pm 0.13}$ & $0.26_{\pm 0.09}$ & $0.35_{\pm 0.09}$ & $0.08_{\pm 0.03}$ \\
                \bottomrule
            \end{tabular}
        \end{minipage}
        \vspace{-8pt}
    \end{figure*}

    \begin{table*}[t]
        \centering
        \begin{minipage}[t]{0.51\textwidth}
            \begin{revblock}
            \centering
            \caption{Overlap between the components and share of the hypotheses of the exact posterior retained on the last gap step of Area Search, against the gap length. No momentum: GBVI with the momentum removed during the gap.}
            \label{tab:overlap_main}
            \scriptsize
            \setlength{\tabcolsep}{2pt}
            \begin{tabular*}{\linewidth}{@{\extracolsep{\fill}} l cccc}
                \toprule
                Gap length & $5$ & $10$ & $20$ & $40$ \\
                \midrule
                \multicolumn{5}{l}{\textit{Effective number of components}} \\
                GBVI        & $1.49_{\pm 0.03}$ & $1.81_{\pm 0.01}$ & $2.27_{\pm 0.02}$ & $3.16_{\pm 0.08}$ \\
                No momentum & $1.00_{\pm 0.00}$ & $1.00_{\pm 0.00}$ & $1.01_{\pm 0.01}$ & $1.01_{\pm 0.01}$ \\
                learned-GSF & $1.47_{\pm 0.02}$ & $1.79_{\pm 0.02}$ & $2.29_{\pm 0.01}$ & $3.14_{\pm 0.03}$ \\
                \midrule
                \multicolumn{5}{l}{\textit{Share of hypotheses retained} ($\uparrow$)} \\
                GBVI        & $\mathbf{0.99}_{\pm 0.01}$ & $\mathbf{0.96}_{\pm 0.01}$ & $\mathbf{0.92}_{\pm 0.01}$ & $\mathbf{0.82}_{\pm 0.02}$ \\
                No momentum & $0.77_{\pm 0.01}$ & $0.64_{\pm 0.02}$ & $0.51_{\pm 0.01}$ & $0.26_{\pm 0.01}$ \\
                learned-GSF & $0.94_{\pm 0.01}$ & $0.83_{\pm 0.01}$ & $0.75_{\pm 0.01}$ & $0.47_{\pm 0.02}$ \\
                \bottomrule
            \end{tabular*}
            \end{revblock}
        \end{minipage}
        \hfill
        \begin{minipage}[t]{0.47\textwidth}
            \begin{revblock}
            \centering
            \caption{Return of policies trained on the frozen beliefs with PPO and with a second learner (SAC on Light-Dark, DQN on Atari under the fixed curtain), at a smaller training budget than Table~\ref{tab:results}.}
            \label{tab:policy_learners_main}
            \scriptsize
            \setlength{\tabcolsep}{2pt}
            \begin{tabular*}{\linewidth}{@{\extracolsep{\fill}} l ccc}
                \toprule
                & GBVI & RG-LRU & LRU \\
                \midrule
                \multicolumn{4}{l}{\textit{PPO}} \\
                Light-Dark & $\mathbf{0.85}_{\pm 0.01}$ & $0.80_{\pm 0.02}$ & $0.78_{\pm 0.02}$ \\
                Bowling    & $\mathbf{31.94}_{\pm 0.39}$ & $28.17_{\pm 0.42}$ & $27.43_{\pm 0.23}$ \\
                BeamRider  & $\mathbf{1195}_{\pm 24}$ & $981_{\pm 44}$ & $953_{\pm 33}$ \\
                \midrule
                \multicolumn{4}{l}{\textit{Second learner (SAC or DQN)}} \\
                Light-Dark & $\mathbf{0.81}_{\pm 0.01}$ & $0.74_{\pm 0.01}$ & $0.70_{\pm 0.02}$ \\
                Bowling    & $\mathbf{33.28}_{\pm 0.36}$ & $25.24_{\pm 0.96}$ & $21.84_{\pm 0.44}$ \\
                BeamRider  & $\mathbf{1849}_{\pm 26}$ & $1593_{\pm 51}$ & $1187_{\pm 21}$ \\
                \bottomrule
            \end{tabular*}
            \end{revblock}
        \end{minipage}
        \vspace{-8pt}
    \end{table*}

    To measure belief error directly, we also compare GBVI with the baselines on Area Search, a UAV search-and-rescue domain following~\citet{shrinking_pomcp_zhang, assured_autonomy_dubey}: a UAV searches the AirSim city~\citep{airsim_shah} for two moving vehicles with a limited-range, line-of-sight sensor (Figure~\ref{fig:environments}). Each vehicle follows the roads and produces a noisy position reading only while inside the sensor region; once it turns a corner or leaves the range, the belief has to be carried by the motion model along every road it could have taken until it comes back into view. How long it stays out of view is set by the scenario and is the gap length we vary.

    The vehicles' motion and sensor models are known, so the exact posterior is a grid filter per vehicle. All methods are the belief networks of Section~\ref{sec:baselines}, trained on Area Search trajectories as in Section~\ref{sec:return_experiments}, evaluated on the same fixed UAV route and readings within a scenario, and read out to a distribution over cells by a probe of the same form for every method~\citep{believer_wang}, fit on training episodes and frozen before evaluation.

    We measure the Wasserstein--Fisher--Rao distance~\citep{wfr_chizat, hellinger_kantorovich_liero} between the probed belief and the exact posterior. The ground cost is the shortest road path, and the cutoff is one block: beyond it, mass is removed and re-created rather than moved. The optimal coupling splits the squared distance into a transport part, mass in the wrong place, and a reweighting part, mass missing or in excess (Appendix~\ref{sec:area_search_details}). Table~\ref{tab:area_search} reports both parts averaged over steps and episodes, together with the mass on the vehicle's cell on the last step before it returns to view, and supports the following.

    \textit{GBVI has the lowest belief error, and the split locates where each baseline fails.} Its WFR$^2$ of $0.11$ is a third of the next best, WBU at $0.30$, with both parts below $0.07$; RG-LRU and WBU lose almost entirely on reweighting, mass on the wrong road, while ESCORT, HVAE and Believer lose on both parts. On the last step before the vehicle returns to view, GBVI holds $0.23$ of its mass on the vehicle's cell against at most $0.13$ for any baseline, so the hypothesis the returning observation supports is still in its belief.

\begin{figure*}[t]
        \centering
        \begin{subfigure}[b]{0.32\textwidth}
            \centering
            \includegraphics[width=0.85\textwidth]{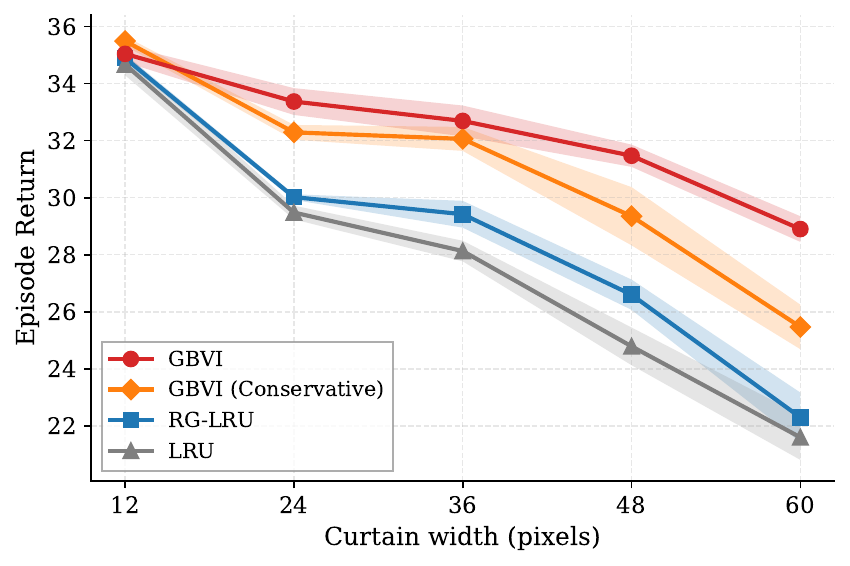}
            \caption{}
            \label{fig:bowling_baselines}
        \end{subfigure}
        \hfill
        \begin{subfigure}[b]{0.32\textwidth}
            \centering
            \includegraphics[width=0.85\textwidth]{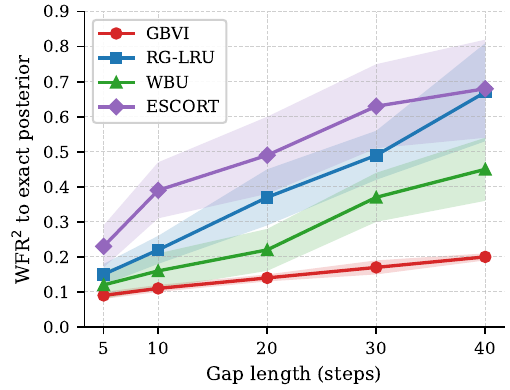}
            \caption{}
            \label{fig:area_search_gap}
        \end{subfigure}
        \hfill
        \begin{subfigure}[b]{0.32\textwidth}
            \centering
            \includegraphics[width=0.85\textwidth]{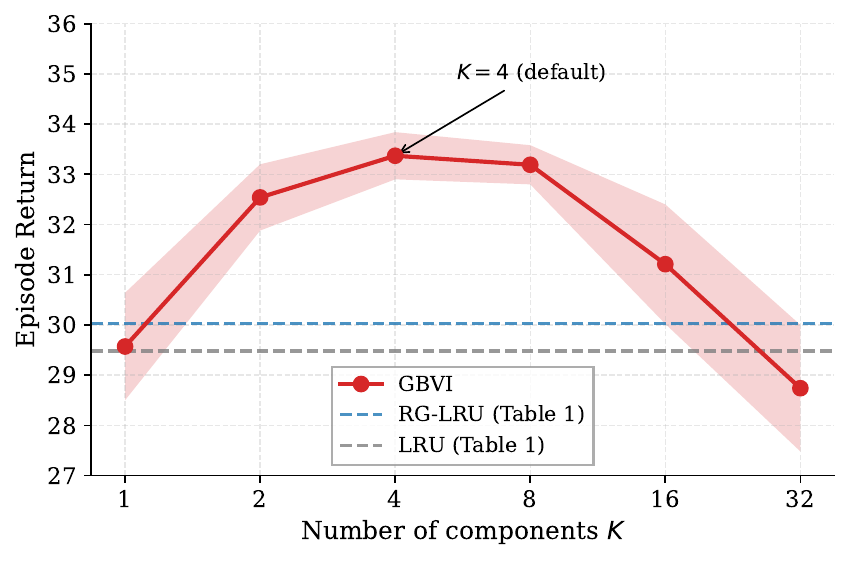}
            \caption{}
            \label{fig:bowling_K_sweep}
        \end{subfigure}
        \vspace{-4pt}
        \caption{(a) Return on Bowling against curtain width for GBVI, its transport-only variant, RG-LRU and LRU. (b) Belief error on Area Search against gap length, for GBVI and one baseline per group of Table~\ref{tab:results}. (c) Return on Bowling against the number of components $K$ at width $24$.}
        \label{fig:bowling_sweep}
        \vspace{-8pt}
    \end{figure*}

    \textit{The baselines' error grows with the gap, and GBVI's rises far more slowly.} Against the gap length (Figure~\ref{fig:area_search_gap}), RG-LRU's error rises from $0.15$ at $5$ steps to $0.67$ at $40$, WBU's to $0.45$ and ESCORT's to $0.68$, whereas GBVI's rises from $0.09$ to $0.20$; at $5$ steps WBU is within $0.03$ of GBVI, so the advantage is in carrying the hypotheses through the gap (Appendix~\ref{sec:area_search_gap}).

    \rev{\textit{When the roads outnumber the components, the belief either becomes coarser or loses a hypothesis, depending on $K$, and the split identifies which of the two occurs.} As the vehicle passes one to four intersections during a gap of fixed length, the reweighting part rises from $0.09$ to $0.47$ for $K=1$ and from $0.11$ to $0.39$ for $K=2$, so these beliefs lose roads (Corollary~\ref{cor:lost_hypothesis}). In contrast, for GBVI ($K=4$) it stays at or below $0.14$ and the error grows mainly in the transport part, so its belief becomes coarser instead of losing the roads (Appendix~\ref{sec:area_search_intersections}).}

    \rev{\textit{With the momentum the components move apart as the gap grows, and without it they merge and the hypotheses are lost.} Table~\ref{tab:overlap_main} compares GBVI with the same model with the momentum removed during the gap, and with learned-GSF, which keeps the transport of GBVI and updates the weights by the product of Section~\ref{sec:belief_hierarchy}. For GBVI, the effective number of components ($1$ when all coincide, $K=4$ when none overlap) rises from $1.49$ to $3.16$ as the gap grows from $5$ to $40$ steps. With the momentum removed, it stays at $1.00$ to $1.01$, and the share of hypotheses retained falls from $0.77$ to $0.26$, whereas GBVI retains $0.99$ to $0.82$. However, separate components are not enough, because the weights can still lose the hypotheses. The components of learned-GSF are as far apart as those of GBVI, and the share it retains nevertheless falls from $0.94$ to $0.47$ (Appendix~\ref{sec:area_search_overlap}).}

    \subsection{Ablation Study} \label{sec:ablation_study}
        Figure~\ref{fig:bowling_sweep} reports two ablations on Bowling under the fixed curtain (5M steps, 100 episodes per configuration). \textit{The advantage of GBVI grows with the gap, and transport alone carries part of it:} widening the curtain from 12 to 60 pixels lengthens the time the ball spends behind it, GBVI's return falls the least (width 60: $28.9$ against RG-LRU $22.3$ and LRU $21.6$; Figure~\ref{fig:bowling_baselines}), and the transport-only variant, which keeps the Hamiltonian flow but fixes the weights, sits between them, since carrying the components through the gap helps but without reweighting the belief cannot shift mass onto the component the reveal supports (Appendix~\ref{sec:bowling_baselines}). Replacing the Hamiltonian flow by a Langevin SDE over the $K$ components or a continuous Langevin chain reaches comparable returns; Leapfrog is kept for its volume preservation and narrowest bands, a choice of stability rather than a structural requirement (Appendix~\ref{sec:bowling_instantiations}). \textit{The belief needs more than one component:} sweeping $K \in \{1, 2, 4, 8, 16, 32\}$ at width $24$ gives an inverted U (Figure~\ref{fig:bowling_K_sweep}), with $K{=}1$ collapsing GBVI to a single closed-form Gaussian at $29.6$, level with RG-LRU ($30.0$) and LRU ($29.5$), the peak at $K{=}4$ ($33.4$) and $K{=}8$ ($33.2$), and $K{=}32$ falling to $28.7$ as the weight spread over thirty-two components is too thin for the policy to read; the rise from $K{=}1$ is the gain from letting the belief hold more than one hypothesis, which is what the semi-implicit construction of Section~\ref{sec:approach} exists for (Appendix~\ref{sec:bowling_K_sweep}).

\section{Conclusion} \label{sec:conclusion}
    We address belief approximation in POMDPs over long periods in which observations arrive but carry no information about the latent state. Over such a period the belief has to be carried forward consistently, and when an informative observation returns it has to be corrected in a single update. Any change in a belief decomposes into transport, which moves mass, and reweighting, which adjusts it in place. Generative Belief Variational Inference (GBVI) realizes this decomposition on a set of semi-implicit components: a memory-conditioned Hamiltonian flow transports them without letting two collapse, and a gated recurrent memory reweights them, both learned from observations alone. GBVI attains the highest return or ties for it on Symmetric Light-Dark and on Atari under fixed and flickering curtains. On Area Search its error against the exact posterior is lowest on both parts and grows far more slowly with the gap than every baseline's. The decomposition also locates where each baseline fails, a lens for designing belief representations beyond GBVI. Due to space constraints, we defer the discussion of limitations and future work to Appendix~\ref{sec:limitations}.

\section*{Acknowledgments}
    This material is based upon work supported by the U.S. National Science Foundation under Award No. 2238815. Any opinions, findings and conclusions or recommendations expressed in this material are those of the author(s) and do not necessarily reflect the views of the U.S. National Science Foundation.

\section*{Ethics Statement}
    This work studies belief approximation in simulated partially observable environments. All experiments use publicly available Atari games and two simulated tasks; no human subjects, personal data, or sensitive information are involved. The method is a general-purpose belief representation for reinforcement learning, and we do not foresee harmful applications specific to this work. The authors have read and adhere to the ICLR Code of Ethics.

\section*{Reproducibility Statement}
    We have taken several steps to make our results reproducible. The main paper and appendix describe the proposed method, experimental setup, environments, evaluation procedures, and implementation details needed to understand and reproduce our experiments: the per-timestep update is given in Algorithm~\ref{alg:gbvi}, the assumptions and proofs of the theoretical results in Appendices~\ref{sec:assumptions} and~\ref{sec:theoretical_analysis}, the architectures, training procedure, hyperparameters, curtain placements, preprocessing, and evaluation protocol with seeds in Appendix~\ref{sec:experiment_details}, and the Area Search environment, exact posterior, probe, and belief-error metric in Appendix~\ref{sec:area_search_details}. In addition, we provide the source code as supplementary material on OpenReview, including the code needed to train and evaluate our method and the baselines and to reproduce the main results reported in the paper.

\section*{AI Use Statement}
    In this work, we have not used generative AI tools to generate synthetic datasets, to develop the conceptual framework or the research questions, to propose hypotheses, to clean or reformat datasets, or to run experiments; assisting with translation is not applicable to this work. We used generative AI tools for the following tasks. For writing, we used them to improve the readability of the paper, and to condense the text to the page limit. For retrieval and discovery, we used them to summarize existing literature and to locate related work, and we manually verified every reference. For research execution, we used them to assist in implementing the baseline methods and the controlled-gap evaluation script of Appendix~\ref{sec:area_search_gap}, and to produce the code for the tables and figures; all AI-assisted code was reviewed and tested by the authors. We take responsibility for the final content of this work, including all text, claims, code, and artifacts produced with the aid of generative AI.

\bibliography{references}
\bibliographystyle{iclr2027_conference}

\appendix
\section{Limitations and Future Work} \label{sec:limitations}
    GBVI represents the belief with a fixed number $K$ of diagonal Gaussian components. A hypothesis can only be represented where a component already sits. $K$ therefore has to match the ambiguity of the domain (Figure~\ref{fig:bowling_K_sweep}). Letting components be created and removed is a natural extension. GBVI also assumes that the latent state evolves continuously (Assumption~\ref{asm:smooth_latent}). When the state jumps, the belief falls behind. It can still recover once observations return, because the components never collapse (Appendix~\ref{sec:expressiveness_synthetic}). Finally, the belief is trained before the policy and then frozen. This isolates the effect of the representation but keeps the belief from adapting to the states the policy later visits. Fine-tuning the belief on on-policy data once the policy has stabilized is the next step.

\section{Notation and Abbreviations} \label{sec:notation_abbreviations}
This section provides reference tables for the mathematical notation and abbreviations used throughout the paper.

\subsection{Notation} \label{sec:notation}
\begin{table}[t!]
    \centering
    \caption{Summary of Notation. Symbols introduced in the SIVI and Hamiltonian dynamics background (e.g., $z$, $\psi$, $U(\psi)$, $H(\psi,p)$) are listed below in their sequential, history-conditioned form used in GBVI (e.g., $z_t$, $\psi_t^{(k)}$, $U_\theta(\psi;\tilde{h}_t)$, $H(\psi,p;\tilde{h}_t)$).}
    \label{tab:notation}
    \begin{tabular}{cl}
    \toprule
    \textbf{Symbol} & \textbf{Description} \\
    \midrule
    \multicolumn{2}{l}{\textit{POMDP}} \\
    $\mathcal{S}, \mathcal{A}, \Omega$ & State, action, and observation spaces \\
    $s_t, a_t, o_t$ & Latent state, action, and observation at timestep $t$ \\
    $T(s' \mid s, a)$ & Transition function \\
    $R(s, a)$ & Reward function \\
    $O(o \mid s', a)$ & Observation function \\
    $\gamma$ & Discount factor, $\gamma \in [0, 1)$ \\
    $h_t$ & Action-observation history up to timestep $t$ \\
    $b_t(s)$ & Belief at timestep $t$, $b_t(s) = p(s_t = s \mid h_t)$ \\
    $\eta$ & Normalization constant in Bayes' belief update \\
    \midrule
    \multicolumn{2}{l}{\textit{Variational Inference}} \\
    $\phi$ & Variational parameters \\
    $\mathcal{L}(\phi)$ & Evidence lower bound (ELBO) \\
    \midrule
    \multicolumn{2}{l}{\textit{Recurrent Encoding}} \\
    $\tilde{h}_t$ & Recurrent hidden state at timestep $t$ ($\tilde{h}_0$ learned) \\
    $f_\theta$ & Parameterized recurrent update function with parameters $\theta$ \\
    \midrule
    \multicolumn{2}{l}{\textit{GBVI}} \\
    $K$ & Number of mixture components \\
    $\mathcal{Z} \subseteq \mathbb{R}^d$ & Learned latent space of dimension $d$ \\
    $z_t$ & Latent representation of underlying state at timestep $t$ \\
    $x_t, \hat{x}_t$ & Encoder feature of $o_t$; RG-LRU input $\hat{x}_t = [x_t; a_{t-1}]$ \\
    $\psi_t^{(k)}, \psi_t$ & $k$-th persistent component in $\mathbb{R}^{2d}$; full set $\psi_t = \{\psi_t^{(k)}\}_{k=1}^K$ \\
    $\mu_t^{(k)}, \sigma_t^{(k)}$ & Mean and standard deviation of $k$-th Gaussian component \\
    $\mathcal{N}(\cdot \mid \mu, \Sigma)$ & Gaussian density with mean $\mu$ and covariance $\Sigma$ \\
    $q(z_t \mid \psi_t^{(k)})$ & Per-component Gaussian conditional \\
    $q_\phi(\psi_t \mid \tilde{h}_t)$ & History-conditioned mixing distribution \\
    $\pi_k(\tilde{h}_t), \pi(\tilde{h}_t)$ & Mixture weight of component $k$; full vector in $\Delta^{K-1}$ \\
    $\delta$ & Dirac delta function \\
    $h_\phi(z_t \mid \tilde{h}_t)$ & Marginal variational belief at timestep $t$ \\
    $r_t, i_t, \alpha_t$ & Recurrence gate, input gate, and decay factor in RG-LRU \\
    $\mathrm{sig}(\cdot), \odot$ & Sigmoid function; element-wise multiplication \\
    $W_r, W_i, \beta_r, \beta_i, \Lambda, c$ & Learnable parameters in RG-LRU \\
    $U_\theta(\psi; \tilde{h}_t)$ & Memory-conditioned potential energy \\
    $H(\psi, p; \tilde{h}_t)$ & Memory-conditioned Hamiltonian, $U_\theta + \tfrac{1}{2}\|p\|^2$ \\
    $p_t^{(k)}, I$ & Momentum for component $k$, sampled from $\mathcal{N}(0, I)$ \\
    $\epsilon, L$ & Leapfrog step size and number of steps per timestep \\
    $\nabla_\psi U_\theta$ & Gradient of $U_\theta$ with respect to $\psi$ \\
    $b_t$ & Flattened belief summary input to PPO, $b_t \in \mathbb{R}^{K(2d+1)}$ \\
    \bottomrule
    \end{tabular}
\end{table}

Table~\ref{tab:notation} summarizes the key symbols, organized by their role in POMDPs, semi-implicit variational inference, recurrent encoding and Hamiltonian dynamics, and the GBVI architecture.

\subsection{List of Abbreviations} \label{sec:abbreviations}
\begin{table}[t!]
    \centering
    \caption{List of Abbreviations.}
    \label{tab:abbreviations}
    \begin{tabular}{cl}
    \toprule
    \textbf{Abbreviation} & \textbf{Full Form} \\
    \midrule
    \multicolumn{2}{l}{\textit{POMDP}} \\
    POMDP & Partially Observable Markov Decision Process \\
    \midrule
    \multicolumn{2}{l}{\textit{Variational Inference and Belief Geometry}} \\
    VI & Variational Inference \\
    ELBO & Evidence Lower Bound \\
    SIVI & Semi-Implicit Variational Inference \\
    WFR & Wasserstein--Fisher--Rao \\
    \midrule
    \multicolumn{2}{l}{\textit{Recurrent Encoding and Hamiltonian Dynamics}} \\
    LSTM & Long Short-Term Memory \\
    GRU & Gated Recurrent Unit \\
    LRU & Linear Recurrent Unit \\
    RG-LRU & Real-Gated Linear Recurrent Unit \\
    ODE & Ordinary Differential Equation \\
    \midrule
    \multicolumn{2}{l}{\textit{GBVI Architecture and Baselines}} \\
    GBVI & Generative Belief Variational Inference \\
    PPO & Proximal Policy Optimization \\
    \bottomrule
    \end{tabular}
\end{table}

Table~\ref{tab:abbreviations} lists the abbreviations used throughout the paper, organized by their role in POMDPs, semi-implicit variational inference, recurrent encoding and Hamiltonian dynamics, and the GBVI architecture and baselines.

\section{GBVI Algorithm} \label{app:algorithm}

Algorithm~\ref{alg:gbvi} summarizes the per-timestep belief update of GBVI: the components of Section~\ref{sec:belief_hierarchy} are transported by the Hamiltonian flow of Section~\ref{sec:transport} and reweighted by the gated recurrent memory of Section~\ref{sec:reweighting}.

\begin{algorithm}[t!]
    \caption{GBVI Algorithm}
    \label{alg:gbvi}
    \begin{algorithmic}[1]
    \Require Previous memory $\tilde{h}_{t-1}$, components $\{\psi_{t-1}^{(k)}\}_{k=1}^{K}$, previous action $a_{t-1}$, observation $o_t$
    \Require Encoder $E_\phi$, RG-LRU $f_\theta$, potential $U_\theta$, weight head $W_\pi$, actor $\pi_\zeta$, critic $V_\zeta$
    \Require Leapfrog step size $\epsilon$, steps $L$
    \State $x_t \gets E_\phi(o_t)$ \Comment{encode observation}
    \State $\hat{x}_t \gets [x_t;\, a_{t-1}]$ \Comment{memory input}
    \State $\tilde{h}_t \gets f_\theta(\tilde{h}_{t-1}, \hat{x}_t)$ \Comment{RG-LRU recurrence, Eq.~\ref{eq:rglru_recurrence}}
    \State $\pi(\tilde{h}_t) \gets \mathrm{softmax}(W_\pi \tilde{h}_t)$ \Comment{mixture weights}
    \For{$k = 1, \ldots, K$}
        \State $p_t^{(k)} \sim \mathcal{N}(0, I_{2d})$ \Comment{fresh momentum}
        \State $\psi_t^{(k)} \gets \textsc{Leapfrog}(\psi_{t-1}^{(k)}, p_t^{(k)};\, \tilde{h}_t)$ \Comment{Hamiltonian flow, Eq.~\ref{eq:leapfrog_background}}
    \EndFor
    \State $b_t \gets \mathrm{flatten}\!\big(\{(\mu_t^{(k)}, \sigma_t^{(k)})\}_{k=1}^{K},\ \pi(\tilde{h}_t)\big) \in \mathbb{R}^{K(2d+1)}$ \Comment{belief summary}
    \State $p(a \mid b_t) \gets \pi_\zeta([x_t;\, b_t]),\quad V(b_t) \gets V_\zeta([x_t;\, b_t])$ \Comment{policy \& value}
    \Ensure $\tilde{h}_t$, $\{\psi_t^{(k)}\}_{k=1}^{K}$, $b_t$, $p(a \mid b_t)$, $V(b_t)$
    \Statex
    \Function{Leapfrog}{$\psi, p;\, \tilde{h}$}
        \State $p \gets p - \tfrac{\epsilon}{2}\, \nabla_\psi U_\theta(\psi;\, \tilde{h})$ \Comment{initial half-kick}
        \For{$\ell = 1, \ldots, L-1$}
            \State $\psi \gets \psi + \epsilon\, p$
            \State $p \gets p - \epsilon\, \nabla_\psi U_\theta(\psi;\, \tilde{h})$ \Comment{drift, kick}
        \EndFor
        \State $\psi \gets \psi + \epsilon\, p$ \Comment{final drift}
        \State $p \gets p - \tfrac{\epsilon}{2}\, \nabla_\psi U_\theta(\psi;\, \tilde{h})$ \Comment{half-kick}
        \State \Return $\psi$
    \EndFunction
    \end{algorithmic}
\end{algorithm}
\section{Background} \label{sec:background}
    \subsection{Partially Observable Markov Decision Processes} \label{sec:pomdps}
        A partially observable Markov decision process (POMDP)~\citep{pomdps_definition_astrom} is formalized as a tuple $\langle \mathcal{S}, \mathcal{A}, T, R, \Omega, O, \gamma \rangle$, where $\mathcal{S}$ and $\mathcal{A}$ are the state and action spaces, $T(s' \mid s, a)$ is the transition function giving the probability of reaching $s'$ from $s$ via action $a$, $R(s, a)$ is the reward function, $\Omega$ is the observation space, $O(o \mid s', a)$ is the observation function giving the probability of observing $o$ after reaching $s'$ via action $a$, and $\gamma \in [0, 1)$ is the discount factor. At each discrete timestep $t \in \{0, 1, 2, \ldots\}$, the environment occupies a latent state $s_t \in \mathcal{S}$, the agent selects an action $a_t \in \mathcal{A}$, and the environment transitions to $s_{t+1} \sim T(\cdot \mid s_t, a_t)$ and emits an observation $o_{t+1} \sim O(\cdot \mid s_{t+1}, a_t)$. Unlike a Markov decision process, the agent does not directly observe $s_t$.

        Because the state is hidden, the agent reasons about it through the history of past actions and observations up to timestep $t$, denoted $h_t = (a_0, o_1, a_1, o_2, \ldots, a_{t-1}, o_t)$. The sufficient statistic for this history is the belief $b_t(s) = p(s_t = s \mid h_t)$, the posterior distribution over the latent state at timestep $t$ conditioned on the history~\citep{pomdps_framework_kaelbling}. After taking action $a_t$ and observing $o_{t+1}$, the belief evolves via Bayes' rule:
        \begin{equation}
            b_{t+1}(s') = \eta \, O(o_{t+1} \mid s', a_t) \sum_{s \in \mathcal{S}} T(s' \mid s, a_t)\, b_t(s),
            \label{eq:bayes_belief_update}
        \end{equation}
        where $\eta$ is a normalization constant ensuring $\sum_{s' \in \mathcal{S}} b_{t+1}(s') = 1$. The sum is the prediction step and the product with $O$ the correction step; Proposition~\ref{prop:bayes_decomposition} writes this update on a set of weighted components. The optimal policy in a POMDP can be expressed as a mapping from beliefs to actions~\citep{pomdps_framework_kaelbling}, reducing sequential decision-making to maintaining an accurate belief representation along the trajectory.

        The shape of $b_t$ depends on how informative $h_t$ is about $s_t$: when multiple latent states are consistent with $h_t$, $b_t$ places mass on each of them and takes on a complex, potentially multi-modal shape. Representing such belief shapes tractably along the trajectory is the central challenge addressed in this work.

    \subsection{Wasserstein--Fisher--Rao Geometry} \label{sec:wfr}
        The Bayes update of Eq.~\eqref{eq:bayes_belief_update} changes the belief in two ways: the prediction step moves probability mass through the transition, and the correction step scales it in place by the likelihood of the observation. The Wasserstein--Fisher--Rao (WFR) geometry~\citep{wfr_chizat, hellinger_kantorovich_liero} makes this distinction formal for any change of a distribution. A path $\rho_t$ from one distribution to another is driven by a velocity field $v_t$, which transports mass, and a growth rate $g_t$, which creates or removes it where it is, through the continuity equation with a source term, and the squared WFR distance is the least cost of such a path,
        \begin{equation}
            \mathrm{WFR}_\delta^2(\rho_0, \rho_1) = \inf_{(\rho_t, v_t, g_t)} \int_0^1 \!\! \int \big( \|v_t\|^2 + \delta^2 g_t^2 \big)\, d\rho_t \, dt
            \quad \text{s.t.} \quad \partial_t \rho_t + \nabla \cdot (\rho_t v_t) = \rho_t g_t .
            \label{eq:wfr_dynamic}
        \end{equation}
        The first term is the Wasserstein (transport) cost and the second the Fisher--Rao (reweighting) cost; $\delta$ sets the price of creating a unit of mass relative to moving it, and beyond a distance of $\pi\delta$ it is cheaper to remove mass and re-create it than to move it, so $\pi\delta$ acts as a cutoff on how far transport reaches. Section~\ref{sec:related_work} uses this decomposition to name the two requirements on a belief representation, Proposition~\ref{prop:bayes_decomposition} writes the Bayes update in its terms, and Appendix~\ref{sec:area_search_details} uses the distance, with its split into a transport and a reweighting part, as the belief-error metric on Area Search.

        Neither operation can be computed directly on a continuous distribution, so work in this geometry represents the distribution by a finite set of weighted components, $\rho = \sum_{k=1}^{K} \pi_k\, q(\cdot \mid \psi_k)$, on which the two operations become concrete: transport moves the component parameters $\psi_k$ and reweighting changes the weights $\pi_k$. Given a target functional, such as the negative log-likelihood of data~\citep{wfr_mixtures_yan} or the KL divergence to a known posterior~\citep{gaussian_vi_lambert}, its WFR gradient flow prescribes both updates, and the Fisher--Rao part is multiplicative, so a component with zero weight never regains mass and transport alone is slow to reach a distant region~\citep{wfr_mixtures_yan}. A POMDP with unknown transition and observation models offers no such functional; Section~\ref{sec:approach} therefore keeps the representation, a set of components that are moved and reweighted, but learns the two updates from observations

    \subsection{Semi-Implicit Variational Inference} \label{sec:sivi}
        Variational inference (VI)~\citep{variational_inference_kingma} approximates an intractable posterior $p(z \mid o)$~--- the distribution over a latent variable $z$ given an observation $o$~--- with a tractable distribution $q_\phi(z)$ parameterized by $\phi$, learned by maximizing the evidence lower bound (ELBO)
        \begin{equation}
            \mathcal{L}(\phi) = \mathbb{E}_{z \sim q_\phi(z)}[\log p(o, z) - \log q_\phi(z)].
            \label{eq:elbo}
        \end{equation}
        The $\log q_\phi(z)$ term requires $q_\phi$ to admit a closed-form density, restricting the variational family to analytic distributions such as Gaussians, Gaussian mixtures, and normalizing flows~\citep{normalizing_flows}.
        
        Semi-implicit variational inference (SIVI)~\citep[SIVI;][]{sivi_yin} lifts this restriction through a hierarchical construction that defines the variational distribution as the marginal of a generative process rather than a member of a parametric family. Rather than parameterizing $q_\phi(z)$ directly, SIVI introduces an auxiliary variable $\psi$, which plays the role of a stochastic parameter for an analytic conditional distribution $q(z \mid \psi)$. The variable $\psi$ is itself drawn from a mixing distribution $q_\phi(\psi)$, giving a two-stage hierarchy
        \begin{equation}
            z \sim q(z \mid \psi), \qquad \psi \sim q_\phi(\psi).
            \label{eq:sivi_hierarchy}
        \end{equation}
        Marginalizing $\psi$ gives the variational distribution
        \begin{equation}
            h_\phi(z) = \int q(z \mid \psi) \, q_\phi(\psi) \, d\psi.
            \label{eq:sivi_marginal}
        \end{equation}
        The conditional $q(z \mid \psi)$ is required to be explicit, but the mixing distribution $q_\phi(\psi)$ can be implicit~--- for example, the output of a neural network transforming random noise. SIVI's surrogate ELBO requires only the density of $q(z \mid \psi)$, not of the marginal $h_\phi(z)$, so $h_\phi(z)$ inherits the flexibility of the implicit $q_\phi(\psi)$ while remaining tractable to optimize, capturing skewness, multimodality, and other features beyond analytic families. The variational distribution is thus determined by the generative process that produces it, not by a closed-form density family chosen in advance.
        
        Although SIVI lifts the closed-form density constraint, applying its generative-process construction to POMDPs requires adaptation. SIVI is formulated for approximating a single posterior $p(z \mid o)$ over a latent variable $z$ given an observation $o$, with no notion of time. In the POMDP setting of Section~\ref{sec:pomdps}, the relevant posterior is instead a sequence of distributions over a latent $z_t$, one per timestep $t$, with the conditioning input being the action-observation history $h_t$ rather than a single observation. Adapting SIVI to this setting requires conditioning the hierarchy on the history at each timestep, giving $q(z_t \mid \psi_t, h_t)$ and $q_\phi(\psi_t \mid h_t)$, where $\psi_t$ denotes the auxiliary variable at timestep $t$. Since $h_t$ grows with $t$ while a neural network conditioning input must have fixed dimensionality, this in turn requires a mechanism to compress the variable-length history into a fixed-dimensional summary, which we discuss next.

    \subsection{Recurrent Encoding and Hamiltonian Dynamics} \label{sec:recurrent_hamiltonian}
        Recurrent neural networks compress variable-length sequences into fixed-dimensional representations, making them a natural fit for conditioning the SIVI hierarchy on the history $h_t$. A recurrent network maintains a fixed-dimensional hidden state $\tilde{h}_t$ that is updated incrementally as new actions and observations arrive,
        \begin{equation}
            \tilde{h}_t = f_\theta(\tilde{h}_{t-1}, a_{t-1}, o_t),
            \label{eq:recurrent_update}
        \end{equation}
        where $f_\theta$ is a parameterized recurrent update function and $\tilde{h}_0$ is a learned initial state. Common instantiations of $f_\theta$ include LSTMs~\citep{lstm_hochreiter}, GRUs~\citep{gru_cho}, linear recurrent units~\citep{lru_orvieto}, and the gated linear recurrent units used in Griffin~\citep{rglru_de}, each trading off memory capacity, training stability, and computational cost.

        \textbf{Gated linear recurrences.} The linear recurrent unit (LRU)~\citep{lru_orvieto} updates its state by $\tilde{h}_t = \alpha \odot \tilde{h}_{t-1} + \sqrt{1 - \alpha^2} \odot \hat{x}_t$ with a fixed diagonal decay $\alpha$ and an input $\hat{x}_t$; the decay is the same on every step, so the state cannot decide per step whether to keep or overwrite what it holds. The RG-LRU~\citep{rglru_de} makes the decay and the input scale depend on the input through two gates,
        \begin{equation}
            r_t = \mathrm{sig}(W_r \hat{x}_t + \beta_r), \qquad
            i_t = \mathrm{sig}(W_i \hat{x}_t + \beta_i), \qquad
            \alpha_t = \exp\!\left(-c \cdot \mathrm{softplus}(\Lambda) \odot r_t\right),
            \label{eq:rglru_gates}
        \end{equation}
        with sigmoid $\mathrm{sig}$, element-wise product $\odot$, learnable $W_r, W_i, \beta_r, \beta_i$, a learnable vector $\Lambda$ with one entry per hidden unit, and a scalar $c$. The recurrence gate $r_t$ sets the decay $\alpha_t$: near zero it makes $\alpha_t$ close to one and the state is held, near one it lets the input overwrite the state at the rate set by $\Lambda$. The input gate $i_t$ scales the input before it enters. Section~\ref{sec:reweighting} uses the recurrence of Eq.~\eqref{eq:rglru_recurrence} with these gates, and Appendix~\ref{sec:implementation_details} gives their initialization.

        \textbf{Hamiltonian dynamics.} Beyond compressing the history, sequential belief approximation also requires a mechanism for evolving the components of the generative process across timesteps while keeping them distinguishable. Hamiltonian dynamics~\citep{hmc_neal} provides such a mechanism for systems whose underlying dynamics evolve smoothly, covering both linear and nonlinear regimes (Appendix~\ref{sec:assumptions} delineates the scope). Given a position variable $\psi \in \mathbb{R}^{2d}$~--- which in our setting plays the role of the SIVI auxiliary variable from Section~\ref{sec:sivi}~--- and an auxiliary momentum variable $p \in \mathbb{R}^{2d}$, a Hamiltonian system is defined by the energy function
        \begin{equation}
            H(\psi, p) = U(\psi) + \tfrac{1}{2} \|p\|^2,
            \label{eq:hamiltonian_background}
        \end{equation}
        where $U(\psi)$ is the potential energy and $\tfrac{1}{2}\|p\|^2$ is the kinetic energy under unit mass. Hamilton's equations $\dot\psi = p$, $\dot p = -\nabla_\psi U(\psi)$ move $(\psi, p)$ along trajectories of constant energy. In practice they are integrated by the Leapfrog scheme~\citep{hmc_neal, hamiltonian_leimkuhler}, which advances one step of size $\epsilon$ by a half-step of momentum, a full step of position, and a second half-step of momentum,
        \begin{equation}
            \begin{aligned}
                p_{1/2} &= p - \tfrac{\epsilon}{2} \nabla_\psi U(\psi), \\
                \psi' &= \psi + \epsilon \, p_{1/2}, \\
                p' &= p_{1/2} - \tfrac{\epsilon}{2} \nabla_\psi U(\psi'),
            \end{aligned}
            \label{eq:leapfrog_background}
        \end{equation}
        and is applied $L$ times per timestep. The map $(\psi, p) \mapsto (\psi', p')$ is symplectic: it preserves phase-space volume exactly, for any $\epsilon$ and $L$, because each of its three sub-steps is a shear. Section~\ref{sec:transport} conditions the potential on the memory state, $U_\theta(\psi; \tilde{h}_t)$, and draws a fresh momentum per component at each timestep. \rev{With these independent momenta, the expected squared distance between two components after each transport step has a lower bound that does not decrease with the number of steps (Lemma~\ref{lem:separation}), which is the property Section~\ref{sec:transport} relies on.}

\section{Theoretical Analysis} \label{sec:theoretical_analysis}
\subsection{Assumptions} \label{sec:assumptions}
    Before stating our assumptions, we briefly delineate the class of dynamical systems to which Hamiltonian flow applies, since this scope underlies several of the assumptions below. Hamiltonian dynamics describes the evolution of a system through a smooth energy function on phase space, and applies to systems whose underlying state evolves continuously in time~\citep{hmc_neal,hamiltonian_leimkuhler}. This regime covers both linear dynamics, such as harmonic oscillators, and nonlinear dynamics, such as $n$-body gravitational systems and molecular dynamics, provided the energy landscape is differentiable and trajectories do not exhibit jumps. Symplectic integrators such as Leapfrog discretize these continuous trajectories while preserving phase-space volume~\citep{hamiltonian_leimkuhler}. Two regimes fall outside this scope: \emph{hybrid or discontinuous dynamics}, in which the latent state undergoes abrupt jumps (e.g., contact events in rigid-body systems, mode switches in switched systems), and \emph{dissipative or stochastic-dominated dynamics}, in which energy is not approximately conserved over the relevant horizon. GBVI's formulation targets the smooth regime, which covers the Atari occlusion POMDPs studied in this paper, where the underlying game state evolves continuously between frames. We now state the assumptions under which our analysis proceeds.
    
    \begin{assumption}[Explicit Conditional Distribution]
    \label{asm:explicit_conditional}
    The per-component conditional distribution $q(z_t \mid \psi_t)$ admits a closed-form density that is differentiable in $\psi_t$. In our instantiation, $q(z_t \mid \psi_t) = \mathcal{N}\!\left(z_t \mid \mu_t,\, \mathrm{diag}(\sigma_t)^2\right)$ with $\sigma_t > 0$ elementwise, where $\psi_t = (\mu_t, \log \sigma_t)$.
    \end{assumption}
    
    \begin{remark}
    This assumption is the only closed-form density requirement that GBVI imposes on its variational family, and it is intentionally placed on the conditional rather than the marginal. The SIVI surrogate ELBO~\citep{sivi_yin} evaluates densities only through $q(z_t \mid \psi_t)$ and never through the marginal $h_\phi(z_t \mid \tilde{h}_t)$, so the explicit-density requirement is fully discharged at the conditional level. This stands in contrast to existing variational POMDP methods---including diagonal-Gaussian approaches~\citep{deep_kalman_filters_krishnan,variational_recurrent_models_han,dreamer_hafner}, Gaussian-mixture variants~\citep{delip_tschiatschek}, and normalizing flows~\citep{forbes_chen}---which require the entire belief distribution to admit a tractable density. By restricting closed-form structure to the conditional, GBVI lifts the density restriction at the level of the per-step belief while retaining the tractability needed for optimization.
    \end{remark}
    
    \begin{assumption}[Sampleable Mixing Distribution]
    \label{asm:sampleable_mixing}
    The history-conditioned mixing distribution $q_\phi(\psi_t \mid \tilde{h}_t)$ is sampleable: for any $\tilde{h}_t$, the generative process in Eq.~\eqref{eq:gbvi_mixing_process} produces samples $\psi_t$ in finite computation. We do not require $q_\phi$ to admit a closed-form density.
    \end{assumption}
    
    \begin{remark}
        This assumption is what lets GBVI's per-step belief $h_\phi(z_t \mid \tilde{h}_t)$ take shapes beyond closed-form variational families. The SIVI surrogate ELBO needs only samples from $q_\phi$, not its density, so the transport of Section~\ref{sec:approach} can be any generative process that carries the components across steps: the memory-conditioned Hamiltonian flow of our main instantiation, the Langevin SDE variant, or the Langevin chain of Appendix~\ref{sec:bowling_instantiations}. The comparable returns across the three flows (Figure~\ref{fig:bowling_instantiations_appendix}) reflect this breadth: any flow that moves the components along the memory-conditioned potential without letting two collapse suffices, whether or not its marginal has a closed form. This is the relaxation that separates GBVI's variational family from those of prior POMDP belief methods, which fix a closed-form family before training (Section~\ref{sec:related_work}).
    \end{remark}
    
    \begin{assumption}[Smooth Energy Landscape]
    \label{asm:smooth_potential}
    The memory-conditioned potential $U_\theta(\psi;\, \tilde{h})$ is continuously differentiable in $\psi$ for every $\tilde{h}$, and its gradient is $L_U$-Lipschitz in $\psi$ uniformly over $\tilde{h}$: there exists $L_U > 0$ such that for all $\psi_1, \psi_2 \in \R^{2d}$ and all $\tilde{h}$,
    \begin{equation}
    \bigl\| \nabla_\psi U_\theta(\psi_1;\, \tilde{h}) - \nabla_\psi U_\theta(\psi_2;\, \tilde{h}) \bigr\| \,\leq\, L_U \, \bigl\| \psi_1 - \psi_2 \bigr\|.
    \end{equation}
    \end{assumption}
    
    \begin{remark}
    \label{rem:diffeomorphism}
    The $C^1$ regularity guarantees that the Leapfrog map (half-kick / drift / half-kick) is a diffeomorphism on phase space\rev{, so for fixed momenta it does not map two distinct points $(\psi, p)$ to the same image. The Lipschitz condition gives the contraction bound of Lemma~\ref{lem:bounded_contraction} and the separation bound of Lemma~\ref{lem:separation}, which is the guarantee that Section~\ref{sec:transport} relies on, and it} further ensures stability of the Leapfrog update under our chosen step size. In our instantiation, $U_\theta$ is a 3-layer MLP with SiLU activations (Table~\ref{tab:hyperparameters}); SiLU is selected over ReLU precisely because it yields a $C^1$ potential, satisfying this assumption by construction. Architectures with non-differentiable activations (e.g., ReLU) would produce a potential whose gradient is discontinuous at activation kinks, technically violating this assumption---though Leapfrog typically remains numerically stable in practice.
    \end{remark}
    
    \begin{assumption}[Stable Integrator Step Size]
    \label{asm:stable_stepsize}
    The Leapfrog step size $\epsilon$ and the Lipschitz constant $L_U$ from Assumption~\ref{asm:smooth_potential} satisfy $\epsilon L_U < 2$.
    \end{assumption}
    
    \begin{remark}
        This is the standard linear-stability condition for symplectic Leapfrog integration on a smooth potential~\citep{hmc_neal,hamiltonian_leimkuhler}: under it the integrator's update map has bounded operator norm, so component trajectories do not blow up over the $L$ Leapfrog steps applied per environment timestep. The condition is mild given GBVI's hyperparameters ($\epsilon = 0.1$, $L = 2$ Leapfrog steps; see Table~\ref{tab:hyperparameters}), and is consistent with Figure~\ref{fig:bowling_instantiations_appendix}, where the Hamiltonian flow has the narrowest standard-error bands of the three flows. \rev{Together with $\epsilon \le 1$, this assumption also gives $\epsilon^2 L_U < 2$, which makes the factors in the bounds of Lemmas~\ref{lem:bounded_contraction} and~\ref{lem:separation} positive.}
    \end{remark}
    
    \begin{assumption}[Smooth Latent Dynamics]
    \label{asm:smooth_latent}
    The environment's underlying state evolution, projected to the latent space $\mathcal{Z}$, follows trajectories that are continuous in time without abrupt jumps. Formally, there exists $L_{\mathrm{dyn}} > 0$ such that $\| z_{t+1} - z_t \| \leq L_{\mathrm{dyn}}$ for any consecutive latent states along an episode trajectory.
    \end{assumption}
    
    \begin{remark}
    This assumption places GBVI within the smooth-dynamics regime described in the preamble and excludes hybrid systems with contact events, mode switches, or other abrupt latent transitions---which would require event-driven integrators rather than smooth Hamiltonian flow. The Atari occlusion POMDPs studied in this paper satisfy this assumption: game state evolves continuously between frames under the underlying ALE dynamics, and the curtain occlusion mechanism modulates only the \emph{observation} of state, not the state itself. Domains with discontinuous latent transitions---rigid-body contact, switched control systems, abrupt regime changes in financial time series---fall outside GBVI's current scope and are discussed in Appendix~\ref{sec:limitations}.
    \end{remark}

    \subsection{Proofs} \label{sec:proofs}
        \begin{proof}[Proof of Proposition~\ref{prop:bayes_decomposition}]
            Write the belief as $b_t = \sum_{k=1}^{K} \pi_k\, q_k$ with $q_k = q(\,\cdot \mid \psi_t^{(k)})$, and let $T$ and $O$ be the transition and observation functions of Eq.~\eqref{eq:bayes_belief_update} for the action $a_t$. The prediction step is linear in the belief,
            \begin{equation*}
                (T b_t)(s') = \sum_{s} T(s' \mid s, a_t)\, b_t(s) = \sum_{k} \pi_k\, (T q_k)(s'),
            \end{equation*}
            so it acts on each component separately and leaves the weights unchanged. This is the transport, and $\bar q_k = T q_k$ is the predicted component. The correction step multiplies by $O(o_{t+1} \mid s', a_t)$ and renormalizes. Let $\ell_k = \sum_{s'} O(o_{t+1} \mid s', a_t)\, \bar q_k(s')$ be the evidence of $o_{t+1}$ under $\bar q_k$. Then
            \begin{equation*}
                b_{t+1}(s') = \frac{\sum_{k} \pi_k\, O(o_{t+1} \mid s', a_t)\, \bar q_k(s')}{\sum_{j} \pi_j\, \ell_j}
                = \sum_{k} \frac{\pi_k\, \ell_k}{\sum_{j} \pi_j\, \ell_j}\; \tilde q_k(s'),
                \qquad
                \tilde q_k = \frac{O(o_{t+1} \mid \cdot, a_t)\, \bar q_k}{\ell_k},
            \end{equation*}
            where each $\tilde q_k$ is a normalized distribution. Multiplying by $O$ and renormalizing changes the mass at each state without moving it, so together the new weights $\pi_k' = \pi_k \ell_k / \sum_j \pi_j \ell_j$ and the reshaped components $\tilde q_k$ are the reweighting. If $o_{t+1}$ carries no information about the state, $O(o_{t+1} \mid s', a_t)$ is the same constant $c$ for every $s'$, so $\ell_k = c$ for every $k$, $\pi' = \pi$, and $\tilde q_k = \bar q_k$. The decomposition is exact. GBVI keeps each component in the Gaussian family of Eq.~\eqref{eq:gbvi_per_component}: the flow's move of $\psi^{(k)} = (\mu, \log\sigma)$ realizes both $\bar q_k$ and $\tilde q_k$ by a projection onto this family, and the memory realizes the weight update. The projection is the approximation.
        \end{proof}

        \begin{proof}[Proof of Corollary~\ref{cor:lost_hypothesis}]
            Fix a period of $n$ steps without informative observations. A component is dropped when the representation retains no mass within the cutoff of it, and we assume that a dropped component is not re-created during the period. Let $D_n$ be the set of components dropped by the end of the period. Dropping is irreversible, so $D_n \subseteq D_{n+1}$. By Proposition~\ref{prop:bayes_decomposition}, the reweighting is the identity on every step of the period, and the prediction preserves the mass of each component. The mass of the exact posterior on the hypotheses of $D_n$ at the end of the period is therefore $m_n = \sum_{k \in D_n} \pi_k$, the mass those hypotheses held when they were dropped, and $m_n$ is nondecreasing in $n$. On the step before the next informative observation arrives, the representation's belief places no mass within the cutoff of the region where the exact posterior holds $m_n$, since every dropped hypothesis is farther than the cutoff from every retained component (on Area Search, on a different road). In the Wasserstein--Fisher--Rao distance with cutoff, mass that has no source within the cutoff cannot be transported and has to be created, at a cost of at least $c$ per unit of mass, where $c$ is the reweighting cost of one unit of mass (Appendix~\ref{sec:area_search_details}). Hence $\mathrm{WFR}^2 \ge c\, m_n$, and the bound is nondecreasing in $n$.
        \end{proof}

        \begin{lemma}[Bounded contraction under Leapfrog] \label{lem:bounded_contraction}
            Under Assumptions~\ref{asm:smooth_potential} and~\ref{asm:stable_stepsize}, with $\epsilon \le 1$, one Leapfrog step at a fixed memory state and a common momentum $p$ maps two components $\psi_1, \psi_2$ to $\psi_1', \psi_2'$ with
            \begin{equation*}
                \|\psi_1' - \psi_2'\| \;\ge\; \Big(1 - \tfrac{\epsilon^2 L_U}{2}\Big)\, \|\psi_1 - \psi_2\| \;>\; 0.
            \end{equation*}
        \end{lemma}
        \begin{proof}
            The position update of Eq.~\eqref{eq:leapfrog_background} is $\psi' = \psi + \epsilon p - \tfrac{\epsilon^2}{2} \nabla_\psi U_\theta(\psi; \tilde{h})$. For a common $p$ the momentum term cancels in the difference, and by the triangle inequality and the $L_U$-Lipschitz gradient,
            \begin{equation*}
                \|\psi_1' - \psi_2'\| \;\ge\; \|\psi_1 - \psi_2\| - \tfrac{\epsilon^2}{2} \|\nabla_\psi U_\theta(\psi_1; \tilde{h}) - \nabla_\psi U_\theta(\psi_2; \tilde{h})\| \;\ge\; \Big(1 - \tfrac{\epsilon^2 L_U}{2}\Big) \|\psi_1 - \psi_2\|.
            \end{equation*}
            With $\epsilon \le 1$, Assumption~\ref{asm:stable_stepsize} gives $\epsilon^2 L_U \le \epsilon L_U < 2$, so the factor is positive. After the first step the two components carry different momenta, so the bound above applies to a single step. \rev{This bound allows the distance to shrink by a constant factor at every step. Without independent momenta, the guaranteed distance therefore decays geometrically with the number of steps, and it does not prevent the components from merging over a long gap. Lemma~\ref{lem:separation} gives the guarantee for the independent momenta of Algorithm~\ref{alg:gbvi}.}
        \end{proof}

        \begin{revblock}
        \begin{lemma}[Separation under independent momenta] \label{lem:separation}
            Under Assumptions~\ref{asm:smooth_potential} and~\ref{asm:stable_stepsize}, with $\epsilon \le 1$, let $\psi_i$ and $\psi_j$ be two components before a step, and let $\psi_i'$ and $\psi_j'$ be their positions after the transport of Algorithm~\ref{alg:gbvi} at a fixed memory state, which consists of $L = 2$ Leapfrog steps of size $\epsilon$ with independent momenta $p_i, p_j \sim \mathcal{N}(0, I)$ in $\R^{2d}$. Then
            \begin{equation*}
                \mathbb{E}\,\|\psi_i' - \psi_j'\|^2 \;\ge\; 4d\,\epsilon^2\,(2 - \epsilon^2 L_U)^2 ,
            \end{equation*}
            where the expectation is over the momenta. The bound holds for any $\psi_i$ and $\psi_j$, including $\psi_i = \psi_j$.
        \end{lemma}
        \begin{proof}
            Write $g = \nabla_\psi U_\theta(\,\cdot\,; \tilde{h})$. The first Leapfrog step of Eq.~\eqref{eq:leapfrog_background} from $(\psi, p)$ gives $\psi_1 = \psi + \epsilon p - \tfrac{\epsilon^2}{2} g(\psi)$ and $p_1 = p - \tfrac{\epsilon}{2} g(\psi) - \tfrac{\epsilon}{2} g(\psi_1)$, and the second gives
            \begin{equation*}
                \psi' \;=\; \psi_1 + \epsilon p_1 - \tfrac{\epsilon^2}{2} g(\psi_1) \;=\; \psi + 2\epsilon p - \epsilon^2 g(\psi) - \epsilon^2 g(\psi_1).
            \end{equation*}
            Fix $\psi$ and write $F_\psi(p) = \psi'$. For two momenta $p$ and $\tilde p$, the positions after the first step differ by $\epsilon (p - \tilde p)$, so by the triangle inequality and the $L_U$-Lipschitz gradient,
            \begin{equation*}
                \|F_\psi(p) - F_\psi(\tilde p)\| \;\ge\; 2\epsilon \|p - \tilde p\| - \epsilon^2 L_U\, \epsilon \|p - \tilde p\| \;=\; \epsilon\, (2 - \epsilon^2 L_U)\, \|p - \tilde p\|.
            \end{equation*}
            With $\epsilon \le 1$, Assumption~\ref{asm:stable_stepsize} gives $\epsilon^2 L_U \le \epsilon L_U < 2$, so the factor is positive. Let $p$ and $\tilde p$ be independent draws from $\mathcal{N}(0, I)$ in $\R^{2d}$, so that $\mathbb{E}\,\|p - \tilde p\|^2 = 4d$. The total variance of a random vector is half the expected squared distance between two independent copies of it, so
            \begin{equation*}
                \mathrm{tr}\,\mathrm{Cov}\big(F_\psi(p)\big) \;=\; \tfrac{1}{2}\, \mathbb{E}\,\|F_\psi(p) - F_\psi(\tilde p)\|^2 \;\ge\; 2d\,\epsilon^2\,(2 - \epsilon^2 L_U)^2 .
            \end{equation*}
            The positions $\psi_i' = F_{\psi_i}(p_i)$ and $\psi_j' = F_{\psi_j}(p_j)$ are independent because their momenta are independent, so
            \begin{equation*}
                \mathbb{E}\,\|\psi_i' - \psi_j'\|^2 \;=\; \mathrm{tr}\,\mathrm{Cov}(\psi_i') + \mathrm{tr}\,\mathrm{Cov}(\psi_j') + \big\|\mathbb{E}\,\psi_i' - \mathbb{E}\,\psi_j'\big\|^2 \;\ge\; 4d\,\epsilon^2\,(2 - \epsilon^2 L_U)^2 .
            \end{equation*}
            The bound does not depend on $\|\psi_i - \psi_j\|$ or on the number of steps taken before, so it holds at every step of a period of any length.
        \end{proof}
        \end{revblock}

        \begin{proof}[Proof of Theorem~\ref{thm:bound}]
            Condition on $\psi_{t-1}$, $\tilde{h}_{t-1}$ and $a_{t-1}$ throughout; all densities below are conditional on these, and we suppress the conditioning. Write $P = (p_t^{(1)}, \ldots, p_t^{(K)})$ for the momenta. Given $P$ and $o_t$, every component $\psi_t^{(k)} = \Phi(\psi_{t-1}^{(k)}, p_t^{(k)}; U_\theta(\,\cdot\,; \tilde{h}_t))$ is a deterministic function of $P$, since $\tilde{h}_t$ is a deterministic function of $\tilde{h}_{t-1}$, $o_t$ and $a_{t-1}$. The belief is then the explicit mixture $m_P(z_t) = \sum_{k} \pi_k(\tilde{h}_t)\, q(z_t \mid \psi_t^{(k)})$, and the belief of Eq.~\eqref{eq:gbvi_marginal} is its expectation, $h_\phi = \mathbb{E}_P[m_P]$. Drawing $k \sim \pi(\tilde{h}_t)$ and $z_t \sim q(\,\cdot \mid \psi_t^{(k)})$ draws $z_t \sim m_P$, so the objective of Eq.~\eqref{eq:sivi_surrogate} is
            \begin{equation*}
                \mathcal{L}^{(t)} = \mathbb{E}_P\, \mathbb{E}_{z_t \sim m_P}\!\left[\log p(o_t, z_t) - \log m_P(z_t)\right] = \mathbb{E}_P\big[\mathrm{ELBO}(m_P)\big].
            \end{equation*}
            For every $P$, $\mathrm{ELBO}(m_P) = \log p(o_t) - \mathrm{KL}(m_P \,\|\, p(\,\cdot \mid o_t)) \le \log p(o_t)$, which gives $\mathcal{L}^{(t)} \le \log p(o_t)$. Moreover, since the KL divergence is convex in its first argument and $h_\phi = \mathbb{E}_P[m_P]$, Jensen's inequality gives $\mathrm{KL}(h_\phi \,\|\, p(\,\cdot \mid o_t)) \le \mathbb{E}_P[\mathrm{KL}(m_P \,\|\, p(\,\cdot \mid o_t))]$, that is, $\mathcal{L}^{(t)} \le \mathrm{ELBO}(h_\phi) \le \log p(o_t)$. No step used the distribution of $P$ or independence between the $\psi_t^{(k)}$ or across timesteps, so the bound holds for any distribution of the momenta and for components carried from their previous positions.
        \end{proof}

\section{Additional Results} \label{sec:additional_results}
    This section reports \rev{thirteen} additional experiments that complement the main results in Section~\ref{sec:experiments}. Each one isolates one part of the decomposition of Section~\ref{sec:approach}. A synthetic crossing-modes task turns off transport and reweighting one at a time (Section~\ref{sec:expressiveness_synthetic}). An extended Bowling curtain-width sweep adds the transport-only variant to the recurrent baselines (Section~\ref{sec:bowling_baselines}). A comparison of three instantiations of the flow shows that the transport does not depend on the Hamiltonian choice (Section~\ref{sec:bowling_instantiations}). A sweep over the number of components $K$ traces how many hypotheses the belief needs to hold (Section~\ref{sec:bowling_K_sweep}). A controlled-gap study on Area Search measures belief error against the number of steps the vehicle is out of view (Section~\ref{sec:area_search_gap}). \rev{A comparison of the softmax readout with the product update of the Gaussian-sum filter on the same controlled gaps isolates the reweighting (Section~\ref{sec:softmax_vs_product}). A sweep over $K$ on scenarios grouped by the number of intersections the vehicle passes shows whether a belief becomes coarser or loses a hypothesis when the roads outnumber its components (Section~\ref{sec:area_search_intersections}). A count of the roads on which the belief has mass makes precise what it means for a recurrent encoder to hold one hypothesis (Section~\ref{sec:area_search_roads}). A measurement of the overlap between the components against the length of the gap, with and without the momenta, tests the separation bound of Lemma~\ref{lem:separation} (Section~\ref{sec:area_search_overlap}). A weight readout that also takes the positions of the components shows how the weights stay aligned with the components (Section~\ref{sec:weights_positions}). Two variants with a fixed reconstruction target show that the results do not depend on the joint training of the encoder (Section~\ref{sec:fixed_target}). A second policy learner on the frozen belief shows that the belief is a standalone module (Section~\ref{sec:policy_learners}). The two standard errors on Pong make precise what Table~\ref{tab:results} reports (Section~\ref{sec:pong_standard_error}).}

    \subsection{Transport and Reweighting on Synthetic Crossing Modes} \label{sec:expressiveness_synthetic}
        \begin{figure}[t]
            \centering
            \includegraphics[width=\columnwidth]{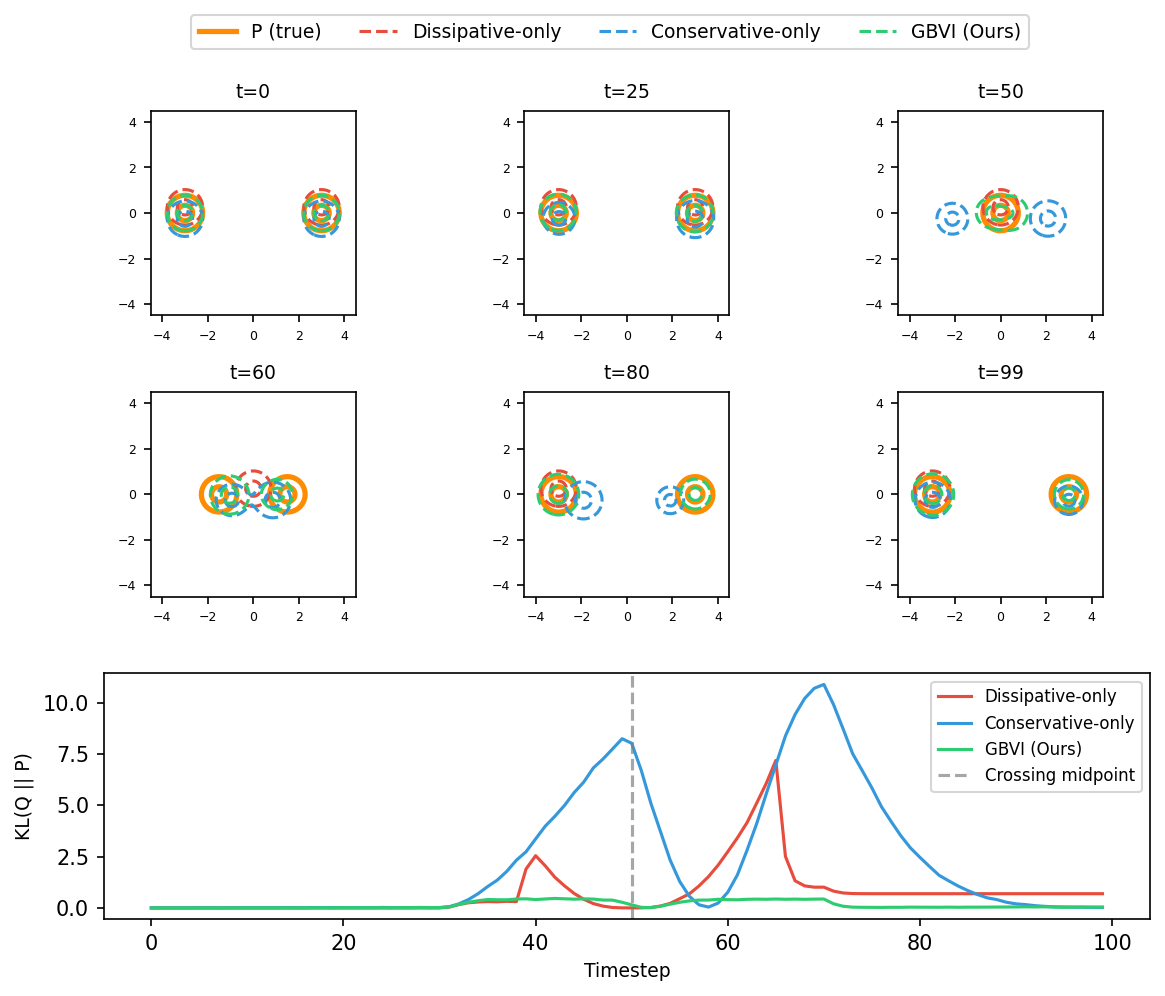}
            \caption{Crossing modes. Top: the true distribution $P$ (solid) and the belief $Q$ of each method (dashed) at key timesteps. Bottom: $\text{KL}(Q \| P)$ over time. The two modes overlap at $t=50$ and have swapped positions by $t=70$. The reweighting-only variant collapses its components before the crossing and cannot recover the hypothesis that reverses. The transport-only variant keeps its components apart but cannot move weight onto the reversing one. GBVI keeps the error near zero throughout.}
            \label{fig:expressiveness}
        \end{figure}

        The decomposition of Section~\ref{sec:approach} says that a belief needs two operations: transport, which carries the components while observations are uninformative, and reweighting, which moves weight between them when an informative observation arrives. This experiment turns each one off in turn on a task where the exact belief is known. Two Gaussian modes ($\sigma=0.3$) start at $(\pm 3, 0)$, move toward each other until they overlap at $t=50$, and continue until they have swapped positions at $t=70$. Only one mode is observed per timestep, alternating, so the position of the other has to be carried by the belief. We initialize each method's components at the true positions and measure $\text{KL}(Q \| P)$ at every step; the KL is available here because $P$ is an explicit mixture. The crossing is the hard part: while the two modes overlap, the two hypotheses cannot be told apart by the observations, and a belief that merges them cannot separate them again when the modes move on.

        The two variants use analytical updates, so the comparison is about the dynamics and not about learning. The \emph{reweighting-only} variant keeps the memory-driven weighting but replaces the Hamiltonian flow with a contractive update that pulls each component toward the position the memory currently favours, as a recurrent state does. The \emph{transport-only} variant keeps the volume-preserving flow but fixes the weights, conditioning on the equally weighted history instead of on recent observations, as a particle representation without a learned weight update does.

        \textit{Each variant fails on the operation it lacks.} Figure~\ref{fig:expressiveness} shows the two failures. The reweighting-only variant tracks both modes before the crossing, but from $t \approx 30$ the contractive update pulls its two components together, and once they have collapsed the hypothesis that reverses direction is gone. Its error rises again after the crossing, when the modes separate and the belief has only one component to follow them with. This is the situation of Corollary~\ref{cor:lost_hypothesis}: a hypothesis dropped during the gap cannot be recovered when the observation that supports it arrives. The transport-only variant keeps its components apart through the crossing, but its weights cannot follow the reversal, so the stale pre-crossing evidence keeps pulling the belief toward the wrong mode and its error peaks at $t \approx 70$. GBVI combines both: the flow carries the two hypotheses through the overlap without letting them collapse, and the memory moves weight onto the one the next observation supports. Neither operation suffices alone. Reweighting without volume preservation loses the hypothesis; transport without reweighting cannot correct the belief when the observation arrives.

    \subsection{Bowling Sweep: Recurrent Baselines and Transport-only Variant} \label{sec:bowling_baselines}
        \begin{figure}[t]
            \centering
            \includegraphics[width=0.7\textwidth]{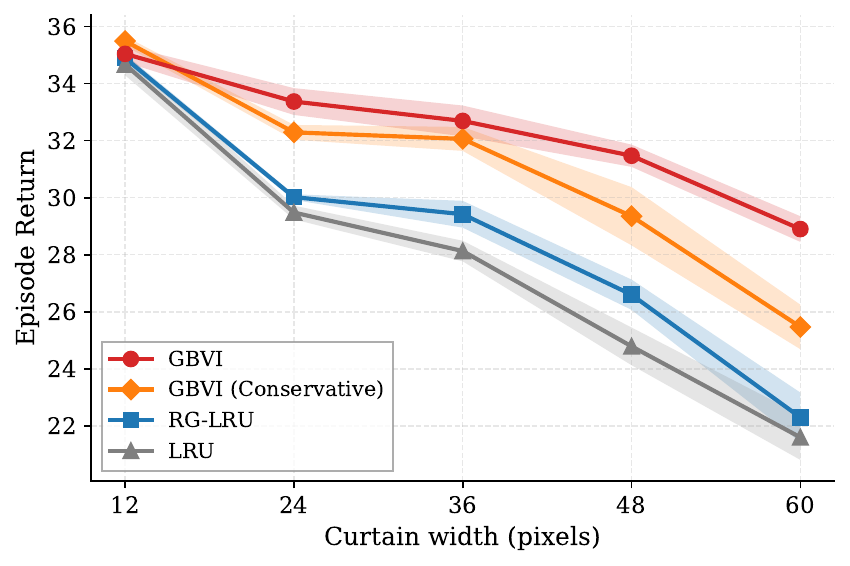}
            \caption{Episode return on Bowling under the fixed curtain as the curtain width grows from $12$ to $60$ pixels, for GBVI, its transport-only variant, RG-LRU and LRU. Solid lines show the mean over $100$ episodes and shaded bands the standard error. All four methods are close at the smallest width, where the ball is hidden for only a few steps. As the width grows and the ball stays hidden longer, GBVI's return falls the least, the transport-only variant sits between GBVI and the recurrent encoders, and the recurrent encoders fall the most.}
            \label{fig:varying_curtain}
        \end{figure}

        The curtain width on Bowling sets how long the ball stays hidden, so sweeping it lengthens the gap while everything else stays fixed. The curtain spans the full frame height, and widths of $\{12, 24, 36, 48, 60\}$ pixels cover progressively more of the lane and of the ball's trajectory; width $24$ is the configuration of Table~\ref{tab:results}. We compare GBVI against the recurrent encoders RG-LRU and LRU and against the transport-only variant, which keeps the Hamiltonian flow but fixes the weights. Each method is trained for 5M environment steps and evaluated over $100$ episodes per width.

        \textit{The widths span short and long gaps.} At width $12$ the curtain hides only a small part of the lane, the ball reappears after a few steps, and any history summary suffices. At width $60$ the curtain hides nearly the whole trajectory, so the agent sees the release and then brief glimpses of the pins. Scoring at this width requires the belief to carry hypotheses about the ball's position through a long stretch of uninformative frames and to correct them in a single update when the ball reappears. The intermediate widths interpolate between these two regimes.

        \textit{GBVI's return falls the least as the gap grows.} Figure~\ref{fig:varying_curtain} shows that all four methods score about $35$ at width $12$ and that GBVI has the highest return at every larger width. At width $60$ GBVI scores $28.9 \pm 0.45$, while RG-LRU and LRU fall to $22.3 \pm 0.87$ and $21.6 \pm 0.79$, a gap of about $7$ points. GBVI loses about $18\%$ of its return from width $12$ to width $60$, RG-LRU about a third. The gap widens as the ball stays hidden longer. A recurrent vector holds one hypothesis, so once the ball's position behind the curtain is ambiguous the vector commits to one and cannot correct it when the ball reappears elsewhere; GBVI carries several positions and moves weight onto the one the reappearance supports.

        \textit{Transport alone carries part of the advantage, and reweighting the rest.} The transport-only variant sits between GBVI and the recurrent encoders across the whole sweep. The volume-preserving flow keeps the $K$ components from collapsing while the ball is hidden, which is why the variant beats RG-LRU and LRU as the curtain widens. But with fixed weights the belief cannot shift mass onto the component the reappearance supports, so the policy receives the hypotheses without knowing which one the observation favours. The distance between the transport-only variant and GBVI is the contribution of the reweighting: about $3$--$4$ points of return at width $60$. GBVI's standard error is also the narrowest across the sweep, $\pm 0.45$ at width $60$ against $\pm 0.87$ and $\pm 0.79$ for the recurrent encoders.

    \subsection{Bowling Sweep: Choice of the Transport Flow} \label{sec:bowling_instantiations}
        \begin{figure}[t]
            \centering
            \includegraphics[width=0.7\textwidth]{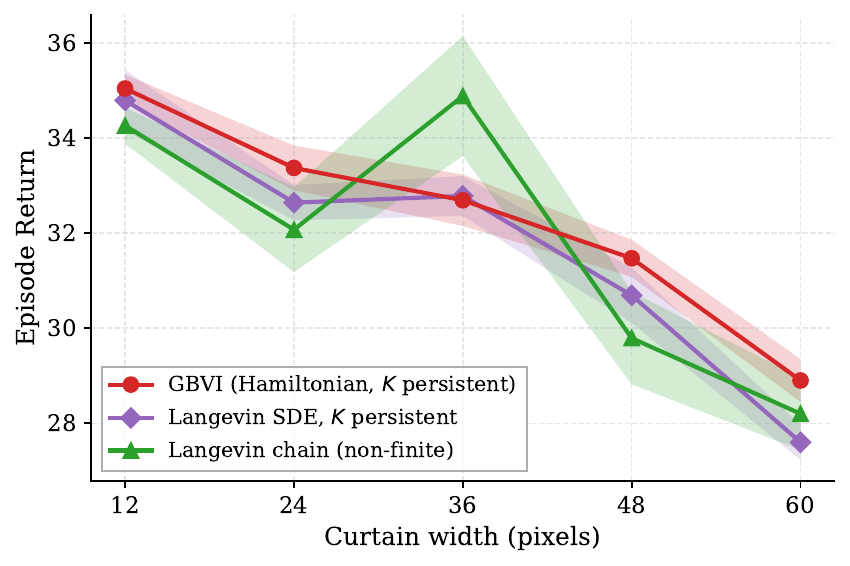}
            \caption{Three flows for the transport on Bowling under the fixed curtain at varying widths. All three share the encoder, the RG-LRU memory, the memory-conditioned potential and the reweighting, and differ only in how the components are moved. Solid lines show mean return over $100$ episodes; shaded bands show the standard error. The three returns overlap throughout the sweep, and the Hamiltonian flow has the narrowest bands.}
            \label{fig:bowling_instantiations_appendix}
        \end{figure}

        Section~\ref{sec:approach} realizes the transport with a Hamiltonian flow on a memory-conditioned potential, integrated by Leapfrog over $K$ persistent components. The transport itself does not require this choice: any map that carries the components along the potential without letting two collapse serves it. To test how much depends on the Hamiltonian flow, we replace it with two alternatives that keep the same potential and the same reweighting and differ only in how they move the components. The alternatives go from more to less explicit structure on the components, so the comparison also places GBVI on the spectrum of implicit inference.

        \textit{Three flows with decreasing structure.} The first is the \emph{Hamiltonian Leapfrog flow over $K$ persistent components} of Section~\ref{sec:approach}: each component is pushed by a fresh momentum and bent by the gradient of $U_\theta$, and the symplectic integrator preserves volume\rev{, while the independent momenta keep the components apart (Lemma~\ref{lem:separation})}. The second is an \emph{overdamped Langevin SDE over $K$ persistent components},
        \begin{equation*}
            \psi^{(k)}_{t} = \psi^{(k)}_{t-1} - \epsilon \nabla_\psi U_\theta(\psi^{(k)}_{t-1}; \tilde{h}_t) + \sqrt{2 \epsilon}\, \xi^{(k)}_t, \quad \xi^{(k)}_t \sim \mathcal{N}(0, I_{2d}),
        \end{equation*}
        which keeps the $K$ components and the same potential but gives up the volume-preservation guarantee. The third is a \emph{Langevin chain} that gives up the $K$ persistent components too: the components at each step are draws from a single Langevin chain on the memory-conditioned potential, advanced by the same overdamped update. The Hamiltonian flow imposes component identity and symplectic structure, the Langevin SDE keeps identity but drops symplecticity, and the chain keeps neither. All three leave the conditional $q(z_t \mid \psi_t)$ unchanged, so the objective of Section~\ref{sec:approach} applies to each.

        \textit{All three reach comparable returns.} Figure~\ref{fig:bowling_instantiations_appendix} shows overlapping mean returns at every curtain width, with standard-error bands that overlap throughout. This is consistent with the decomposition: what the transport has to do is carry the components through the gap without letting two collapse, and none of the three flows collapses them. \rev{The Hamiltonian flow prevents it by the independent momenta (Lemma~\ref{lem:separation}).} The two Langevin variants prevent it by the injected noise $\sqrt{2\epsilon}\,\xi$, which keeps the components from being pulled together by the gradient alone. The flow that does collapse components is a deterministic contraction toward what the memory favours, as in the reweighting-only variant of Section~\ref{sec:expressiveness_synthetic} or in a recurrent vector, and that is the failure the transport is built to avoid. The choice among the three flows is therefore a design dimension on which structure can be traded for implementation simplicity, not a condition for the transport to work.

        \textit{The Hamiltonian flow is the most reproducible.} The three flows differ in the width of their bands. The Hamiltonian flow's bands are noticeably narrower than those of the two Langevin variants, most of all at the larger curtain widths where the gap is longest. \rev{The Hamiltonian flow preserves volume}, so the belief has a similar shape across evaluation seeds. \rev{The Langevin variants do not preserve volume}, and in long gaps their components occasionally drift toward one another, which raises the seed-to-seed variance even when the mean return is unchanged. Leapfrog is kept in GBVI for this stability, not because the transport requires it.

        \textit{Position on the spectrum of implicit inference.} The three flows trace a spectrum that runs through approximate inference more broadly: explicit families with a closed-form density, such as Gaussians, Gaussian mixtures and normalizing flows; representations whose mixing distribution is implicit but whose carrier is a set of $K$ persistent components; and fully implicit samplers in which the mixing distribution is an SDE or MCMC chain~\citep{sivi_yin}. GBVI sits at the second level by default. The experiment shows that it keeps working when pushed toward the third, and the results of Section~\ref{sec:bowling_K_sweep} show what is lost when it is pushed back toward the first, at $K=1$.

    \subsection{Bowling Sweep: Number of Components} \label{sec:bowling_K_sweep}
        \begin{figure}[t]
            \centering
            \includegraphics[width=0.7\textwidth]{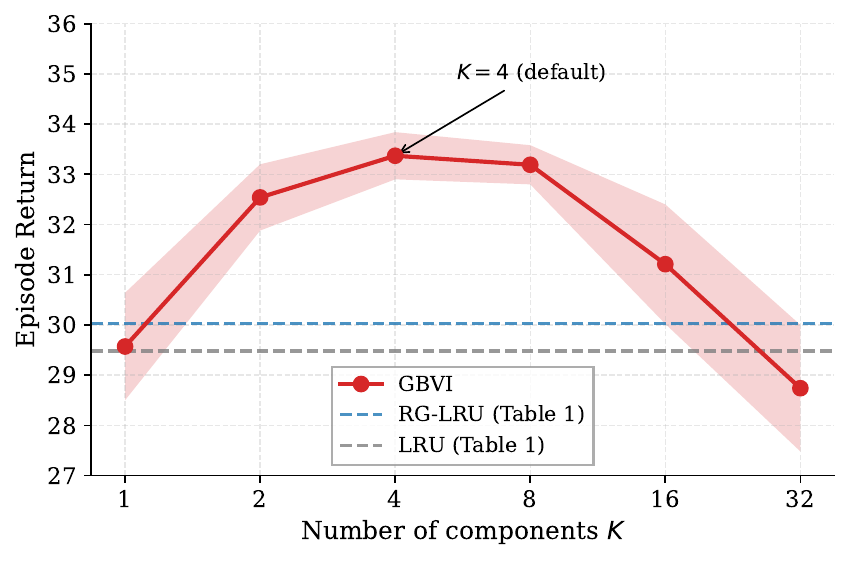}
            \caption{Episode return on Bowling at curtain width $24$ as the number of components $K$ varies over $\{1, 2, 4, 8, 16, 32\}$ ($5$M steps, $100$ episodes per $K$). Solid red line shows mean return; shaded band shows the standard error. Horizontal dashed lines mark the RG-LRU and LRU baselines from Table~\ref{tab:results} at the same setting. The curve is an inverted U: $K{=}1$ reduces GBVI to a single Gaussian and matches the recurrent baselines, $K{=}4$--$8$ is the peak, and $K{=}32$ falls below the baselines.}
            \label{fig:bowling_K_sweep_appendix}
        \end{figure}

        \rev{The number of components $K$ sets how many hypotheses the belief can resolve: a component is a region that can cover several neighbouring hypotheses, so a belief with $K$ components can hold mass on more than $K$ of them (Section~\ref{sec:area_search_intersections}).} With $K{=}1$ the belief of Eq.~\eqref{eq:gbvi_marginal} is a single Gaussian with a closed-form density; as $K$ grows it approaches a nonparametric representation. We sweep $K \in \{1, 2, 4, 8, 16, 32\}$ on Bowling under the fixed curtain at width $24$, training each configuration for 5M environment steps and evaluating over $100$ episodes. All other hyperparameters are held at their values in Table~\ref{tab:hyperparameters}, including the latent dimension $d{=}8$, the Leapfrog steps $L{=}2$ and step size $\epsilon{=}0.1$, and the potential network, so the only variable across runs is $K$.

        \textit{The sweep has three regimes.} Figure~\ref{fig:bowling_K_sweep_appendix} shows an inverted U. $K{=}1$ scores $29.57 \pm 1.07$, $K{=}2$ jumps to $32.54 \pm 0.66$, the curve peaks at $K{=}4$ with $33.37 \pm 0.47$ and holds at $K{=}8$ with $33.19 \pm 0.39$, then falls to $31.21 \pm 1.19$ at $K{=}16$ and to $28.74 \pm 1.26$ at $K{=}32$. The baselines of Table~\ref{tab:results} at this setting are RG-LRU $30.02$ and LRU $29.48$. At $K{=}1$ GBVI ties the recurrent baselines. From $K{=}2$ to $K{=}8$ it is clearly above them. From $K{=}16$ it falls back, and at $K{=}32$ below them.

        \textit{$K{=}1$ is a single closed-form Gaussian and ties the recurrent baselines.} At $K{=}1$ the only weight is $\pi_1(\tilde h_t) \equiv 1$, so there is nothing to reweight, and the belief is a single Gaussian of the family used by~\citet{deep_kalman_filters_krishnan} and~\citet{variational_recurrent_models_han}. The component is still transported by the flow, so the belief is carried across steps, but it holds one hypothesis. Its return of $29.57 \pm 1.07$ sits between RG-LRU ($30.02$) and LRU ($29.48$). This is what Section~\ref{sec:approach} predicts: a belief with one hypothesis cannot hold several positions of the hidden ball, so it gives the policy no more than a recurrent vector does. It also isolates what the semi-implicit construction adds. If holding one hypothesis were not the limitation, letting the belief hold several could not produce the gains at $K \geq 2$.

        \textit{$K{=}2$ to $K{=}8$ is a plateau, not unbounded growth.} The largest step in the sweep is from $K{=}1$ to $K{=}2$, a gain of $2.97$ points that puts GBVI above both baselines. $K{=}4$ adds $0.83$ over $K{=}2$, and $K{=}8$ is within standard error of $K{=}4$. The jump from one component to two is the gain from holding a second hypothesis. The plateau says that at width $24$ the ball is at one of a few plausible positions along the lane, so a few hypotheses cover them, and further components duplicate ones already there. The default $K{=}4$ of the main paper is near the top of this plateau, and $K{=}2$ recovers most of the gain at lower cost.

        \textit{$K{=}16$ and beyond fall below the baselines.} Past the plateau the return declines, and at $K{=}32$ it is below both recurrent baselines. Three mechanisms compound. The weights are a softmax over $K$ outputs of a linear readout from the recurrent state, and as $K$ grows the softmax is harder to move away from near-uniform, so the reweighting cannot concentrate mass on the hypotheses an observation supports. The potential network is shared by all components and has fixed capacity, and as $K$ grows it has to hold more separate low-energy regions than it can, after which components drift toward shared minima. And the weight spread over thirty-two components is too thin for the policy to read from the belief summary. GBVI's optimum in $K$ is therefore bounded. A particle filter improves as $K \to \infty$ under standard conditions~\citep{particle_degeneracy_arulampalam}; GBVI is not a cheaper particle filter but a representation in which a small number of persistent components is enough, and adding components past that number hurts. This is the limitation noted in Appendix~\ref{sec:limitations}: $K$ has to match the ambiguity of the domain.

        \textit{The standard error follows the same shape.} The standard error is $\pm 1.07$ at $K{=}1$, $\pm 0.66$ at $K{=}2$, $\pm 0.47$ at $K{=}4$, $\pm 0.39$ at $K{=}8$, $\pm 1.19$ at $K{=}16$ and $\pm 1.26$ at $K{=}32$, so the plateau at $K{=}4$--$8$ is both the highest and the most reproducible setting on Bowling.

    \subsection{Area Search: Belief Error against Gap Length} \label{sec:area_search_gap}
        \begin{figure}[t]
            \centering
            \includegraphics[width=0.55\textwidth]{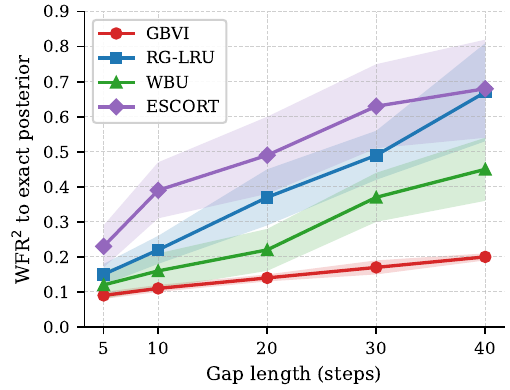}
            \caption{Belief error on Area Search on the last step before the vehicle returns to view, against the number of steps it was out of view. Solid lines show the mean WFR$^2$ to the exact posterior over $10$ scenarios per gap length and shaded bands the standard error. The exact posterior itself spreads along the roads as the gap grows, so a flat curve means the belief spreads with it, not that the vehicle's position is known.}
            \label{fig:area_search_gap_appendix}
        \end{figure}

        \begin{table}[t]
            \centering
            \caption{Belief error on the last step before the vehicle returns to view, mean$_{\pm\text{standard error}}$ over $10$ scenarios per gap length. Bold marks the lowest error in each column.}
            \label{tab:area_search_gap}
            \scriptsize
            \setlength{\tabcolsep}{5pt}
            \begin{tabular}{l ccccc}
                \toprule
                \textbf{Method} & $L=5$ & $L=10$ & $L=20$ & $L=30$ & $L=40$ \\
                \midrule
                GBVI    & $\mathbf{0.09}_{\pm 0.01}$ & $\mathbf{0.11}_{\pm 0.01}$ & $\mathbf{0.14}_{\pm 0.01}$ & $\mathbf{0.17}_{\pm 0.02}$ & $\mathbf{0.20}_{\pm 0.01}$ \\
                RG-LRU  & $0.15_{\pm 0.03}$ & $0.22_{\pm 0.04}$ & $0.37_{\pm 0.08}$ & $0.49_{\pm 0.07}$ & $0.67_{\pm 0.14}$ \\
                WBU$^\dagger$ & $0.12_{\pm 0.04}$ & $0.16_{\pm 0.05}$ & $0.22_{\pm 0.06}$ & $0.37_{\pm 0.07}$ & $0.45_{\pm 0.09}$ \\
                ESCORT  & $0.23_{\pm 0.06}$ & $0.39_{\pm 0.08}$ & $0.49_{\pm 0.11}$ & $0.63_{\pm 0.12}$ & $0.68_{\pm 0.14}$ \\
                \bottomrule
            \end{tabular}
        \end{table}

        Table~\ref{tab:area_search} averages the belief error over every step of an episode, so it cannot say how the error depends on how long the vehicle has been out of view. To measure that dependence directly we design scenarios with a controlled gap. The vehicles' paths are drawn once per scenario and held fixed, and the UAV's route is found by breadth-first search over (cell, step) pairs so that it sees the tracked vehicle for four steps, loses it for exactly $L$ steps, and sees it again on step $L+1$; scenarios in which the vehicle crosses no intersection during the gap are discarded, since the belief would then have a single hypothesis to carry. We use $L \in \{5, 10, 20, 30, 40\}$ with $10$ scenarios each, evaluate every method on the same route and readings within a scenario, and report the WFR$^2$ on the last gap step, the same step on which Table~\ref{tab:area_search} reports the mass at return. The methods are GBVI and one baseline from each group of Table~\ref{tab:results}: RG-LRU for a single hypothesis, ESCORT for hypotheses that are carried but can collapse, and WBU for state-supervised training.

        \textit{Every baseline's error grows with the gap, and GBVI's grows far more slowly.} From $L=5$ to $L=40$, RG-LRU's error rises from $0.15$ to $0.67$, ESCORT's from $0.23$ to $0.68$, and WBU's from $0.12$ to $0.45$, whereas GBVI's rises from $0.09$ to $0.20$, one fifth of RG-LRU's slope, with the narrowest standard error at every length. The ordering at $L=40$ matches the failure modes of Section~\ref{sec:related_work}: RG-LRU holds one hypothesis and so has nothing on the roads the vehicle actually took, ESCORT carries several but its regulariser lets them collapse during long gaps, and WBU's state supervision helps at short gaps but does not keep the hypotheses apart as the gap lengthens. ESCORT's error also saturates between $L=30$ and $L=40$, consistent with Corollary~\ref{cor:lost_hypothesis}: once the hypotheses have collapsed, further steps out of view cannot make the belief worse.

        \textit{The advantage is in carrying the hypotheses, not in the first steps after the vehicle is lost.} At $L=5$ WBU is within $0.03$ of GBVI and RG-LRU within $0.06$, so all methods start the gap with a comparable belief; the difference opens as the vehicle crosses intersections and the number of roads it could be on multiplies. GBVI's components are transported along those roads, so its belief spreads with the exact posterior, while the baselines' beliefs fall behind it on one part or the other of the split in Table~\ref{tab:area_search}. This is the belief-error counterpart of the return curves in Figure~\ref{fig:bowling_baselines}, where widening the curtain lengthens the gap and opens the same widening advantage.

    \subsection{\texorpdfstring{\rev{Area Search: Softmax Readout against the Product Update}}{Area Search: Softmax Readout against the Product Update}} \label{sec:softmax_vs_product}
        \begin{table}[t]
            \begin{revblock}
            \centering
            \caption{GBVI against a learned-GSF variant that differs only in the weight update, on the last gap step: mean$_{\pm\text{standard error}}$ across training runs, each averaged over $10$ scenarios per gap length. Arrows mark whether higher or lower is better.}
            \label{tab:softmax_vs_product}
            \scriptsize
            \setlength{\tabcolsep}{5pt}
            \begin{tabular}{l ccccc}
                \toprule
                \textbf{Method} & $L=5$ & $L=10$ & $L=20$ & $L=30$ & $L=40$ \\
                \midrule
                \multicolumn{6}{l}{\textit{Mass at return} ($\uparrow$)} \\
                GBVI        & $0.29_{\pm 0.04}$ & $0.27_{\pm 0.05}$ & $0.26_{\pm 0.03}$ & $0.24_{\pm 0.04}$ & $0.22_{\pm 0.02}$ \\
                learned-GSF & $0.22_{\pm 0.06}$ & $0.13_{\pm 0.08}$ & $0.08_{\pm 0.07}$ & $0.04_{\pm 0.01}$ & $0.01_{\pm 0.00}$ \\
                \midrule
                \multicolumn{6}{l}{\textit{Reweighting part of WFR$^2$} ($\downarrow$)} \\
                GBVI        & $0.04_{\pm 0.01}$ & $0.05_{\pm 0.01}$ & $0.05_{\pm 0.01}$ & $0.07_{\pm 0.02}$ & $0.09_{\pm 0.01}$ \\
                learned-GSF & $0.09_{\pm 0.01}$ & $0.14_{\pm 0.03}$ & $0.24_{\pm 0.02}$ & $0.37_{\pm 0.06}$ & $0.51_{\pm 0.09}$ \\
                \midrule
                \multicolumn{6}{l}{\textit{Transport part of WFR$^2$} ($\downarrow$)} \\
                GBVI        & $0.06_{\pm 0.01}$ & $0.06_{\pm 0.01}$ & $0.07_{\pm 0.01}$ & $0.07_{\pm 0.01}$ & $0.09_{\pm 0.01}$ \\
                learned-GSF & $0.06_{\pm 0.01}$ & $0.06_{\pm 0.01}$ & $0.07_{\pm 0.01}$ & $0.08_{\pm 0.01}$ & $0.08_{\pm 0.01}$ \\
                \midrule
                \multicolumn{6}{l}{\textit{WFR$^2$} ($\downarrow$)} \\
                GBVI        & $0.10_{\pm 0.01}$ & $0.11_{\pm 0.01}$ & $0.12_{\pm 0.01}$ & $0.14_{\pm 0.02}$ & $0.18_{\pm 0.02}$ \\
                learned-GSF & $0.15_{\pm 0.01}$ & $0.20_{\pm 0.02}$ & $0.31_{\pm 0.04}$ & $0.45_{\pm 0.03}$ & $0.59_{\pm 0.05}$ \\
                \bottomrule
            \end{tabular}
            \end{revblock}
        \end{table}

        \begin{revblock}
        Proposition~\ref{prop:bayes_decomposition} asks two things of the reweighting. While observations are uninformative, the weights must stay unchanged. When an informative observation arrives, the mass must move onto the supported component in one update. The softmax readout of Section~\ref{sec:reweighting} and the product $\pi_k \propto \pi_k \ell_k$ of the Gaussian-sum filter~\citep{gsf_alspach} both satisfy the first requirement, since the gate leaves $\tilde{h}_t$ unchanged during a gap. They differ on the second. The learned likelihoods are not exactly equal during the gap, so the product shrinks the weight of a hypothesis step by step, and a single finite $\ell_k$ at the return cannot bring it back. In contrast, the softmax reads the weights from the memory that the gate has just rewritten, so it moves the mass in one update even when the weight has become very small.

        To test this, we compare GBVI with a learned-GSF variant on the controlled gaps of Section~\ref{sec:area_search_gap}. Standard GSF needs the models, which our setting does not provide, so the variant keeps the network and the training of GBVI and changes only the weight update to the product $\pi_k \propto \pi_k\, p(x_t \mid \psi_t^{(k)})$ with the decoder likelihood. Table~\ref{tab:softmax_vs_product} reports the mass at return and the WFR$^2$ with its two parts on the last gap step. This comparison uses its own training runs and scenario draws, so its GBVI row differs slightly from Table~\ref{tab:area_search_gap}.

        \textit{The product update loses the mass over the gap, and the softmax readout keeps it.} The transport part of the error is the same for both, so the difference comes from the weight update alone. For learned-GSF, the mass at return falls to near zero and the reweighting part of the error rises as the gap grows, which is the irreversible decay of Corollary~\ref{cor:lost_hypothesis}. For GBVI, both stay nearly flat, which shows that the softmax readout restores the mass in one update.
        \end{revblock}

    \subsection{\texorpdfstring{\rev{Area Search: Belief Error against Intersections Crossed}}{Area Search: Belief Error against Intersections Crossed}} \label{sec:area_search_intersections}
        \begin{table}[t]
            \begin{revblock}
            \centering
            \caption{The two parts of WFR$^2$ on the last gap step against the number of intersections the vehicle passes during the gap, for different numbers of components $K$: mean$_{\pm\text{standard error}}$ across training runs. Lower is better.}
            \label{tab:area_search_intersections}
            \scriptsize
            \setlength{\tabcolsep}{5pt}
            \begin{tabular}{l cccc}
                \toprule
                \textbf{Intersections} & $1$ & $2$ & $3$ & $4$ \\
                \midrule
                \multicolumn{5}{l}{\textit{Transport part of WFR$^2$}} \\
                $K=1$          & $0.08_{\pm 0.01}$ & $0.09_{\pm 0.01}$ & $0.10_{\pm 0.01}$ & $0.09_{\pm 0.02}$ \\
                $K=2$          & $0.08_{\pm 0.01}$ & $0.08_{\pm 0.01}$ & $0.11_{\pm 0.02}$ & $0.10_{\pm 0.01}$ \\
                GBVI ($K=4$)   & $0.05_{\pm 0.01}$ & $0.07_{\pm 0.01}$ & $0.13_{\pm 0.02}$ & $0.17_{\pm 0.02}$ \\
                $K=16$         & $0.06_{\pm 0.01}$ & $0.08_{\pm 0.02}$ & $0.15_{\pm 0.02}$ & $0.17_{\pm 0.01}$ \\
                \midrule
                \multicolumn{5}{l}{\textit{Reweighting part of WFR$^2$}} \\
                $K=1$          & $0.09_{\pm 0.01}$ & $0.17_{\pm 0.02}$ & $0.29_{\pm 0.04}$ & $0.47_{\pm 0.07}$ \\
                $K=2$          & $0.11_{\pm 0.02}$ & $0.21_{\pm 0.01}$ & $0.27_{\pm 0.02}$ & $0.39_{\pm 0.04}$ \\
                GBVI ($K=4$)   & $0.07_{\pm 0.01}$ & $0.07_{\pm 0.02}$ & $0.09_{\pm 0.02}$ & $0.14_{\pm 0.02}$ \\
                $K=16$         & $0.06_{\pm 0.01}$ & $0.07_{\pm 0.01}$ & $0.10_{\pm 0.01}$ & $0.17_{\pm 0.02}$ \\
                \bottomrule
            \end{tabular}
            \end{revblock}
        \end{table}

        \begin{revblock}
        \textit{When the roads outnumber the components, the belief either becomes coarser or loses a hypothesis, depending on $K$, and the transport--reweighting decomposition identifies which of the two occurs.} Each component is described by a centre and a spread in the latent space, and the transport step updates both (Eqs.~\eqref{eq:gbvi_per_component} and~\eqref{eq:gbvi_mixing_process}), so a component can widen as well as move. A component is therefore a region that can cover several neighbouring roads, and a belief with $K$ components can hold mass on more than $K$ roads. If $K$ is large enough for the components to cover the roads, several roads share one component. Each of these roads still has mass nearby, and this mass only has to be moved a short distance to match the exact posterior, which is the transport part of WFR$^2$. If $K$ is too small to cover them, some roads are left without mass. This mass has to be created, which is the reweighting part of WFR$^2$. Corollary~\ref{cor:lost_hypothesis} covers this case: the error is at least proportional to the mass that the exact posterior holds on the lost roads. Therefore, the part of the error that grows with the number of intersections tells which of the two outcomes has occurred. A single error value cannot tell a coarser belief from a belief that has lost a road. This is the practical role of the decomposition: it shows which half of the belief update a representation fails on.

        To show this, we generate scenarios with the protocol of Section~\ref{sec:area_search_gap} in which the vehicle passes one to four intersections during a gap of fixed length, and Table~\ref{tab:area_search_intersections} reports the two parts of WFR$^2$ for $K \in \{1, 2, 4, 16\}$.

        \textit{The beliefs with $K=1$ and $K=2$ lose roads, and the belief of GBVI becomes coarser.} For $K=1$ and $K=2$, the reweighting part rises from $0.09$ to $0.47$ and from $0.11$ to $0.39$, while the transport part stays near $0.10$. These beliefs therefore lose roads as the intersections increase, which is the case of Corollary~\ref{cor:lost_hypothesis}. In contrast, for GBVI ($K=4$) the reweighting part stays at or below $0.14$, and the error grows mainly in the transport part, from $0.05$ to $0.17$. Its belief therefore becomes coarser instead of losing the roads. $K=16$ is close to $K=4$ in both parts, so increasing $K$ beyond the value used in the main paper brings no further gain in these scenarios.
        \end{revblock}

    \subsection{\texorpdfstring{\rev{Area Search: Roads Covered by the Belief}}{Area Search: Roads Covered by the Belief}} \label{sec:area_search_roads}
        \begin{table}[t]
            \begin{revblock}
            \centering
            \caption{Number of the roads the vehicle could be on that the belief has mass on, on the last gap step, against the number of intersections the vehicle passes during the gap: mean$_{\pm\text{standard error}}$ across training runs, averaged over scenarios. Higher is better.}
            \label{tab:area_search_roads}
            \scriptsize
            \setlength{\tabcolsep}{5pt}
            \begin{tabular}{l cccc}
                \toprule
                \textbf{Intersections} & $1$ & $2$ & $3$ & $4$ \\
                \midrule
                GBVI    & $1.84_{\pm 0.06}$ & $2.79_{\pm 0.04}$ & $3.81_{\pm 0.09}$ & $4.96_{\pm 0.12}$ \\
                RG-LRU  & $0.80_{\pm 0.01}$ & $0.97_{\pm 0.02}$ & $0.86_{\pm 0.01}$ & $0.93_{\pm 0.01}$ \\
                \bottomrule
            \end{tabular}
            \end{revblock}
        \end{table}

        \begin{revblock}
        \textit{A recurrent encoder summarizes the history in a single vector and updates this vector with a deterministic function~\citep{pfrnn_ma}. However, purely deterministic transitions are known to prevent a model from capturing multiple futures~\citep{planet_hafner}.} \citet{planet_hafner} state this for learned latent dynamics models, and their ablation shows that the agent does not learn without a stochastic part of the state. For model-free recurrent networks, \citet{dvrl_igl} observe that the network tends to remember features of the past or to compute simple heuristics instead of a belief state. This limitation motivated particle beliefs~\citep{pfrnn_ma, dvrl_igl} and stochastic latent states~\citep{planet_hafner}, which Section~\ref{sec:related_work} discusses separately as particle and variational methods. GBVI follows the same remedy: its transport draws a fresh momentum at every step, which keeps the components apart and is the reason its belief is a semi-implicit mixture.

        To show what this means in our setting, consider Area Search. The multiple futures are the roads that the vehicle could be on after it passes intersections out of view, and holding one hypothesis means that the belief has mass on only one of them. Table~\ref{tab:area_search_roads} reports the number of these roads on which the belief has mass, averaged over scenarios, for GBVI and the RG-LRU encoder on the scenarios of Section~\ref{sec:area_search_intersections}. On average, the belief of RG-LRU stays on about one road for any number of intersections ($0.80$ to $0.97$), whereas the belief of GBVI covers $1.84$ roads after one intersection and $4.96$ after four. Therefore, a single deterministic state carries one hypothesis through the gap, and the advantage of GBVI grows with the number of hypotheses that the gap creates. GBVI covers more than $K=4$ roads because one component can cover neighbouring roads (Section~\ref{sec:area_search_intersections}).
        \end{revblock}

    \subsection{\texorpdfstring{\rev{Area Search: Component Overlap against Gap Length}}{Area Search: Component Overlap against Gap Length}} \label{sec:area_search_overlap}
        \begin{table}[t]
            \begin{revblock}
            \centering
            \caption{Overlap between the components and hypotheses retained on the last gap step, against the gap length $L$: mean$_{\pm\text{standard error}}$ across training runs, averaged over scenarios. The effective number of components is $1$ when all components coincide and $K = 4$ when none overlap. Table~\ref{tab:overlap_main} in Section~\ref{sec:area_search} shows four of the five gap lengths.}
            \label{tab:area_search_overlap}
            \scriptsize
            \setlength{\tabcolsep}{5pt}
            \begin{tabular}{l ccccc}
                \toprule
                & $L=5$ & $10$ & $20$ & $30$ & $40$ \\
                \midrule
                \multicolumn{6}{l}{\textit{Effective number of components}} \\
                GBVI                             & $1.49_{\pm 0.03}$ & $1.81_{\pm 0.01}$ & $2.27_{\pm 0.02}$ & $2.76_{\pm 0.06}$ & $3.16_{\pm 0.08}$ \\
                GBVI without momentum in the gap & $1.00_{\pm 0.00}$ & $1.00_{\pm 0.00}$ & $1.01_{\pm 0.01}$ & $1.01_{\pm 0.01}$ & $1.01_{\pm 0.01}$ \\
                learned-GSF                      & $1.47_{\pm 0.02}$ & $1.79_{\pm 0.02}$ & $2.29_{\pm 0.01}$ & $2.65_{\pm 0.09}$ & $3.14_{\pm 0.03}$ \\
                \midrule
                \multicolumn{6}{l}{\textit{Share of hypotheses retained} ($\uparrow$)} \\
                GBVI                             & $0.99_{\pm 0.01}$ & $0.96_{\pm 0.01}$ & $0.92_{\pm 0.01}$ & $0.87_{\pm 0.01}$ & $0.82_{\pm 0.02}$ \\
                GBVI without momentum in the gap & $0.77_{\pm 0.01}$ & $0.64_{\pm 0.02}$ & $0.51_{\pm 0.01}$ & $0.39_{\pm 0.01}$ & $0.26_{\pm 0.01}$ \\
                learned-GSF                      & $0.94_{\pm 0.01}$ & $0.83_{\pm 0.01}$ & $0.75_{\pm 0.01}$ & $0.61_{\pm 0.03}$ & $0.47_{\pm 0.02}$ \\
                \bottomrule
            \end{tabular}
            \end{revblock}
        \end{table}

        \begin{revblock}
        With the independent momenta of Algorithm~\ref{alg:gbvi}, the expected squared distance between two components has a lower bound, and this bound does not decrease with the length of the gap (Lemma~\ref{lem:separation}). In contrast, without the momenta the only guarantee is the contraction bound of Lemma~\ref{lem:bounded_contraction}, which decays geometrically with the length of the gap, so the components can merge. To test these two predictions, we compare GBVI with two baselines on the controlled gaps of Section~\ref{sec:area_search_gap}. The first is the same model with the momentum removed during the gap. The second, learned-GSF (Section~\ref{sec:softmax_vs_product}), keeps the transport of GBVI and updates the weights as the Gaussian-sum filter~\citep{gsf_alspach} does, by multiplying a learned likelihood of each component onto its previous weight. Table~\ref{tab:area_search_overlap} reports two quantities on the last step of the gap. The effective number of components is $K^2 / \sum_{i,j} \mathrm{BC}_{ij}$, where $\mathrm{BC}_{ij}$ is the Bhattacharyya coefficient between components $i$ and $j$, so it is computed from their pairwise overlap. The share of hypotheses retained is the fraction of the roads on which the exact posterior has mass on which the belief also has mass (Section~\ref{sec:area_search_roads}).

        \textit{With the momentum the components move apart as the gap grows, and without it they merge and the hypotheses are lost.} For GBVI, the effective number of components rises from $1.49$ to $3.16$ as the gap grows from $5$ to $40$ steps. With the momentum removed, it stays at $1.00$ to $1.01$ for every gap length. The share of hypotheses that this merged belief retains falls from $0.77$ to $0.26$, whereas GBVI retains $0.99$ to $0.82$. Therefore, components that merge cannot retain the hypotheses.

        \textit{However, separate components are not enough to retain the hypotheses, because the weights can still lose them.} The components of learned-GSF are as far apart as those of GBVI, with an effective number that rises from $1.47$ to $3.14$. Nevertheless, the share of hypotheses it retains falls from $0.94$ to $0.47$. The reason is that a weight obtained by repeated multiplication decays over the gap (Section~\ref{sec:softmax_vs_product}). Keeping the components apart is therefore necessary but not sufficient.

        \textit{The two failures lie in different operations of the decomposition, and designing the two operations separately is what lets the advantage of GBVI grow with the gap.} Removing the momentum breaks the transport and leaves the weights unchanged. Multiplying the likelihoods breaks the reweighting and leaves the transport unchanged. GBVI keeps both operations intact, with the fresh momentum in the transport and the softmax readout in the reweighting. As a result, at a gap of $5$ steps GBVI retains $0.99$ of the hypotheses against $0.77$ and $0.94$ for the other two, and at $40$ steps it retains $0.82$ against $0.26$ and $0.47$.

        \textit{The momenta are needed to keep the components apart, and with them the belief has no closed-form density, which is why GBVI uses SIVI.} In Table~\ref{tab:area_search_overlap}, without the momenta the components move deterministically as in an explicit mixture. They merge, and the share of hypotheses retained after $40$ steps falls to $0.26$, against $0.82$ for GBVI. The momenta are therefore necessary, and SIVI is what trains the belief that they produce.
        \end{revblock}

    \subsection{\texorpdfstring{\rev{Area Search: Weight Readout with the Component Positions}}{Area Search: Weight Readout with the Component Positions}} \label{sec:weights_positions}
        \begin{table}[t]
            \begin{revblock}
            \centering
            \caption{GBVI against two variants whose weight readout also takes the positions of the components, with the transport unchanged, against the gap length $L$: mean$_{\pm\text{standard error}}$ across training runs. Lower is better.}
            \label{tab:weights_positions}
            \scriptsize
            \setlength{\tabcolsep}{5pt}
            \begin{tabular}{l ccccc}
                \toprule
                & $L=5$ & $10$ & $20$ & $30$ & $40$ \\
                \midrule
                \multicolumn{6}{l}{\textit{Reweighting part of WFR$^2$ on the last step of the gap}} \\
                GBVI                              & $0.04_{\pm 0.01}$ & $0.05_{\pm 0.01}$ & $0.05_{\pm 0.01}$ & $0.07_{\pm 0.02}$ & $0.09_{\pm 0.01}$ \\
                GBVI, weights from the potential  & $0.05_{\pm 0.00}$ & $0.05_{\pm 0.01}$ & $0.05_{\pm 0.01}$ & $0.07_{\pm 0.01}$ & $0.08_{\pm 0.01}$ \\
                GBVI, weights from the positions  & $0.04_{\pm 0.01}$ & $0.05_{\pm 0.01}$ & $0.06_{\pm 0.01}$ & $0.07_{\pm 0.01}$ & $0.09_{\pm 0.01}$ \\
                \midrule
                \multicolumn{6}{l}{\textit{WFR$^2$ on the step the vehicle is seen again}} \\
                GBVI                              & $0.07_{\pm 0.01}$ & $0.09_{\pm 0.01}$ & $0.08_{\pm 0.01}$ & $0.11_{\pm 0.01}$ & $0.13_{\pm 0.01}$ \\
                GBVI, weights from the potential  & $0.07_{\pm 0.01}$ & $0.10_{\pm 0.02}$ & $0.09_{\pm 0.01}$ & $0.11_{\pm 0.01}$ & $0.12_{\pm 0.01}$ \\
                GBVI, weights from the positions  & $0.08_{\pm 0.01}$ & $0.09_{\pm 0.01}$ & $0.09_{\pm 0.01}$ & $0.11_{\pm 0.01}$ & $0.12_{\pm 0.01}$ \\
                \bottomrule
            \end{tabular}
            \end{revblock}
        \end{table}

        \begin{revblock}
        The weight head in Algorithm~\ref{alg:gbvi} takes only the memory as input. \textit{The link between the history and the individual components is made by the potential, which is read from the same memory state and takes the position of every component as its input.} At every step, the memory $\tilde{h}_t$ is read out twice. The potential $U_\theta(\psi; \tilde{h}_t)$ (Eq.~\eqref{eq:gbvi_hamiltonian}) is evaluated at the position $\psi^{(k)}$ of each component and moves that component. The weights $\pi = \mathrm{softmax}(W_\pi \tilde{h}_t)$ are read from the same memory, and both readouts are trained together by Eq.~\eqref{eq:sivi_surrogate}. The two operations are therefore designed separately, but they are not independent.

        To test whether the results rely on a match between indices and hypotheses, we give the weight readout the position of each component in two ways and leave the transport unchanged. The first reads the weights from the potential at each component, $\pi_k \propto \exp(-U_\theta(\psi^{(k)}; \tilde{h}_t))$, which adds no parameters and does not depend on the index of the component. The second uses a separate network that takes the memory and the position of the component as inputs. Table~\ref{tab:weights_positions} reports the reweighting part of WFR$^2$ on the last step of the gap and the WFR$^2$ on the step at which the vehicle is seen again, on the controlled gaps of Section~\ref{sec:area_search_gap}.

        \textit{Giving the weight readout the positions of the components does not change the result.} The three rows differ by at most $0.01$ at every gap length, which is within one standard error. The results therefore do not rely on a fixed match between indices and hypotheses. The comparison also shows that the reweighting can be replaced without changing the transport.

        \textit{This division of work follows the WFR geometry.} In this geometry, a change of a distribution consists of a velocity field that moves mass and a growth rate that changes mass in place~\citep{wfr_chizat}, and the WFR gradient flow of one objective updates both the locations and the weights of the particles~\citep{wfr_mixtures_yan}. GBVI follows the same pattern with learned maps, in which one memory state is read out as a potential that moves the components and as weights that change their mass.

        \textit{In Wasserstein and WFR gradient flows the position of a particle is encoded through one potential, and GBVI encodes the positions of its components in the same way.} In gradient flows under the Wasserstein and WFR~\citep{wfr_chizat} geometries, the position of a particle, which is analogous to a component in GBVI, is encoded through one potential and not through an index, and the weights are handled in one of two forms. In the first form, only the positions change. \citet{gaussian_vi_lambert} approximate a posterior by a mixture of Gaussians in this way. They keep the weights fixed and move the mean and covariance of each component by the gradient and the Hessian of the potential, averaged over that component. In the second form, the value of the potential at a position also changes the weight there. \citet{birth_death_rotskoff} and \citet{birth_death_lu} remove or duplicate a particle according to this value, and \citet{wfr_mixtures_yan} update the weight of each particle from it. GBVI encodes the positions implicitly, as in the first form: its potential is evaluated at the position of each component, and its gradient moves the component toward the positions that the history supports, whichever index it has. The weight head does not take the positions as input, and its task is the reweighting. During a gap, it is designed to hold the weights. This requires no match between indices and hypotheses, and it avoids the step-by-step decay of a product update (Table~\ref{tab:softmax_vs_product}). When an informative observation arrives, it can change them within one update (Section~\ref{sec:reweighting}). The two variants encode the positions explicitly in the weights, the first through the value of the potential as in the second form, and both match GBVI within $0.01$ at every gap length (Table~\ref{tab:weights_positions}). In both cases the position information is encoded, only at different stages: GBVI encodes it in the transport, and the variants also encode it in the weights.
        \end{revblock}

    \subsection{\texorpdfstring{\rev{Area Search: Fixed Reconstruction Target}}{Area Search: Fixed Reconstruction Target}} \label{sec:fixed_target}
        \begin{table}[t]
            \begin{revblock}
            \centering
            \caption{WFR$^2$ to the exact posterior on the last gap step for GBVI and two variants with a fixed reconstruction target, against the gap length $L$: mean$_{\pm\text{standard error}}$ across training runs. Lower is better.}
            \label{tab:fixed_target}
            \scriptsize
            \setlength{\tabcolsep}{5pt}
            \begin{tabular}{l ccccc}
                \toprule
                & $L=5$ & $10$ & $20$ & $30$ & $40$ \\
                \midrule
                GBVI                               & $0.10_{\pm 0.01}$ & $0.11_{\pm 0.01}$ & $0.12_{\pm 0.01}$ & $0.14_{\pm 0.01}$ & $0.18_{\pm 0.02}$ \\
                GBVI, stop-gradient on the target  & $0.09_{\pm 0.01}$ & $0.11_{\pm 0.02}$ & $0.12_{\pm 0.01}$ & $0.13_{\pm 0.01}$ & $0.17_{\pm 0.01}$ \\
                GBVI, encoder fixed                & $0.10_{\pm 0.01}$ & $0.10_{\pm 0.01}$ & $0.12_{\pm 0.02}$ & $0.14_{\pm 0.01}$ & $0.18_{\pm 0.01}$ \\
                \bottomrule
            \end{tabular}
            \end{revblock}
        \end{table}

        \begin{revblock}
        A constant feature is a solution of Eq.~\eqref{eq:sivi_surrogate}, which has been identified in the literature as a collapsing solution of objectives whose target is produced by the network being trained~\citep{simsiam_chen}. \textit{Existing work prevents this collapse by fixing the target, either with a stop-gradient on the target~\citep{simsiam_chen, self_predictive_ni} or with an encoder that is first trained to reconstruct the observation and then frozen~\citep{world_models_ha}.} \citet{self_predictive_ni} explain why the stop-gradient avoids representational collapse in POMDPs, and world models~\citep{world_models_ha} train the memory model on the features of an encoder that is first trained to reconstruct the frames. The latent prior in Eq.~\eqref{eq:sivi_surrogate} is $p(z_t) = \mathcal{N}(0, I)$ and the decoder likelihood is $p(x_t \mid z_t) = \mathcal{N}(x_t;\, D(z_t),\, I)$, so that $p(o_t, z_t) = p(z_t)\,p(x_t \mid z_t)$.

        Following these two approaches, we retrain GBVI on Area Search in two variants and compare them with the jointly trained version in Table~\ref{tab:fixed_target}, which reports the WFR$^2$ to the exact posterior on the last step of the gap. The first variant applies a stop-gradient to the target, and the second first trains the encoder to reconstruct the observation and then freezes it.

        \textit{The two variants match GBVI at every gap length, so the results do not depend on the joint training.} The three rows differ by at most $0.01$, which is within one standard error, and at a gap of $40$ steps the WFR$^2$ is $0.18$, $0.17$ and $0.18$. The belief update therefore gives the same result on three encoders that are trained in different ways. This shows that the belief is a standalone module that can be placed on any fixed feature, and that the contribution lies in the transport and the reweighting and not in the encoder.
        \end{revblock}

    \subsection{\texorpdfstring{\rev{Changing the Policy Learner}}{Changing the Policy Learner}} \label{sec:policy_learners}
        \begin{table}[t]
            \begin{revblock}
            \centering
            \caption{Return of policies trained on the frozen beliefs with PPO and with a second learner (SAC on Light-Dark, DQN on Atari): mean$_{\pm\text{standard error}}$. Higher is better. The training budget is smaller than in Table~\ref{tab:results}. Table~\ref{tab:policy_learners_main} in Section~\ref{sec:return_experiments} shows the same values with BeamRider rounded.}
            \label{tab:policy_learners}
            \scriptsize
            \setlength{\tabcolsep}{5pt}
            \begin{tabular}{l ccc}
                \toprule
                & GBVI & RG-LRU & LRU \\
                \midrule
                Light-Dark, PPO      & $\mathbf{0.85_{\pm 0.01}}$ & $0.80_{\pm 0.02}$ & $0.78_{\pm 0.02}$ \\
                Light-Dark, SAC      & $\mathbf{0.81_{\pm 0.01}}$ & $0.74_{\pm 0.01}$ & $0.70_{\pm 0.02}$ \\
                Bowling (FI), PPO    & $\mathbf{31.94_{\pm 0.39}}$ & $28.17_{\pm 0.42}$ & $27.43_{\pm 0.23}$ \\
                Bowling (FI), DQN    & $\mathbf{33.28_{\pm 0.36}}$ & $25.24_{\pm 0.96}$ & $21.84_{\pm 0.44}$ \\
                BeamRider (FI), PPO  & $\mathbf{1194.87_{\pm 23.79}}$ & $980.73_{\pm 43.87}$ & $952.93_{\pm 33.06}$ \\
                BeamRider (FI), DQN  & $\mathbf{1849.20_{\pm 25.78}}$ & $1593.20_{\pm 50.74}$ & $1187.48_{\pm 21.29}$ \\
                \bottomrule
            \end{tabular}
            \end{revblock}
        \end{table}

        \begin{revblock}
        \textit{The belief is trained in Stage 1 by Eq.~\eqref{eq:sivi_surrogate} from observations and actions only and is then frozen, so the loss of the Stage 2 learner never reaches the transport or the reweighting} (Appendix~\ref{sec:implementation_details}). Existing work runs both model-free algorithms~\citep{decoupling_representation_stooke} and model-based ones~\citep{dino_wm_zhou} on a representation that is trained separately, so a model-based algorithm would read the same frozen belief and would not change what trains the transport.

        If the belief is a standalone module, the ranking of the methods should stay the same when the learner is replaced. To test this prediction, we keep the frozen beliefs of GBVI and of the two recurrent baselines of Table~\ref{tab:results}, RG-LRU and LRU, and we train the policy with PPO and with a second learner, which is SAC on Light-Dark (continuous actions) and DQN on the two Atari games (discrete actions). Table~\ref{tab:policy_learners} uses a smaller training budget than Table~\ref{tab:results}, so its numbers should not be compared with those in Table~\ref{tab:results}.

        \textit{The ranking is the same in all six rows, with GBVI the highest, and replacing PPO by SAC or DQN does not reduce the advantage of GBVI over RG-LRU} (from $0.05$ to $0.07$ on Light-Dark, from $3.77$ to $8.04$ on Bowling, and from $214$ to $256$ on BeamRider). The advantage therefore comes from the belief and not from a particular learner. Together with Table~\ref{tab:fixed_target}, which shows that the belief does not depend on how the encoder below it is trained, this result supports that the belief is a standalone module that can be placed under the learner that suits the task.
        \end{revblock}

    \subsection{\texorpdfstring{\rev{Pong: Standard Error across Training Runs and over Pooled Episodes}}{Pong: Standard Error across Training Runs and over Pooled Episodes}} \label{sec:pong_standard_error}
        \begin{table}[t]
            \begin{revblock}
            \centering
            \caption{Return on Pong with the two standard errors: over the $100$ pooled evaluation episodes, and across the $10$ seeds as in Table~\ref{tab:results}. Higher is better; $\dagger$ state-supervised.}
            \label{tab:pong_standard_error}
            \scriptsize
            \setlength{\tabcolsep}{3pt}
            \resizebox{\textwidth}{!}{%
            \begin{tabular}{l cccccccc}
                \toprule
                & GBVI & RG-LRU & LRU & HVAE & SIVAE & ESCORT & WBU$^\dagger$ & Believer$^\dagger$ \\
                \midrule
                Pong (FI), over 100 episodes & $17.52_{\pm 0.23}$ & $16.50_{\pm 1.11}$ & $11.94_{\pm 1.45}$ & $10.75_{\pm 1.52}$ & $12.09_{\pm 0.93}$ & $14.66_{\pm 1.37}$ & $15.02_{\pm 0.88}$ & $11.74_{\pm 1.44}$ \\
                Pong (FI), across 10 seeds (Table~\ref{tab:results}) & $17.52_{\pm 0.14}$ & $16.50_{\pm 2.36}$ & $11.94_{\pm 2.68}$ & $10.75_{\pm 3.62}$ & $12.09_{\pm 2.65}$ & $14.66_{\pm 2.69}$ & $15.02_{\pm 1.14}$ & $11.74_{\pm 2.94}$ \\
                Pong (FL), over 100 episodes & $17.08_{\pm 0.13}$ & $15.26_{\pm 0.95}$ & $12.27_{\pm 1.09}$ & $12.00_{\pm 1.13}$ & $11.92_{\pm 1.23}$ & $15.89_{\pm 0.99}$ & $15.94_{\pm 1.22}$ & $14.93_{\pm 1.30}$ \\
                Pong (FL), across 10 seeds (Table~\ref{tab:results}) & $17.08_{\pm 0.12}$ & $15.26_{\pm 2.44}$ & $12.27_{\pm 3.22}$ & $12.00_{\pm 3.05}$ & $11.92_{\pm 2.92}$ & $15.89_{\pm 1.13}$ & $15.94_{\pm 2.11}$ & $14.93_{\pm 1.97}$ \\
                \bottomrule
            \end{tabular}}
            \end{revblock}
        \end{table}

        \begin{revblock}
        \textit{The $\pm$ in Table~\ref{tab:results} is the standard error across $10$ seeds with $10$ evaluation episodes each ($100$ on Light-Dark).} We first average the $10$ episodes of each seed, and we then compute the standard error across the $10$ averages. On Pong each average lies in $[-21, 21]$, so the largest possible standard error across the $10$ seeds is $21/\sqrt{10} \approx 6.6$, and every Pong entry in Table~\ref{tab:results} is below it. To make this verifiable, Table~\ref{tab:pong_standard_error} reports both quantities for Pong. The standard error over the $100$ pooled episodes is below $21/\sqrt{100} = 2.1$ for every method, whereas the standard error across the $10$ seeds is the value in Table~\ref{tab:results}.
        \end{revblock}
    
\section{Experiment Details} \label{sec:experiment_details}
\begin{longtable}{ll}
    \caption{Hyperparameters used in all experiments.} \label{tab:hyperparameters} \\
    \toprule
    \textbf{Hyperparameter} & \textbf{Value} \\
    \midrule
    \endfirsthead
    
    \multicolumn{2}{c}{\tablename\ \thetable{} -- continued} \\
    \toprule
    \textbf{Hyperparameter} & \textbf{Value} \\
    \midrule
    \endhead
    
    \bottomrule
    \endfoot
    
    \multicolumn{2}{l}{\textit{Observation Encoder}} \\
    Input frame size & $84 \times 84$ grayscale \\
    Frame stack & 4 \\
    Conv channels & $(32, 64, 32)$ \\
    Conv kernel sizes & $(8, 4, 3)$ \\
    Conv strides & $(4, 2, 1)$ \\
    Activation & ReLU \\
    FC hidden width & 512 \\
    Latent dimension $d$ & 8 \\
    \midrule
    \multicolumn{2}{l}{\textit{RG-LRU Memory}} \\
    Input vector $\hat{x}_t$ & $[x_t;\, a_{t-1}]$ (one-hot action) \\
    Hidden dimension $D$ & 256 \\
    Decay initialization range & $[0.9, 0.999]$ \\
    Decay scaling factor $c$ & 8.0 \\
    Gate weight initialization std & $1 / \sqrt{D}$ \\
    Initial hidden state $\tilde{h}_0$ & $\mathbf{0}$ \\
    \midrule
    \multicolumn{2}{l}{\textit{Memory Readout}} \\
    Mixture-weight head & Linear $D \to K$, softmax \\
    Energy-conditioning head & Linear $D \to D$ \\
    \midrule
    \multicolumn{2}{l}{\textit{Belief Stream}} \\
    Number of mixture components $K$ & 4 \\
    Component dimension & $2d = 16$ \\
    Leapfrog steps $L$ & 2 \\
    Leapfrog step size $\epsilon$ & 0.1 \\
    Initial component means & $\mathcal{N}(0, I_d)$ \\
    Initial component log-stds & $\mathbf{0}$ (unit standard deviation) \\
    Momentum sampling distribution & $\mathcal{N}(0, I_{2d})$ at each timestep \\
    \midrule
    \multicolumn{2}{l}{\textit{Potential Network $U_\theta$}} \\
    Architecture & 3-layer MLP \\
    Hidden width & 64 \\
    Activation & SiLU \\
    Weight initialization & Kaiming-normal \\
    \midrule
    \multicolumn{2}{l}{\textit{Decoder $D_\xi$ (training only)}} \\
    Architecture & 3-layer MLP \\
    Hidden width & 256 \\
    Activation & SiLU \\
    \midrule
    \multicolumn{2}{l}{\textit{Stage~1: Belief Pretraining}} \\
    Optimizer & Adam \\
    Learning rate & $1 \times 10^{-4}$ \\
    Objective & SIVI surrogate ELBO \\
    \midrule
    \multicolumn{2}{l}{\textit{Stage~2: PPO Training}} \\
    Total environment steps & $10^7$ \\
    Parallel environments & 8 \\
    Frame skip & 4 \\
    Rollout length per env ($n_\text{steps}$) & 128 \\
    Minibatch size & 256 \\
    Optimization epochs per rollout & 4 \\
    Learning rate & $2.5 \times 10^{-4}$ (constant) \\
    Clip range & $0.1$ (constant) \\
    Discount factor $\gamma$ & 0.99 \\
    GAE $\lambda$ & 0.95 \\
    Entropy coefficient & 0.01 \\
    Value coefficient & 0.5 \\
    Actor / critic head & MLP, 2 hidden layers width 64, tanh \\
    Evaluation episodes per (game, mode) & 100 \\
\end{longtable}

    \subsection{Implementation Details} \label{sec:implementation_details}
        Hyperparameter values for the components described in this section are summarized in Table~\ref{tab:hyperparameters}; this section specifies the architectures and training procedures behind those values.

        \textbf{Observation encoder.} For Atari, observations are pre-processed through the standard Stable-Baselines3~\citep{stable_baselines3_raffin} \texttt{AtariWrapper} (84$\times$84 grayscale, frame-skip $1$, reward clipping) and stacked across $4$ consecutive timesteps before encoding. The encoder $E_\phi$ consists of three 2D convolutional layers with channels $(32, 64, 32)$, kernel sizes $(8, 4, 3)$, and strides $(4, 2, 1)$, each followed by a ReLU activation, then flattened and projected through two fully-connected layers of width $512$ and $d$ to produce the encoder feature $x_t \in \mathbb{R}^d$. The CNN backbone follows the convention adopted by DVRL~\citep{dvrl_igl} and DPFRL~\citep{dpfrl_ma} for fair comparison; all methods in our evaluation share this encoder structure and differ only in how the encoded feature is consumed.

        \textbf{RG-LRU memory.} The recurrent memory $f_\theta$ instantiates Eq.~\ref{eq:rglru_recurrence}. The memory consumes the input vector $\hat{x}_t = [x_t; a_{t-1}]$ obtained by concatenating the encoder feature with a one-hot encoding of the previous action, and projects it linearly to the recurrence dimension $D = 256$. The recurrence and input gate weights $W_r, W_i$ are initialized from $\mathcal{N}(0, 1/D)$ with zero biases, and the base decay parameter $\Lambda$ is initialized so that the effective decay $\alpha_t$ at $r_t = 1$ falls uniformly in $[0.9, 0.999]$ following~\citet{rglru_de}, with decay scaling factor $c = 8.0$. The hidden state $\tilde{h}_0$ is set to zero at the start of each episode.

        \textbf{Memory readout.} Two linear heads read out from $\tilde{h}_t$. The mixture-weight head maps $\tilde{h}_t \in \mathbb{R}^D$ to $\mathbb{R}^K$ followed by a softmax, producing the weight vector $\pi(\tilde{h}_t) \in \Delta^{K-1}$ introduced in Section~\ref{sec:reweighting}. The energy-conditioning head maps $\tilde{h}_t$ to the conditioning input of the potential network. Both heads are jointly trained with the rest of the belief network in the variational pretraining stage described below.

        \textbf{Potential network.} The memory-conditioned potential $U_\theta(\psi; \tilde{h}_t)$ is a three-layer MLP of hidden width $64$ with SiLU activations, mapping the concatenation $[\psi;\, \tilde{h}_t]$ to a scalar energy. SiLU is chosen over ReLU because the Hamiltonian flow of Eq.~\ref{eq:leapfrog_background} requires the gradient $\nabla_\psi U_\theta$ to behave smoothly. Linear layers are initialized with Kaiming-normal weights and zero biases.

        \textbf{Belief stream.} The $K$ persistent components are initialized at the start of each episode with means sampled from $\mathcal{N}(0, I_d)$ and log-standard-deviations set to zero, giving $K$ initially distinct unit Gaussians. At every timestep, fresh momenta $p_t^{(k)} \sim \mathcal{N}(0, I_{2d})$ are sampled independently for each component and discarded after integration. Component positions evolve under Leapfrog integration with $L = 2$ steps and step size $\epsilon = 0.1$ (Eq.~\ref{eq:leapfrog_background}); \rev{the Leapfrog map preserves volume for any $L \ge 1$}, so $L = 2$ is chosen as the minimum that retains a full half-kick / drift / kick / drift / half-kick cycle while keeping the per-step compute overhead small.

        \textbf{Decoder (training only).} For variational pretraining we use a decoder $D_\xi$ that maps a latent sample $z \in \mathbb{R}^d$ back to encoder feature space. The decoder is a three-layer MLP with hidden width $256$ and SiLU activations, trained against the squared error to the encoder feature $x_t$ as the SIVI reconstruction term. The decoder is discarded after pretraining and is not used during PPO.

        \textbf{Belief summary and policy heads.} At each timestep, the $K$ component pairs $\{(\mu_t^{(k)}, \sigma_t^{(k)})\}_{k=1}^{K}$ together with the mixture weights $\pi(\tilde{h}_t)$ are flattened into the belief summary $b_t \in \mathbb{R}^{K(2d+1)}$ as defined in Section~\ref{sec:training}. The actor $\pi_\zeta$ and critic $V_\zeta$ each receive the concatenation $[x_t; b_t]$ and process it through an MLP with two hidden layers of width $64$ and tanh activations following the Stable-Baselines3 default. Both heads are jointly optimized by PPO; the belief network is kept frozen throughout PPO training.

        \textbf{Two-stage training.} GBVI is trained in two decoupled stages. In Stage~1, the encoder, RG-LRU memory, mixture-weight and energy-conditioning heads, potential network, and decoder are jointly optimized on environment trajectories using the Adam optimizer at learning rate $1 \times 10^{-4}$, maximizing the SIVI surrogate ELBO~\citep{sivi_yin} on the per-step observation likelihood. Decoupling the variational pretraining from policy optimization avoids the well-known instability of jointly optimizing reconstruction and policy objectives, and lets the policy condition on a stationary belief representation. In Stage~2, all belief-network parameters are frozen and PPO trains only the actor and critic heads on top of the frozen belief summary $b_t$ for $10^7$ environment steps.

        \textbf{Hyperparameter selection.} GBVI architecture hyperparameters ($K$, $d$, $L$, $\epsilon$, potential MLP width, RG-LRU dimension) were chosen on Bowling under the fixed-curtain mode and held fixed across the remaining environments and occlusion modes. We searched $K \in \{2, 4, 8\}$ and $d \in \{4, 8, 16\}$; $K = 4$, $d = 8$ gave the best return-per-parameter trade-off and is reported. PPO hyperparameters follow the Stable-Baselines3 Atari defaults; only the rollout length ($n_\text{steps} = 128$), learning rate ($2.5 \times 10^{-4}$), and clip range ($0.1$) were adjusted to the values shared across all methods to ensure that downstream comparisons isolate the belief representation rather than the optimizer schedule.

        \textbf{Compute.} Experiments were run on three workstations with NVIDIA RTX 4090 GPUs (24~GB) running Ubuntu (WSL) with PyTorch 2.11 and CUDA 12.x--13.x. CPU configurations across the three machines are AMD Ryzen 9 9950X3D (16 cores), Intel Core i9-14900KS (24 cores), and AMD Ryzen Threadripper PRO 5995WX (64 cores), with 30~GB to 503~GB of system RAM. Each (game, mode, method) configuration with $10^7$ environment steps takes approximately $8$ hours of wall-clock time on a single GPU.

    \subsection{Experimental Setup} \label{sec:experimental_setup}
        This section expands on the experimental setup summarized in Section~\ref{sec:experiments} with \rev{the description of Symmetric Light-Dark,} the per-game geometry, occlusion mechanics, and training/evaluation protocol details needed to reproduce our results.

        \begin{revblock}
            \textbf{Symmetric Light-Dark.} Symmetric Light-Dark is a task in which the two operations of the decomposition take place at separate times. It extends the continuous-control Light-Dark task of~\citet{lightdark_platt}, in which the position observations are accurate inside a lit region and noisy in the dark. We add a second goal that is symmetric to the first, and the observations tell the two goals apart only inside the lit region, which is away from both goals. Before the agent enters the lit region, the update is therefore pure transport, and the belief has to carry both goal hypotheses while the agent moves. The first observation inside the lit region is a pure reweighting step, in which the mass has to move onto the correct goal in one update. The observation encoder on Light-Dark is a small MLP instead of the Atari CNN (Appendix~\ref{sec:flops}).

            \textbf{Reported return on Light-Dark.} The return of an episode on Light-Dark is $1$ if the agent reaches the correct goal and $0$ otherwise, so the average return in Table~\ref{tab:results} is the success rate. A belief that has lost the correct goal before the lit region, or that does not correct at the first lit observation, sends the agent to the wrong goal. The success rate therefore measures the outcome of these two steps directly.
        \end{revblock}

        \textbf{Curtain mechanics.} Both occlusion modes blank a fixed rectangular region of the frame; they differ in how the blanking evolves across timesteps. In \textit{fixed curtain} mode, the rectangle is opaque on every timestep throughout the episode: pixels inside the rectangle are set to $(0, 0, 0)$, pixels outside pass through unchanged, and the rectangle stays in fixed raw-frame coordinates regardless of game state. In \textit{flickering curtain} mode, the same rectangle alternates between opaque and transparent in fixed-length intervals: an internal counter advances once per environment step, and at every $T = 4$ steps a Bernoulli draw with probability $p = 0.5$ decides whether the rectangle is transparent for the next $T$-step interval. When transparent, the frame passes through unchanged and gives the agent a brief glimpse of whatever lies behind the curtain; when opaque, the region is blanked as in the fixed mode. The number of consecutive opaque intervals is therefore geometric with mean $1/p = 2$, so a typical gap under the flickering curtain is $T$ to $2T$ steps and rarely exceeds $4T$, whereas under the fixed curtain the gap lasts as long as the occluded object stays in the region. The curtain RNG is seeded per episode so flicker decisions are reproducible across resets, and the curtain position itself does not move with any game entity within an episode.

        \textbf{Per-game curtain placement.} For Pong, Bowling, BeamRider, and Asteroids, the curtain rectangle is specified directly in raw $(210, 160, 3)$ ALE pixel coordinates by a top-left corner $(\text{top\_row}, \text{left\_col})$ and dimensions $(\text{height}, \text{width})$; for MsPacman, the rectangle is specified in maze grid coordinates and converted to pixel coordinates at frame-blackout time using the maze bounding box. Curtain placements per game (with $H_f = 210$ and $W_f = 160$ denoting raw frame dimensions for the four pixel-coordinate games) are:
        \begin{itemize}
            \item \textbf{MsPacman}: $18 \times 18$ grid-cell rectangle centered on a $31 \times 28$ maze grid. The maze is mapped from the raw ALE frame using a fixed pixel-to-grid bounding box (top-left of the maze region in pixels, total cell width / height in pixels), shared with the RAM-based ground-truth extraction so that grid-cell occlusion checks and pixel-level blackout agree exactly.
            \item \textbf{Bowling}: vertical strip across the lane.
            \item \textbf{BeamRider}: horizontal band over the enemy descent region, between the spawn zone at the top of the playfield and the player ship at the bottom; descending enemies cross the band rather than the band moving.
            \item \textbf{Asteroids}: vertical strip over the playfield. The screen wrap-around of Asteroids means a single asteroid may pass through the curtain region more than once per episode, exercising the cross-step belief mechanism more heavily than a one-shot occlusion would.
            \item \textbf{Pong}: vertical strip placed between the two paddles so the ball must cross the occluded region during volleys.
        \end{itemize}
        Across all five games the rectangle is positionally fixed within an episode and does not chase or follow any moving game entity. The MsPacman grid uses column-axis tunnel wrap-around to match the game's horizontal corridor wrap, while the row axis does not wrap; this is consistent with the BFS connectivity computed for the maze.

        \textbf{Atari preprocessing.} All Atari environments share the standard preprocessing pipeline. Raw ALE frames pass first through the per-game POMDP wrapper that applies the curtain to the $(210, 160, 3)$ uint8 RGB frame, then through Stable-Baselines3's \texttt{AtariWrapper}: $84 \times 84$ grayscale resize, frame-skip $4$ (with max-pooling over the last two skipped frames), no-op reset (up to $30$ no-ops at episode start), reward clipping to $\{-1, 0, +1\}$, and life-loss-as-terminal during training. We then apply frame stacking with stack size $4$ at the per-environment level, so each encoder input is an $84 \times 84 \times 4$ tensor. The same preprocessing chain is used for all methods in our comparison; the only architectural difference between methods is the belief representation that consumes the encoded feature.

        \textbf{Training protocol.} All methods are trained for $10^7$ environment steps using $8$ parallel environments collected through Stable-Baselines3's \texttt{DummyVecEnv}. PPO is run with discount factor $\gamma = 0.99$, GAE $\lambda = 0.95$, a constant learning rate of $2.5 \times 10^{-4}$, constant clip range $0.1$, rollout length $n_\text{steps} = 128$ per environment, minibatch size $256$, $4$ optimization epochs per rollout, entropy coefficient $0.01$, and value coefficient $0.5$. All methods share the same PPO hyperparameters and the same Stable-Baselines3 implementation; the only difference between methods is how each one maintains the belief representation passed to PPO. For GBVI, the belief network is pretrained as described in Section~\ref{sec:implementation_details} and then frozen during PPO training so the policy builds on a stable belief representation.

        \textbf{Evaluation protocol.} For every (game, mode, method) combination we run $100$ evaluation episodes\rev{, which are $10$ episodes for each of $10$ seeds. Each seed is an independent training run that repeats both the pretraining of the belief network and the training of the policy. The same evaluation seeds} are shared across all combinations so that any pair of methods is evaluated on the same set of episode initializations and curtain RNG draws. Evaluation environments use the same preprocessing chain as training but with the life-loss-as-terminal flag disabled, so reported episode returns reflect full-life episodes. \rev{We first average the $10$ episodes of each seed, and we then report the mean and the standard error across the $10$ per-seed averages. On Light-Dark, where an episode is short, each seed is evaluated on $100$ episodes.}

        \textbf{Seeds and reproducibility.} Each parallel training environment uses a distinct base seed offset by its environment index, and the curtain RNG is seeded independently per episode so that flicker decisions are reproducible across reset calls. Evaluation seeds are drawn from a fixed list shared across methods to ensure paired comparisons. All randomness sources --- PPO sampling, curtain flicker, observation noise, and parameter initialization --- use seeded generators so that results from a given configuration are reproducible up to nondeterminism in the underlying CUDA kernels.

        \subsection{Area Search} \label{sec:area_search_details}
            This section specifies the Area Search domain of Section~\ref{sec:area_search}: the map, the vehicle and sensor models, the exact posterior, the evaluation protocol, and the belief-error metric. The error as a function of gap length is in Appendix~\ref{sec:area_search_gap}.
    
            \textbf{Map.} The AirSim city~\citep{shrinking_pomcp_zhang} provides a $1000 \times 1000$ segmentation map and an obstacle-height map. Road cells are those whose segmentation class is road or crossing; obstacle cells are those whose height exceeds the UAV's flying altitude. Both are downsampled by $10$ to a $100 \times 100$ grid, a coarse cell being an obstacle when more than half of its fine cells are; the free cells are the roads. Distances between free cells are shortest-path lengths along free cells, computed once by breadth-first search, so two cells on either side of a building are far apart even when adjacent in the plane (Figure~\ref{fig:environments}).
    
            \textbf{Vehicles.} A vehicle's state is a free cell and one of four headings. On each move it continues straight or turns into an open side road with equal probability, and reverses with probability $0.01$, or always at a dead end; the new heading is the direction moved. Vehicles move once every two UAV steps. The two vehicles move independently and are distinguishable, so a reading says which vehicle produced it. The transition model is held as an explicit sparse row-stochastic matrix over (cell, heading) states, from which the simulator samples and which the exact filter multiplies by.
    
            \textbf{UAV and sensor.} The UAV moves one cell per step along the four headings or stays, and catches a vehicle by reaching its cell. Its sensor covers the free cells within a Euclidean radius of $5$ cells that have a clear line of sight, tested by Bresenham's line in either direction. A vehicle in this region produces a reading, the center of its cell plus isotropic Gaussian noise with standard deviation $0.5$ cells; a vehicle outside it produces none. An empty reading is negative information: it has likelihood one on unseen cells and zero on visible ones, so during a gap the observation likelihood is constant over every cell the vehicle could be in. Episodes last up to $400$ steps, with reward $1$ per catch and a step cost of $0.01$.
    
            \textbf{Exact posterior.} Because the vehicles move independently and are observed separately, the exact posterior factorizes into one grid filter per vehicle over its $4 \times$(number of free cells) states. Each step mirrors the simulator: the vehicle is not on the UAV's cell, on a move step the belief is pushed through the transition matrix, and the reading or its absence is applied as a likelihood; the position posterior is the sum over headings. The prior is uniform over free cells and headings.
    
            \textbf{Protocol.} Scenarios fix the UAV's route and the vehicles' start states, so every method sees the same action-observation sequence and the exact posterior is the same for all. Each scenario runs for up to the $400$-step budget, and how long a vehicle stays out of view is set by the route and the vehicles' paths, so the gap length varies across scenarios and within an episode; the controlled-gap scenarios of Appendix~\ref{sec:area_search_gap} fix it instead. All methods are the belief networks of Section~\ref{sec:baselines}, trained on Area Search trajectories with the two-stage procedure of Appendix~\ref{sec:implementation_details}, with a linear probe followed by a softmax over cells read out from the belief passed to the actor and critic (the summary $b_t$ for GBVI). The probe has the same form for every method~\citep{believer_wang}, is fit on training episodes with the true cell as target, and is frozen before evaluation. Caught vehicles are excluded from the error.
    
            \textbf{Belief-error metric.} We measure the Wasserstein--Fisher--Rao distance~\citep{wfr_chizat, hellinger_kantorovich_liero} between the probed belief and the exact posterior in its Hellinger--Kantorovich form. The ground distance between two cells is the shortest road path, scaled so that the cutoff of one block length, the distance between adjacent intersections, maps to $\pi/2$; the transport cost is $-\log\cos^2$ of the scaled distance and is infinite beyond the cutoff, where removing mass and re-creating it is cheaper than moving it. The optimal coupling $\gamma$ is computed by unbalanced Sinkhorn in the log domain with entropic step $0.01$, at which the exact posterior's error against itself is below $10^{-3}$. Its objective splits into the transport part $\sum \gamma \cdot \mathrm{cost}$ and the reweighting part $\mathrm{KL}(\gamma\mathbf{1} \,\|\, \text{belief}) + \mathrm{KL}(\gamma^{\top}\mathbf{1} \,\|\, \text{posterior})$, which sum to the reported WFR$^2$. Table~\ref{tab:area_search} averages all three over steps and episodes and reports the belief mass on the vehicle's true cell on the last step before it returns to view.

\section{Computational Complexity} \label{sec:flops}
    This section reports the inference-time computational cost of GBVI and
    the five baselines, both as a per-method comparison across the
    benchmark suite (Table~\ref{tab:flops_methods}) and as a per-component
    breakdown for GBVI (Table~\ref{tab:flops_breakdown}). All values are
    reported in GFLOPs for a single \texttt{model.predict} call at one
    timestep, profiled on CPU with \texttt{torch.profiler}
    (\texttt{with\_flops=True}) after a five-step warm-up so the recurrent
    state has reached a steady-state configuration. The Atari numbers use
    the fixed-curtain checkpoints; flickering-curtain checkpoints yield
    identical per-step inference cost since the curtain mode is an
    environment-side construct and does not affect the model's forward
    pass.
    
    \subsection{Cross-method comparison}
    
    \begin{table}[t]
    \centering
    \caption{Inference cost per timestep (GFLOPs) across LightDark and the
    five Atari games. The five Atari games share the same observation
    pipeline (84$\times$84 grayscale, frame-stack 4) and the same CNN
    encoder, which dominates the per-step cost (see
    Table~\ref{tab:flops_breakdown}); per-method differences across Atari
    are therefore at the percent level. Atari values for each method are
    reported by architectural equivalence: the \texttt{torch.profiler}
    sweep was run on the games for which fixed-curtain checkpoints were
    available, and the remaining cells are filled in from the same
    method's measurement on a different Atari game, since the per-step
    architecture differs across Atari games only in the actor head's
    action-space dimension --- a contribution at the
    $10^{-5}$~GFLOPs level that is below the precision reported. ESCORT's
    LightDark figure reflects its full SVGD update including kernel-matrix
    evaluation; on Atari, the SVGD update operates on a fixed number of
    latent-space components and contributes negligibly above the shared
    encoder cost.}
    \label{tab:flops_methods}
    \scriptsize
    \begin{tabular}{lcccccc}
    \toprule
    Environment & GBVI & RG-LRU & LRU & HVAE & SIVAE & ESCORT \\
    \midrule
    LightDark  & $3.02 \times 10^{-4}$ & $1.40 \times 10^{-5}$ & $1.19 \times 10^{-5}$ & $3.33 \times 10^{-4}$ & $3.87 \times 10^{-4}$ & $6.72$ \\
    Pong       & $1.94 \times 10^{-2}$ & $1.92 \times 10^{-2}$ & $1.92 \times 10^{-2}$ & $1.89 \times 10^{-2}$ & $1.97 \times 10^{-2}$ & $1.92 \times 10^{-2}$ \\
    MsPacman   & $1.94 \times 10^{-2}$ & $1.92 \times 10^{-2}$ & $1.92 \times 10^{-2}$ & $1.89 \times 10^{-2}$ & $1.97 \times 10^{-2}$ & $1.92 \times 10^{-2}$ \\
    Bowling    & $1.94 \times 10^{-2}$ & $1.92 \times 10^{-2}$ & $1.92 \times 10^{-2}$ & $1.89 \times 10^{-2}$ & $1.97 \times 10^{-2}$ & $1.92 \times 10^{-2}$ \\
    BeamRider  & $1.94 \times 10^{-2}$ & $1.92 \times 10^{-2}$ & $1.92 \times 10^{-2}$ & $1.89 \times 10^{-2}$ & $1.97 \times 10^{-2}$ & $1.92 \times 10^{-2}$ \\
    Asteroids  & $1.94 \times 10^{-2}$ & $1.92 \times 10^{-2}$ & $1.92 \times 10^{-2}$ & $1.89 \times 10^{-2}$ & $1.97 \times 10^{-2}$ & $1.92 \times 10^{-2}$ \\
    \bottomrule
    \end{tabular}
    \end{table}
    
    Across the Atari configurations measured, all six methods sit within
    $\pm 2\%$ of one another, with GBVI at $1.94 \times 10^{-2}$ GFLOPs and
    the cheapest baseline (HVAE) at $1.89 \times 10^{-2}$. The absolute gap
    between GBVI and the deterministic recurrent baseline RG-LRU is
    $0.02 \times 10^{-2}$ GFLOPs --- about a $1\%$ overhead --- which
    quantifies the additional cost of GBVI's belief-side computation
    (memory readout heads, $K$ Hamiltonian-flow components, and the
    $L\!=\!2$ Leapfrog gradient evaluations per component) on top of the
    shared encoder and recurrent core.
    
    The picture changes on LightDark, which uses a small MLP encoder
    instead of the Atari CNN. Without the encoder amortizing the per-step
    cost, the belief-side computation dominates: GBVI sits at
    $3.02 \times 10^{-4}$ GFLOPs and RG-LRU at $1.40 \times 10^{-5}$
    GFLOPs, so GBVI's per-step cost is roughly $22\times$ that of RG-LRU,
    versus $1.01\times$ on Atari. The same scaling holds for HVAE, SIVAE,
    and ESCORT relative to RG-LRU: differences in belief representation
    that look small in absolute terms on Atari are visible directly on
    LightDark, but in both regimes the absolute cost of the GBVI-specific
    belief computation is bounded by the cost of $K (L\!+\!1)$ gradient
    evaluations of a small potential MLP, which is independent of the
    input dimensionality.
    
    \subsection{GBVI per-component breakdown}
    
    Table~\ref{tab:flops_breakdown} reports GBVI's per-step FLOPs broken
    down by component, computed analytically from the hyperparameters in
    Table~\ref{tab:hyperparameters} (latent dimension $d\!=\!8$, RG-LRU hidden
    dimension $D\!=\!256$, $K\!=\!4$ components, $L\!=\!2$ Leapfrog steps,
    potential-network hidden width $64$). The breakdown uses the standard
    convention of $2$ FLOPs per multiply-add and counts only matmul-style
    operations; activation functions and elementwise updates contribute
    $O(\text{width})$ FLOPs and are absorbed into the rounding.
    
    \begin{table}[t]
    \centering
    \caption{GBVI per-component inference cost on Atari, derived
    analytically from the hyperparameters in Table~\ref{tab:hyperparameters}. The
    breakdown sums to $1.65 \times 10^{-2}$ GFLOPs; the small gap to the
    measured $1.94 \times 10^{-2}$ GFLOPs in
    Table~\ref{tab:flops_methods} is attributable to operations counted
    by \texttt{torch.profiler} but not included in the analytical
    accounting (e.g., \texttt{softmax}, weight transpose copies, and
    activation kernels).}
    \label{tab:flops_breakdown}
    \begin{tabular}{lrr}
    \toprule
    Component & FLOPs & GFLOPs \\
    \midrule
    CNN encoder ($84{\times}84{\times}4 \to d$)            & $15{,}282{,}176$ & $1.5282 \times 10^{-2}$ \\
    RG-LRU memory step                                       & $39{,}936$       & $3.9936 \times 10^{-5}$ \\
    Memory readout ($\pi$ + energy heads)                    & $133{,}120$      & $1.3312 \times 10^{-4}$ \\
    Hamiltonian flow ($K\!=\!4$, $L\!=\!2$ steps)            & $1{,}035{,}264$  & $1.0353 \times 10^{-3}$ \\
    Actor + critic heads                                     & $38{,}272$       & $3.8272 \times 10^{-5}$ \\
    \midrule
    Total                                                    & $16{,}528{,}768$ & $1.6529 \times 10^{-2}$ \\
    \bottomrule
    \end{tabular}
    \end{table}
    
    Of GBVI's $1.65 \times 10^{-2}$ GFLOPs per timestep on Atari,
    $92.5\%$ is the CNN encoder, $6.3\%$ is the Hamiltonian flow over the
    four components, and the remaining $1.2\%$ is split among the RG-LRU
    recurrence, the two memory-readout heads, and the actor/critic heads.
    GBVI's belief-side computation thus contributes a small additive term
    on top of the encoder cost, with the dominant term within that
    contribution being the $K(L\!+\!1)\!=\!12$ gradient evaluations of the
    potential network per timestep. Scaling either $K$ or $L$ moves
    GBVI's belief-side cost linearly while leaving the encoder cost
    untouched, so practitioners interested in trading per-step cost
    against multi-hypothesis capacity can do so by tuning $K$ alone, with
    the encoder amortizing the trade-off across all values of $K$
    considered.

\end{document}